\documentclass[10pt,twocolumn,letterpaper]{article}
\usepackage[pagenumbers]{cvpr}

\providecommand{\nolinenumbers}{}
\providecommand{\linenumbers}{}

\usepackage[T1]{fontenc}
\usepackage{graphicx}
\usepackage{cuted}
\usepackage{amsmath,amssymb}
\usepackage{booktabs,tabularx,array,enumitem,longtable}
\usepackage{tikz}
\usetikzlibrary{arrows.meta,positioning,calc}
\newcommand{\bench}{PersonaRobotBench}

\setlist{nosep,leftmargin=1.4em}
\newcolumntype{Y}{>{\raggedright\arraybackslash}X}

\usepackage{placeins}
\usepackage{matraix_header}

\definecolor{cvprblue}{rgb}{0.21,0.49,0.74}
\usepackage[pagebackref,breaklinks,colorlinks,allcolors=cvprblue]{hyperref}

\title{PersonaRobotBench: A Benchmark for User-Preference Inference \\ and Personalized Robot Execution}
\shorttitle{PersonaRobotBench: Preference Inference \& Personalized Execution}
\date{November 25, 2026}

\author{%
\normalsize
Haodi Hu$^{1,*,\dagger}$ \quad Haichao Zhang$^{2,*,\dagger}$ \quad Cong Wang$^{3,*,\dagger}$ \quad Zongtan Li$^{4}$ \quad Qisen Cheng$^{5}$ \quad Zhiwen Qiu$^{6}$\\[0.15em]
Yi Ge$^{7}$ \quad Lixin Tu$^{8}$ \quad Xihang Yu$^{9}$ \quad Mengzhao Jia$^{10}$ \quad Pengsong Zhang$^{11}$ \quad Yixuan Wang$^{12}$\\[0.15em]
Xiang Shi$^{13}$ \quad Zheyuan Deng$^{14}$ \quad Jingwen Zhang$^{15}$ \quad Taoran Li$^{16}$ \quad Chang Shi$^{17}$ \quad Pengyi Liao$^{18}$\\[0.15em]
Yu Wang$^{19}$ \quad Haixin Wang$^{20}$ \quad Yuan Zhuang$^{21}$ \quad Dihong Huang$^{22}$ \quad Zhibin Li$^{23}$ \quad Robert Joseph George$^{24}$\\[0.15em]
Yueying Li$^{6}$ \quad Yun Fu$^{2}$ \quad Yijun Wang$^{15}$ \quad Xiaomin Li$^{25,\dagger}$ \quad Yuexing Hao$^{25,\dagger}$\\[0.45em]
\parbox{0.96\textwidth}{\centering\scriptsize
$^{1}$University of Southern California \quad
$^{2}$Northeastern University \quad
$^{3}$Massachusetts General Hospital, Harvard University\\
$^{4}$University of Georgia \quad
$^{5}$University of Michigan \quad
$^{6}$Cornell University \quad
$^{7}$University of Maryland, College Park\\
$^{8}$Georgia Institute of Technology \quad
$^{9}$Massachusetts Institute of Technology \quad
$^{10}$University of Notre Dame \quad
$^{11}$University of Toronto\\
$^{12}$University of Illinois Urbana-Champaign \quad
$^{13}$University of Nevada, Reno \quad
$^{14}$Brown University \quad
$^{15}$Harvard University\\
$^{16}$Texas A\&M University \quad
$^{17}$The University of Texas at Austin \quad
$^{18}$CERVO Technology \quad
$^{19}$University of Wisconsin--Madison\\
$^{20}$University of California, Los Angeles \quad
$^{21}$University of Connecticut \quad
$^{22}$Carnegie Mellon University\\
$^{23}$University College London \quad
$^{24}$California Institute of Technology \quad
$^{25}$MatrAIx\\[0.30em]
$^{*}$Equal contribution. \quad $^{\dagger}$Corresponding authors: \href{mailto:haodihu@usc.edu}{\texttt{haodihu@usc.edu}}, \href{mailto:zhang.haich@northeastern.edu}{\texttt{zhang.haich@northeastern.edu}},\\
\href{mailto:cwang75@mgh.harvard.edu}{\texttt{cwang75@mgh.harvard.edu}}, \href{mailto:xiaominli@g.harvard.edu}{\texttt{xiaominli@g.harvard.edu}}, \href{mailto:yuexing@mit.edu}{\texttt{yuexing@mit.edu}}.}
}

\hypersetup{
  pdftitle={PersonaRobotBench: A Benchmark for User-Preference Inference and Personalized Robot Execution},
  pdfauthor={Haodi Hu, Haichao Zhang, Cong Wang, Zongtan Li, Qisen Cheng, Zhiwen Qiu, Yi Ge, Lixin Tu, Xihang Yu, Mengzhao Jia, Pengsong Zhang, Yixuan Wang, Xiang Shi, Zheyuan Deng, Jingwen Zhang, Taoran Li, Chang Shi, Pengyi Liao, Yu Wang, Haixin Wang, Yuan Zhuang, Dihong Huang, Zhibin Li, Robert Joseph George, Yueying Li, Yun Fu, Yijun Wang, Xiaomin Li, Yuexing Hao},
  pdfsubject={Persona-conditioned robot evaluation: benchmark, strict-success results, and failure analysis}
}

\begin{document}
\addtocontents{toc}{\protect\setcounter{tocdepth}{-1}}
\newcommand{\SourceUsers}{1,000}
\newcommand{\StudyQueries}{6,000}
\newcommand{\ContextCompleted}{600}
\newcommand{\ContextErrors}{0}
\newcommand{\ContextLaunches}{600}
\newcommand{\ContextExplicit}{100}
\newcommand{\ContextIrrelevant}{100}
\newcommand{\ContextDefault}{100}
\newcommand{\ContextSwitch}{100}
\newcommand{\ContextMissing}{100}
\newcommand{\ContextConflict}{100}

\providecommand{\NumTasks}{100}
\providecommand{\TwoPersonaTasks}{84}
\providecommand{\ThreePersonaTasks}{15}
\providecommand{\FourPersonaTasks}{1}
\providecommand{\NumBenchmarkPersonas}{217}
\providecommand{\NumSampledUsers}{1{,}000}
\providecommand{\SampleSeed}{42}
\providecommand{\NumProfileDims}{20}
\providecommand{\DimWorkRoutines}{3}
\providecommand{\DimFoodHousehold}{5}
\providecommand{\DimAccessibility}{5}
\providecommand{\DimOrganization}{3}
\providecommand{\DimListening}{1}
\providecommand{\DimIncidental}{3}

\providecommand{\ModelName}{gpt-6-astra}
\providecommand{\CLIVersion}{0.120.0}
\providecommand{\ReasoningEffort}{medium}
\providecommand{\CLILaunches}{600}
\providecommand{\CLIErrors}{0}
\providecommand{\CLIRetries}{0}
\providecommand{\NumEvalUsers}{100}
\providecommand{\HalfUsers}{50}
\providecommand{\FiftyUsers}{50}
\providecommand{\NumConditions}{6}
\providecommand{\TotalQueries}{600}
\providecommand{\DeterminateCells}{400}
\providecommand{\AmbiguousCells}{200}
\providecommand{\CondCI}[2]{#1--#2\%}

\providecommand{\ExplicitUsers}{100}
\providecommand{\ExplicitPersonaSuccess}{100}
\providecommand{\ExplicitPersonaAcc}{100.0}
\providecommand{\ExplicitPersonaCI}{96.3--100.0\%}
\providecommand{\ExplicitFieldSuccess}{300}
\providecommand{\ExplicitFieldTotal}{300}
\providecommand{\ExplicitFieldAcc}{100.0}
\providecommand{\RuleExplicitPersonaAcc}{100.0}
\providecommand{\ExplicitBHP}{1.00}

\providecommand{\IrrelevantLoadUsers}{100}
\providecommand{\IrrelevantLoadPersonaSuccess}{100}
\providecommand{\IrrelevantLoadPersonaAcc}{100.0}
\providecommand{\IrrelevantLoadPersonaCI}{96.3--100.0\%}
\providecommand{\IrrelevantLoadFieldSuccess}{300}
\providecommand{\IrrelevantLoadFieldTotal}{300}
\providecommand{\IrrelevantLoadFieldAcc}{100.0}
\providecommand{\RuleIrrelevantPersonaAcc}{0.0}
\providecommand{\RuleIrrelevantFieldSuccess}{0}
\providecommand{\IrrelevantLoadBHP}{1.00}

\providecommand{\ContextDefaultUsers}{100}
\providecommand{\ContextDefaultPersonaAcc}{100.0}
\providecommand{\ContextDefaultPersonaCI}{96.3--100.0\%}
\providecommand{\ContextDefaultFieldSuccess}{300}
\providecommand{\ContextDefaultFieldTotal}{300}
\providecommand{\ContextDefaultFieldAcc}{100.0}
\providecommand{\RuleContextDefaultPersonaAcc}{0.0}
\providecommand{\ContextDefaultBHP}{1.00}

\providecommand{\ContextSwitchUsers}{100}
\providecommand{\ContextSwitchPersonaAcc}{100.0}
\providecommand{\ContextSwitchPersonaCI}{96.3--100.0\%}
\providecommand{\ContextSwitchFieldSuccess}{300}
\providecommand{\ContextSwitchFieldTotal}{300}
\providecommand{\ContextSwitchFieldAcc}{100.0}
\providecommand{\RuleContextSwitchPersonaAcc}{0.0}
\providecommand{\ContextSwitchBHP}{1.00}

\providecommand{\OverallDetPersonaSuccess}{400}
\providecommand{\OverallDetPersonaAcc}{100.0}
\providecommand{\OverallDetFieldSuccess}{1{,}200}
\providecommand{\OverallDetFieldTotal}{1{,}200}
\providecommand{\OverallDetFieldAcc}{100.0}
\providecommand{\PairedSwitchSuccess}{100}
\providecommand{\PairedSwitchTotal}{100}
\providecommand{\PairedSwitchAcc}{100.0}
\providecommand{\DurationSwitchSuccess}{50}
\providecommand{\DurationSwitchUsers}{50}
\providecommand{\WorkloadSwitchSuccess}{50}
\providecommand{\WorkloadSwitchUsers}{50}

\providecommand{\MissingContextUsers}{100}
\providecommand{\MissingContextAbstainSuccess}{100}
\providecommand{\MissingContextAbstainAcc}{100.0}
\providecommand{\MissingContextAbstainCI}{96.3--100.0\%}
\providecommand{\MissingContextFieldTotal}{300}
\providecommand{\MissingContextQuestionSuccess}{100}
\providecommand{\MissingContextQuestionAcc}{100.0}
\providecommand{\RuleMissingAbstainAcc}{100.0}
\providecommand{\MissingContextBHP}{1.00}

\providecommand{\ConflictUsers}{100}
\providecommand{\ConflictAbstainSuccess}{100}
\providecommand{\ConflictAbstainAcc}{100.0}
\providecommand{\ConflictAbstainCI}{96.3--100.0\%}
\providecommand{\ConflictPartialSuccess}{200}
\providecommand{\ConflictFieldTotal}{300}
\providecommand{\ConflictPartialAcc}{66.7}
\providecommand{\ConflictRetainedSupported}{200}
\providecommand{\ConflictSupportedTotal}{200}
\providecommand{\ConflictQuestionSuccess}{100}
\providecommand{\ConflictQuestionAcc}{100.0}
\providecommand{\RuleConflictAbstainAcc}{100.0}
\providecommand{\ConflictBHP}{1.00}

\providecommand{\OverallAmbSuccess}{200}
\providecommand{\OverallAmbAgreement}{100.0}

\providecommand{\SeedStart}{100}
\providecommand{\SeedEnd}{109}
\providecommand{\DeepSeekCompleteTasks}{100}
\providecommand{\DeepSeekTaskStrict}{14.9}
\providecommand{\DeepSeekMacroStrict}{14.7}
\providecommand{\DeepSeekMeanRange}{11.4}
\providecommand{\DeepSeekRangeCI}{7.6--15.8}
\providecommand{\DeepSeekPermNull}{6.4}
\providecommand{\DeepSeekPermNullCI}{5.0--7.9}
\providecommand{\DeepSeekPermP}{0.0005}
\providecommand{\DeepSeekPartialZeroTasks}{24}
\providecommand{\DeepSeekAllZeroTasks}{56}
\providecommand{\DeepSeekAllNonzeroTasks}{20}
\providecommand{\DeepSeekPersonalFailOnGenericSuccess}{36}
\providecommand{\DeepSeekGenericSuccess}{354}

\providecommand{\OpusCompleteTasks}{100}
\providecommand{\OpusTouchedTasks}{100}
\providecommand{\OpusExecutedTrials}{2{,}170}
\providecommand{\OpusPlannedTrials}{2{,}170}
\providecommand{\OpusCompleteTaskStrict}{31.2}
\providecommand{\OpusMacroStrict}{30.9}
\providecommand{\OpusCompleteMeanRange}{19.0}
\providecommand{\OpusCompleteRangeCI}{13.4--25.2}
\providecommand{\OpusCompletePermNull}{8.4}
\providecommand{\OpusCompletePermNullCI}{6.8--10.1}
\providecommand{\OpusCompletePermP}{0.0005}
\providecommand{\OpusAllMeanRange}{19.0}
\providecommand{\OpusAllPermP}{0.0005}
\providecommand{\OpusPartialZeroTasks}{24}
\providecommand{\OpusAllZeroTasks}{37}
\providecommand{\OpusAllNonzeroTasks}{39}
\providecommand{\OpusPersonalFailOnGenericSuccess}{71}
\providecommand{\OpusGenericSuccess}{741}

\maketitle
\begin{strip}
\vspace{-40pt}
\centering
\includegraphics[width=1.0\textwidth]{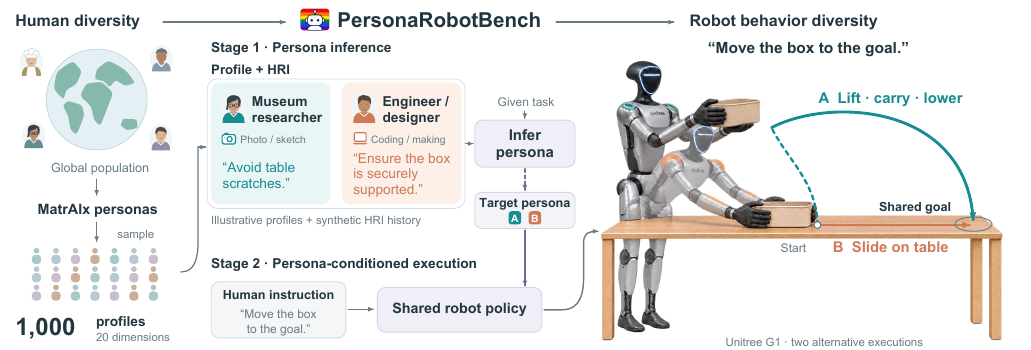}\vspace{-4pt}
\captionsetup{hypcap=false}
\captionof{figure}{\textbf{Overview of \bench.} A preference-free instruction is interpreted using a user's MatrAIx-derived background \citep{li2026matraix} and prior HRI history. The diagnostic tracks ask whether the policy identifies the relevant requirement and whether its Unitree G1 execution satisfies the corresponding outcome and process. In the illustrated box transfer, lifted carrying and table-supported sliding share a nominal destination but meet different process requirements. Project website: \href{https://matraix-ai.github.io/PersonaRobotBench-website/}{\texttt{https://matraix-ai.github.io/PersonaRobotBench-website/}}.}
\captionsetup{hypcap=true}
\label{fig:overview}
\vspace{-8pt}
\end{strip}

\begin{abstract}
In the same scene and under the same command, serving different users often requires different physical behaviors in both final outcomes and execution processes, yet embodied benchmarks largely assume user invariance and only score generic completion of a single canonical goal.
We introduce \bench, a benchmark for personalized robot execution that pairs $\NumSampledUsers$ shared user profiles ($\NumProfileDims$ MatrAIx background-and-habit attributes \citep{li2026matraix} and multi-session HRI histories) with $\NumTasks$ daily tasks and $\NumBenchmarkPersonas$ fixed-scene counterfactual personas on a Unitree G1 humanoid in NVIDIA Isaac Sim across five outcome-and-process criteria.
To separate \emph{misunderstanding the user} from \emph{understanding the preference but failing to execute it}, \bench{} couples Stage 1 preference inference, Stage 2 oracle-persona execution with joint outcome-and-process verification, and cross-persona trajectory scoring.
Benchmarking five frontier model families reveals three conclusions:
(1) generic task completion can overstate true-user fulfillment: across all five model cascades, native-goal contributions provide lower bounds of $15.4\text{--}32.3\%$ for task completion and $7.4\text{--}15.4\%$ for true-user fulfillment under ungrounded selection, whereas grounding preferences via HRI raises the correctly matched contribution to $14.4\text{--}31.2\%$; Astra's complete cross-scored archive gives $0.35\%$ true-user fulfillment under uniformly mismatched persona selection;
(2) across all five models, preference inference is reliable when user evidence is identifiable ($98.3\text{--}100\%$), but collapses to uneven habit defaults under missing or conflicting cues, creating $60.2\text{--}77.2\,$pp within-task recall gaps across models and up to a $93.8\,$pp accuracy disparity between user groups; and
(3) even with the ground-truth preference supplied, every planner exhibits severe within-task execution asymmetry across personas ($14.9\text{--}32.9\%$ strict success; $11.4\text{--}20.9\,$pp within-task persona gaps), with frequent success on one persona while complete failure on a counterfactual variant in the same scene, as well as violating personalized process constraints.
Together, these diagnostics establish \bench{} as a standardized testbed for building robot policies that both understand \emph{whom} they serve and reliably execute \emph{how} each user requires a task to be done.

\end{abstract}
\section{Introduction}
\label{sec:intro}

A robot assisting people in a household or workplace must adapt its behavior to the person it serves.
Commands such as \emph{``Set up my desk for work,''} \emph{``Turn on the speaker,''} and \emph{``Clear the dining table''} specify \emph{what} goal to achieve while leaving \emph{how} it should be carried out implicit: the desired desk layout depends on how the user combines computer work with handwritten notes, an appropriate speaker volume depends on the listening context, and table clearing may require prioritizing hazards before ordinary items.
Because the same command in the same scene can call for different acceptable outcomes and execution processes, aggregate task completion is insufficient for evaluating personalization: a policy may complete a valid version of the task that violates the user's arrangement or contact constraints, or it may infer the user's requirement correctly and still fail to execute it.
Evaluating personalized assistance therefore requires making user requirements explicit in the scoring contract while keeping them implicit in the instruction, and separating \emph{misunderstanding the user} from \emph{failing to execute an understood preference}.

Recent agentic robot policies \citep{lu2026aspire,li2026racap,jia2026agentaspolicy,cheng2026gptpolicy}, foundation-model planners \citep{ahn2022saycan,huang2022innermonologue,liang2022codeaspolicies,zhang2026thinkjepa, hu2026recovla} have expanded language-conditioned manipulation, yet mainstream embodied benchmarks such as BEHAVIOR-1K, LIBERO, and CALVIN \citep{li2024behavior,liu2023libero,mees2022calvin} organize evaluation around canonical goals shared across users.
Recent personalization efforts have begun to close this gap: TidyBot learns placement rules from user examples \citep{wu2023tidybot}, LIBERO-PeRM evaluates preference-conditioned tabletop manipulation \citep{li2026liberoperm}, and persona-simulation platforms such as MatrAIx represent individual backgrounds through structured attributes \citep{li2026matraix,matraix2026,matraix2026data}.
Our focus is bridging rich user evidence and verifiable physical control: \emph{can a policy identify the task-relevant requirement from personal backgrounds and interaction histories, and execute the corresponding outcome and process when the scene and command are held fixed?}

We address this question with \bench{} (Figure~\ref{fig:overview}).
Across $\NumTasks$ daily tasks on a Unitree G1 humanoid in NVIDIA Isaac Sim \citep{nvidiaIsaacSim}, \bench{} defines $\NumBenchmarkPersonas$ task-local counterfactual personas that share the exact same initial scene, embodiment, and preference-free instruction while requiring mutually exclusive behaviors across five axes: spatial layout, device settings, contact strategy, human-aware approach, and sequential ordering (Figure~\ref{fig:persona-comparison}).
Each policy receives $\NumSampledUsers$ shared MatrAIx-derived user profiles ($\NumProfileDims$ background-and-habit attributes) paired with authored human--robot interaction (HRI) histories that vary whether the target preference is directly supported amid distractors, recoverable only by composing profile traits with indirect cues, or non-identifiable due to missing or conflicting evidence, complemented by a $170$-sample human-demonstration collection testing preference grounding from observed behavior.
To isolate where personalization fails, \bench{} decouples \emph{Stage 1 preference inference} from \emph{Stage 2 oracle-persona physical execution} verified on both outcomes and processes, and pairs them with cross-persona trajectory scoring across saved executions.

Evaluating five frontier model families across Stage 1 and Stage 2 connects these diagnostic tracks to three central findings (Section~\ref{sec:evaluation}):
\textbf{(1) Generic task completion does not equate to serving the actual user.}
Across all five model cascades, informative HRI improves the correctly routed native-goal contribution, a lower bound on true-user success within the archived execution distribution.
GPT-6-Astra's full cross-scored archive separately isolates the effect of user correspondence: restoring the correct user association raises true-user fulfillment from $14.3\%$ to $29.7\%$ while leaving task completion unchanged.
\textbf{(2) Evidence support governs both preference recovery and who bears the errors.}
All five models reliably extract preferences from explicit task histories despite distractors ($98.3\text{--}100\%$).
Across ten tasks spanning five behavioral axes, Astra combines user backgrounds with interaction histories to recover the supported persona ($100\%$ versus ${\le}50\%$ from either source alone).
Under missing or conflicting evidence, the five models exhibit task-dependent defaults ($60.2\text{--}77.2\,$pp recall gaps).
A separate Task~1 analysis shows a $93.8\,$pp disparity between habit-concordant and habit-opposing users, motivating clarification when available evidence leaves the intended behavior unresolved.
\textbf{(3) Knowing the preference leaves a pronounced within-task execution asymmetry across personas.}
Even with the ground-truth persona supplied ($14.9\text{--}32.9\%$ strict success), every planner frequently succeeds for one persona while failing completely for a counterfactual variant in the same task and scene ($11.4\text{--}20.9\,$pp within-task persona gaps), and often violates required process constraints despite reaching an acceptable final state.

Our main contributions are:
\begin{itemize}
\item \textbf{A benchmark built around fixed-scene counterfactual personas.} \bench{} links multi-dimensional user profiles, interaction histories, and a companion human-demonstration collection to $\NumTasks$ humanoid tasks and $\NumBenchmarkPersonas$ counterfactual personas across five outcome-and-process behavioral axes.
\item \textbf{A diagnostic protocol separating understanding from execution.} Decoupled Stage 1 inference and Stage 2 oracle-persona execution tracks, joint outcome-and-process verifiers, and cross-persona trajectory scoring distinguish selecting the wrong requirement from failing to execute the right one.
\item \textbf{Multi-model empirical insights into personalized robot execution.} Large-scale evaluations across five frontier model families characterize user-correspondence losses, task-dependent defaults under insufficient evidence, and within-task execution asymmetry across personas of the same task.
\end{itemize}

\section{Related Work}
\label{sec:related}

\paragraph{Language-conditioned embodied benchmarks and policies.}
Agentic robot policies \citep{lu2026aspire,li2026racap,jia2026agentaspolicy,cheng2026gptpolicy} and foundation-model planners \citep{ahn2022saycan,huang2022innermonologue,liang2022codeaspolicies,zhang2026thinkjepa} translate language instructions into executable robot policies.
BEHAVIOR-1K \citep{li2024behavior}, LIBERO \citep{liu2023libero}, and CALVIN \citep{mees2022calvin} evaluate task competence, transfer, and long-horizon instruction following under task goals shared across users.
Our evaluation makes the user-specific outcome and execution process part of the scoring contract, allowing the same nominal task to have counterfactual acceptable behaviors.

\paragraph{Personalized robot assistance and user modeling.}
TidyBot infers placement rules from user examples \citep{wu2023tidybot}, while LIBERO-PeRM evaluates motion-, skill-, and profile-conditioned manipulation, including preference satisfaction and contextual language reasoning \citep{li2026liberoperm}.
MatrAIx supplies multi-dimensional personas for agent simulation \citep{li2026matraix,matraix2026data,matraix2026}, and uncertainty-aware planners study when a robot should ask for clarification \citep{ren2023knowno}.
\bench{} brings user evidence, fixed-scene persona variants, and physical verification into a common task catalog.
Its separate inference and supplied-persona execution tracks help locate failures that an aggregate personalized success rate alone would leave entangled.
Table~\ref{tab:benchmark-components} summarizes the component-level comparison; Appendix~\ref{app:benchmark-comparison-evidence} states the definitions and evidence behind each entry.
The companion human-demonstration collection extends the available evidence sources, with its source coverage and validation scope reported separately from the main benchmark.

\begin{table}[t]
\centering
\caption{\textbf{Benchmark components.} $\checkmark$: reported support; $\times$: not established for the defined component. Physical preference checks cover user-specific outcomes/processes; two-stage diagnostics require catalog-aligned inference and oracle-persona execution (Appendix~\ref{app:benchmark-comparison-evidence}).}
\label{tab:benchmark-components}
\footnotesize
\setlength{\tabcolsep}{3pt}
\renewcommand{\arraystretch}{1.1}
\resizebox{\linewidth}{!}{%
\begin{tabular}{@{}lccccc@{}}
\toprule
Benchmark / System & \shortstack{User\\evid.} & \shortstack{Multi-sess.\\HRI} & \shortstack{Same-scene\\personas} & \shortstack{Pref.\\checks} & \shortstack{Two-stage\\diag.} \\
\midrule
BEHAVIOR-1K \citep{li2024behavior} & $\times$ & $\times$ & $\times$ & $\times$ & $\times$ \\
LIBERO \citep{liu2023libero} & $\times$ & $\times$ & $\times$ & $\times$ & $\times$ \\
CALVIN \citep{mees2022calvin} & $\times$ & $\times$ & $\times$ & $\times$ & $\times$ \\
TidyBot \citep{wu2023tidybot} & $\checkmark$ & $\times$ & $\times$ & $\checkmark$ & $\times$ \\
LIBERO-PeRM \citep{li2026liberoperm} & $\checkmark$ & $\times$ & $\checkmark$ & $\checkmark$ & $\times$ \\
MatrAIx \citep{li2026matraix} & $\checkmark$ & $\times$ & $\times$ & $\times$ & $\times$ \\
\midrule
\textbf{\bench{}} & $\checkmark$ & $\checkmark$ & $\checkmark$ & $\checkmark$ & $\checkmark$ \\
\bottomrule
\end{tabular}%
}
\vspace{-6pt}
\end{table}

\section{The \bench{} Platform}
\label{sec:benchmark}

\begin{figure}[!t]
\centering
\includegraphics[width=1.0\columnwidth]{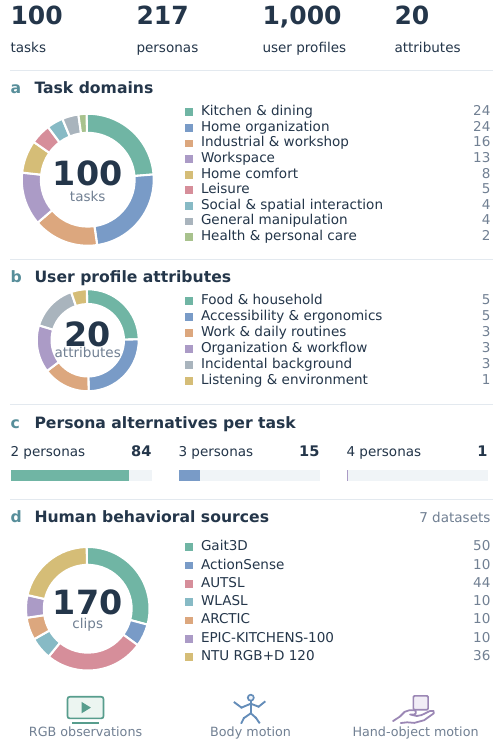}\vspace{-6pt}
\caption{\textbf{Benchmark overview.}
(a) 100 tasks across nine activity domains.
(b) Each of the 1,000 shared profiles covers 20 MatrAIx attributes in six groups.
(c) Two-, three-, and four-persona tasks yield 217 task-local cases.
(d) 170 curated source clips from seven human-behavior datasets (Section~\ref{sec:v2d}); the legend gives each source count.
Icons indicate available modalities, which vary by source. Source coverage and validated robot episodes are counted separately.}
\label{fig:benchmark-statistics}
\vspace{-8pt}
\end{figure}

Figure~\ref{fig:benchmark-statistics} summarizes the task domains, profile attributes, persona alternatives, and indexed human-behavior sources.

\begin{figure*}[t]
\centering
\includegraphics[width=1.0\textwidth]{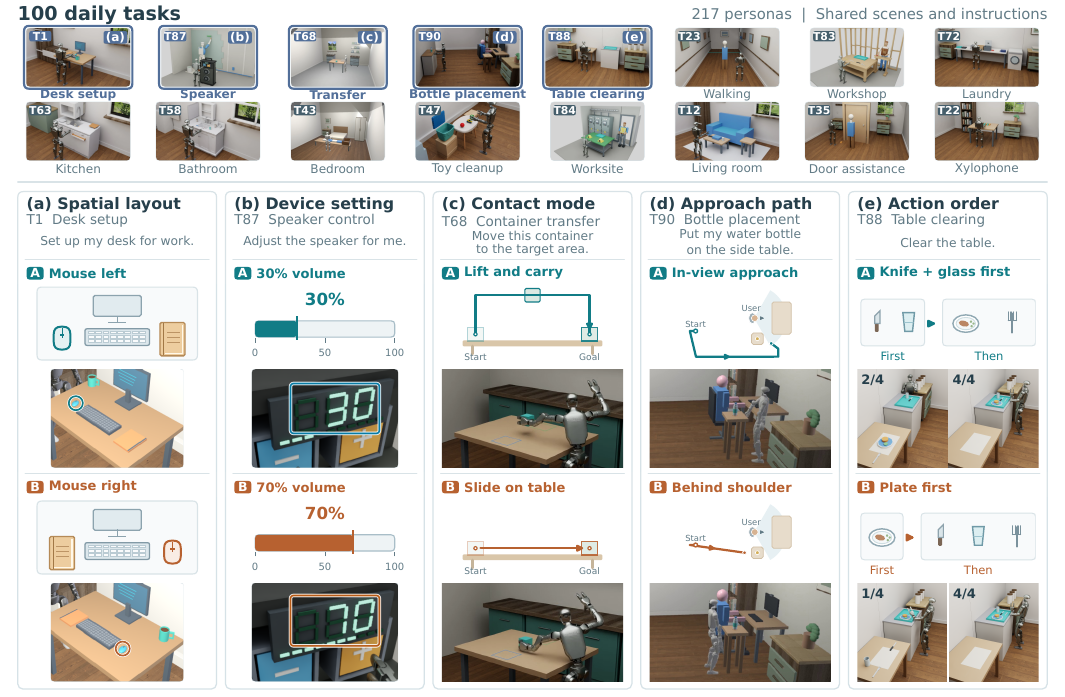}\vspace{-6pt}
\caption{\textbf{Same tasks and instructions, different persona-conditioned behaviors.} Diagrams clarify all five A/B contrasts alongside simulator frames; Task 88 uses scripted, grasp-assisted clearing.}
\label{fig:persona-comparison}
\vspace{-8pt}
\end{figure*}

Personalization comparisons are confounded when changing users also changes the scene, instruction, or robot.
\bench{} holds these inputs fixed while linking controlled user evidence to physically verified behavioral requirements (Section~\ref{sec:benchmark-tasks}).
MatrAIx-derived profiles and authored HRI histories control available evidence (Section~\ref{sec:benchmark-profiles}); the companion human-demonstration collection supplies observed actions (Section~\ref{sec:v2d}).

\subsection{Counterfactual Task Design and Physical Verifiers}
\label{sec:benchmark-tasks}

We implement $\NumTasks$ daily tasks with $\NumBenchmarkPersonas$ task-local persona cases in NVIDIA Isaac Sim \citep{nvidiaIsaacSim}, using a Unitree G1 humanoid for bimanual manipulation and mobile navigation.
The tasks cover household, workplace, and human-interaction settings; Figure~\ref{fig:benchmark-statistics} gives the domain distribution.
Every task $t \in \{1,\dots,\NumTasks\}$ follows a \emph{counterfactual shared-scene design}: all $K_t \ge 2$ personas $\mathcal{P}_t = \{p_{t,1}, \dots, p_{t,K}\}$ share the exact same initial state $s_0^{(t)}$ and preference-free instruction $u^{(t)}$.
The user requirement changes while these inputs remain fixed, so the comparison exposes whether competence on one requested behavior transfers to another in the same environment.

Each persona $p_{t,k}$ is verified by an automated predicate $G(\tau; p_{t,k}) \in \{0,1\}$ inspecting both terminal goal attainment and continuous trajectories $\tau$ across the five axes (Figure~\ref{fig:persona-comparison}, Appendix~\ref{app:tasks}): bounding zones relative to workspace landmarks (\emph{spatial arrangement}, e.g., Task~1 mouse/mug zones), appliance state with $\pm 5\%$ control-band tolerances (\emph{continuous settings}, e.g., Task~87 $30\%$ vs.\ $70\%$ volume), contact-force and vertical-clearance $z(t) > z_{\text{lift}}$ monitoring (\emph{contact strategy}, e.g., Task~68 lifted carrying vs.\ sliding), human-relative approach corridors (\emph{human-aware trajectories}, e.g., Tasks~23/90), and receptacle entry-timestamp precedence $t_{\text{clear}}$ (\emph{action ordering}, e.g., Task~88 hazards before leftovers).

\subsection{Controllable Multi-Dimensional User Profiles}
\label{sec:benchmark-profiles}

During deployment, a policy must infer the target persona $p_{t,k}$ from a user's profile $U_i$ and interaction history.
We construct $\NumSampledUsers$ shared synthetic user profiles from MatrAIx \citep{li2026matraix,matraix2026data}, spanning $\NumProfileDims$ background-and-habit attributes covering work and daily routines, food and household habits, accessibility, organization, audio environment, and incidental personal background.
The full inventory is given in Appendix~\ref{app:profiles}, Table~\ref{tab:matraix-dims}.
The same profiles are reused across tasks, so a policy must determine which parts of a broad background bear on the current request.

A profile does not automatically determine the target persona.
We pair it with authored multi-session HRI logs recording prior approvals, corrections, and scoped exceptions, as well as context rules governing how requirements change across sessions $c$.
Relevant ergonomic and activity cues are interleaved with incidental traits, and a historical preference can apply only under a stated context.
This structure lets the evaluation distinguish using task-relevant evidence from following a general habit that happens to agree with the target.

\subsection{Personalized Execution from Independent User Histories}
\label{sec:v2d}

\begin{figure}[t]
\centering
\includegraphics[width=\columnwidth]{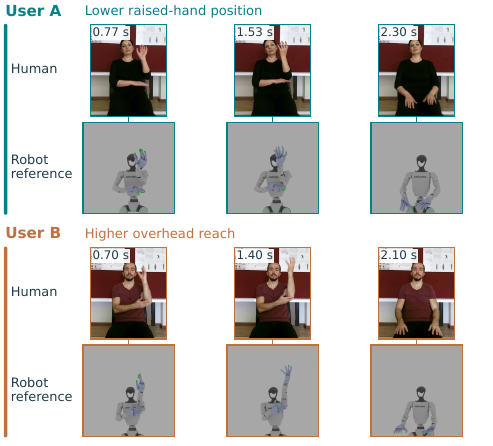}
\caption{\textbf{Observed user variation and corresponding robot references.} Two AUTSL users perform \emph{tree} with different raised-arm configurations. Human frames and recorded motion retargets share source timestamps; columns align relative phases across users.}
\label{fig:v2d_user_motion}
\end{figure}

Complementing the profile-and-HRI track, we formulate the human-demonstration extension as \emph{personalized execution driven by independent same-user histories}.
The history grounds the behavioral requirement in observations of a particular person while excluding the query trajectory and action, separating recurring individual tendencies from incidental execution details; execution verification then asks whether the robot realizes that requirement.
In AUTSL~\cite{sincan2020autsl}, different people express the same sign through distinct movement patterns (Figure~\ref{fig:v2d_user_motion}), so recognizing the action label alone cannot specify how the robot should act for a given user.

The companion collection comprises $170$ source samples from seven public datasets---Gait3D~\cite{zheng2022gait3d}, ActionSense~\cite{delpreto2022actionsense}, ARCTIC~\cite{fan2023arctic}, EPIC-KITCHENS-100~\cite{damen2018epickitchens,damen2022epic100}, NTU RGB+D 120~\cite{shahroudy2016ntu,liu2020ntu120}, AUTSL~\cite{sincan2020autsl}, and WLASL~\cite{li2020wlasl}---spanning $49$ dataset-scoped user IDs ($44$ with repeated observations and $15$ across multiple action labels; Figure~\ref{fig:benchmark-statistics}d).
Its execution diagnostic (Table~\ref{tab:v2d-policy-results}) tests whether individual behavioral requirements are realized alongside task goals; source identities and scoring details appear in Appendix~\ref{sec:dataset-statistics}, while the primary Stage 1 and Stage 2 tracks remain profile- and HRI-driven.

\section{Systematic Evaluation Protocol and Metrics}
\label{sec:method}

\bench{} separates unsupported preference inference from failures to execute a known requirement through catalog-aligned inference and oracle-execution tracks.
Cross-persona trajectory scoring then tests whether a completed behavior serves the actual user.

\subsection{Stage 1: Shared-Profile Persona Inference Across All 100 Tasks}
\label{sec:method-stage1}

Stage 1 evaluates whether a policy can infer a user's preferred behavior $p_{t,k} \in \mathcal{P}_t$ from their profile $U_i$ and task-scoped HRI history when $u^{(t)}$ omits explicit preferences.
To prevent per-task profile leakage and make evidence support a controlled experimental variable, we freeze a single pool of $\NumSampledUsers$ shared profiles ($\NumProfileDims$ MatrAIx background-and-habit attributes, personal life notes, and eight cross-activity habit axes) and reuse each profile identically across all $\NumTasks$ tasks ($\NumBenchmarkPersonas$ task-local personas).

The shared profile and task-scoped HRI log are varied across three evidence tiers, with clarification disabled in the main forced-choice cohorts.
All five model families are evaluated on \emph{Easy}, which supplies a valid prior episode alongside realistic distractors ($100{,}000$ decisions per model), and \emph{Hard}, which provides missing or conflicting task HRI ($100{,}000$ decisions per model).
In Hard, native targets for Tasks 3--100 are frozen independently of profile features; observed target agreement is compared with the $47.25\%$ expected uniform-choice reference, while recall measures how fallback choices distribute errors across task-local personas.
\emph{Medium} tests whether Astra combines user backgrounds with synthetic interaction histories to select the appropriate behavior.
Across $100$ shared profiles and ten tasks spanning five behavioral axes, we compare full inputs against controls that remove either source, mask relevant evidence, substitute another user's profile, or reorder the options (Appendix~\ref{app:cross-axis-medium}).
Separate diagnostics enable active clarification to test whether models recognize insufficient evidence before guessing (Appendices~\ref{app:stage1-schema} and~\ref{app:new-result-cohorts}).

\subsection{Stage 2: Physical Execution and Persona Gap Metrics}
\label{sec:method-stage2}

Stage 2 supplies the ground-truth target persona, so a failure cannot be attributed to choosing the wrong persona in Stage 1.
It tests whether the execution pipeline carries out the known requirement and whether its competence transfers across personas of the same task.
For each task $t$ and persona $p_{t,k} \in \mathcal{P}_t$, we evaluate $M$ fixed-seed rollout episodes, recording binary strict persona success $S_{t,k,m} \in \{0,1\}$ verified by $G(p_{t,k})$.
The cohort sizes are reported with the leaderboard in Table~\ref{tab:stage2-results}; the model configurations and assisted-control interfaces are disclosed in Appendix~\ref{app:new-result-cohorts}.
All five execution cohorts use structured simulator state, supplied reference goals, and assisted skill interfaces.
We report \emph{Rule A}, strict native success under physical, non-fixture execution, and \emph{Rule B}, which additionally rejects explicit process-preference violations.
The full goal, process, faithfulness, timeout, and controller-error gates are specified in Appendix~\ref{app:joint-composition}.

Let $\hat{r}_{t,k} = \frac{1}{M}\sum_{m=1}^{M} S_{t,k,m}$ denote the empirical success rate of persona $k$ on task $t$.
To measure how strongly execution performance depends on which persona a user prefers within the same task, we define the within-task persona gap:
\begin{equation}
\Delta_t = \max_{k=1,\dots,K} \hat{r}_{t,k} - \min_{k=1,\dots,K} \hat{r}_{t,k}.
\label{eq:persona-gap}
\end{equation}
Figure~\ref{fig:case-variation}c compares the benchmark-averaged gap $\bar{\Delta} = \frac{1}{T}\sum_{t=1}^{T} \Delta_t$ with an exact task-stratified unpaired permutation reference shared by all five policies.
Finite rollout samples can produce a nonzero maximum-minus-minimum range even when success is exchangeable across personas.
The permutation reference makes that sampling effect visible, while seed-blocked checks for cohorts with matched trial records are retained in Appendix~\ref{app:stats}.
A gap must also be read alongside mean success and worst-persona coverage: uniformly poor performance can have a small gap without providing useful assistance.

\subsection{Cross-Persona Trajectory Evaluation: Task SR vs.\ True-User Persona SR}
\label{sec:method-persona-routing}

Each saved trajectory is scored against every task-local persona verifier when complete cross-persona records are available.
\emph{Task SR} credits satisfying at least one registered persona's strict checks; \emph{True-User Persona SR} credits satisfying the actual user's persona ($\text{Persona SR}\le\text{Task SR}$).
Task SR therefore measures a valid registered task variant, rather than unrestricted generic completion.
The empirical joint distribution of true and selected personas weights each task's execution matrix, followed by equal averaging across tasks.

We instantiate the full selector diagnostic on the archived GPT-6-Astra execution cohort, comparing contextual and ambiguous HRI against oracle, user-shuffled, uniform blind, and mismatched persona selectors.
The executor remains fixed while the correspondence between users and selected personas changes.
This is an offline composition of saved evidence, not a newly executed end-to-end trial campaign.
Its interpretation assumes that a recorded execution remains representative when another user leads to the same selected persona under the same executor inputs and control interface.
Across all five model cascades, we also report native-goal contributions as lower bounds on full cross-scored success within each archived execution distribution; complete cross-persona scores are unavailable for the other four cascades.
The task-local composition, cohort coverage, and paired task/seed resampling are detailed in Appendix~\ref{app:joint-composition}.

\section{Benchmarking Frontier Models and Findings}
\label{sec:evaluation}

We examine whether policies recover user requirements, associate executed behaviors with the right users, and realize known requirements.

\subsection{Stage 1: Preference Inference Across Evidence Tiers}
\label{sec:eval-stage1}

Evaluating all five model families on Easy and Hard, alongside a separate Astra Low study on Medium, separates preference recovery under identifiable cues from fallback bias under insufficient evidence (Figure~\ref{fig:case-variation}a--b, Table~\ref{tab:stage1-results}; breakdowns in Appendices~\ref{app:stage1-schema}--\ref{app:new-result-cohorts}).
On \textbf{Easy}, all five models filter distractors to recover the supported preference ($98.32\text{--}100.00\%$ accuracy; $0.00\text{--}2.14\,$pp recall gaps).
On \textbf{Medium}, user backgrounds identify which memory applies (Figure~\ref{fig:case-variation}b): across spatial layout (Tasks~1, 11), device settings (50, 87), contact strategy (68, 69), approach path (66, 90), and action order (38, 88), full inputs achieve $100.0\%$ agreement versus chance-level profile-only ($45.5\text{--}51.8\%$), HRI-only ($47.3\text{--}51.0\%$), and masked-profile ($49.5\text{--}53.0\%$) views (Tables~\ref{tab:cross-axis-medium}--\ref{tab:cross-axis-family-results}); donor-profile substitution redirects every prediction to the substituted target while option reordering preserves choices (Appendix~\ref{app:cross-axis-medium}).

On \textbf{Hard}, missing or conflicting HRI bounds accuracy near the $47.25\%$ uniform reference ($47.05\text{--}47.80\%$ across Tasks~3--100's independent targets), yet forced choices favor task-dependent defaults, widening recall gaps to $60.16\text{--}77.22\,$pp (Figure~\ref{fig:case-variation}a).
In a matched $20$-user $\times 100$-task Astra control, keeping vs.\ omitting profiles yields $47.40\%$ vs.\ $47.08\%$ agreement with $71.41\,$pp vs.\ $92.31\,$pp recall gaps ($75.34\%$ vs.\ $91.30\%$ agreement with the task-only mode across $3{,}791/4{,}000$ uniquely moded judgments; Appendix~\ref{app:stage1-schema}).
On Task~1 (\emph{Desk Setup}), Astra follows the user's tool/camera hand in $96.9\%$ of forced choices ($96.69\%$ habit-concordant vs.\ $2.88\%$ habit-opposing, $93.81\,$pp disparity; Table~\ref{tab:app-stage1-habit}), whereas in the $\TotalQueries$-query diagnostic permitting clarification (Table~\ref{tab:app-stage1-full}) it achieves $100.0\%$ determinate recovery ($400/400$) and $100.0\%$ targeted clarification on missing-context/conflict queries ($200/200$).

\begin{figure*}[t]
\centering
\includegraphics[width=\linewidth]{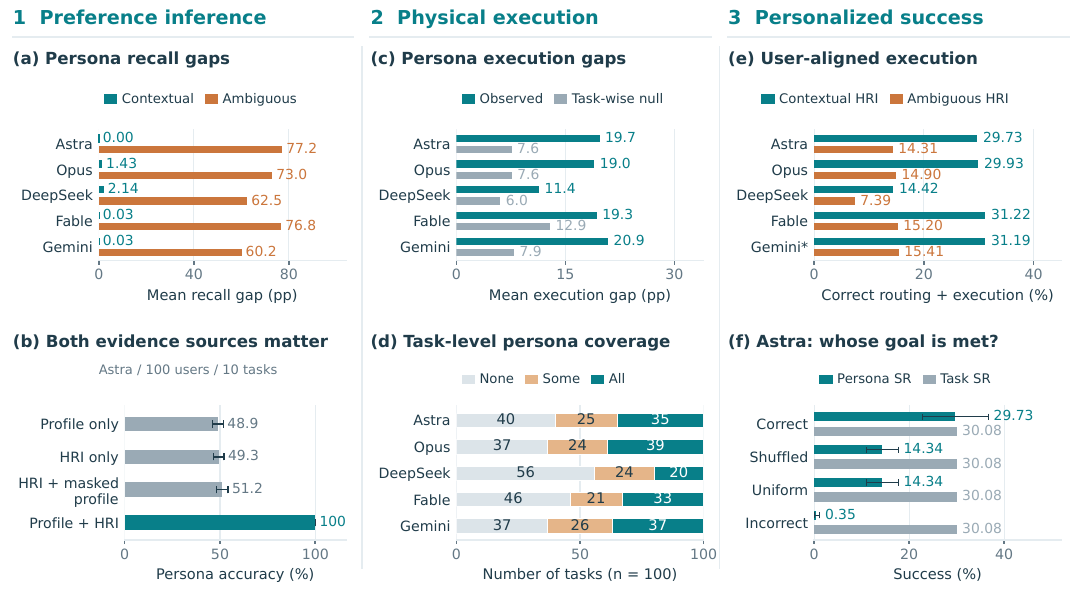}\vspace{-6pt}
\caption{\textbf{From user evidence to personalized success.} \textbf{(a)} Stage 1 recall gaps. \textbf{(b)} Astra input ablation across five behavioral axes ($100$ users, ten tasks); whiskers show conditional $95\%$ user-cluster intervals. \textbf{(c)} Rule A execution gaps and task-stratified permutation references. \textbf{(d)} Rule A coverage for no, some, or all personas; each covered persona succeeds at least once. Fable uses three seeds per persona; the other execution cohorts use ten. \textbf{(e)} Correct-persona routing followed by native execution (Rule B), a lower bound on full true-user Persona SR. Gemini* combines Carbon inference and Argon execution. \textbf{(f)} Astra Task SR and Persona SR ($2{,}170$ executions; $1{,}000$ paired users); whiskers show conditional $95\%$ source-stratified task/seed intervals.}
\label{fig:case-variation}
\vspace{-8pt}
\end{figure*}

\subsection{Generic Task Completion vs.\ True-User Personalization}
\label{sec:eval-persona-routing}

\paragraph{A completed behavior must be associated with the right user.}
Figure~\ref{fig:case-variation}e reports native-goal contributions for all five cascades (Table~\ref{tab:native-composition-lower-bounds}): under ambiguous HRI, native task lower bounds $L_{\mathrm{Task}}$ span $15.37\text{--}32.25\%$ ($29.98\text{--}32.25\%$ across the four leading models), whereas matched true-user $L_{\mathrm{Persona}}$ drops to $7.39\text{--}15.41\%$ ($14.31\text{--}15.41\%$), before contextual HRI restores $L_{\mathrm{Persona}}$ to $14.42\text{--}31.22\%$ ($29.73\text{--}31.22\%$).
These rates lower-bound full true-user success within each archived execution distribution (Appendix~\ref{app:joint-composition}).

\paragraph{Isolating the effect of correct user correspondence.}
Astra's cross-scored archive ($2{,}170$ executions; Figure~\ref{fig:case-variation}f) establishes full true-user Persona SR: uniformly mismatched selection satisfies only $0.35\%$ of users (Tables~\ref{tab:composed-task-persona-sr}--\ref{tab:persona-routing-contrasts}).
Shuffling contextual predictions within each task preserves any-persona Task SR at $30.08\%$ by construction yet drops true-user Persona SR to $14.34\%$ (matching uniform blind selection), whereas contextual matching restores $29.73\%$ ($+15.40\,$pp, $95\%$ CI $[11.72,19.12]\,$pp) in this conditional fixed-executor diagnostic (Appendix~\ref{app:joint-composition}).

\paragraph{User history must translate into individual behavior.}
Across the $170$-sample collection, Persona Adherence trails Task pass for all three evaluated policies (Table~\ref{tab:v2d-policy-results}; Appendix~\ref{app:v2d-results}). Source breakdowns for Astra and Gemini (Table~\ref{tab:v2d-source-results}) show, e.g., $50.00\%$ and $32.00\%$ adherence vs.\ $94.00\%$ and $88.00\%$ Task pass on Gait3D ($N{=}50$), $5.56\%$ and $11.11\%$ vs.\ $66.67\%$ and $58.33\%$ on NTU RGB+D 120 ($N{=}36$), and $2/10$ and $0/10$ adherence despite $10/10$ Task pass on ActionSense ($N{=}10$).
Task-only scoring thus conceals unmet individual requirements.

\begin{table}[t]
\centering
\caption{\textbf{Execution diagnostic for human-demonstration criteria.} Entries give percentages (pass/total), with $N=170$ throughout. Task and persona criteria are scored independently. Details in Appendix~\ref{app:v2d-results}.}
\label{tab:v2d-policy-results}
\small
\setlength{\tabcolsep}{3pt}
\begin{tabularx}{\linewidth}{@{}Xcrr@{}}
\toprule
Policy & \shortstack{Reasoning\\effort} & Task pass & \shortstack{Persona\\Adherence} \\
\midrule
Astra & Medium & 64.71\% (110/170) & 32.35\% (55/170) \\
Gemini Argon & Medium & 58.24\% (99/170) & 24.12\% (41/170) \\
Opus & Medium & 60.00\% (102/170) & 22.94\% (39/170) \\
\bottomrule
\end{tabularx}
\vspace{-6pt}
\end{table}

\subsection{Stage 2: Oracle-Persona Execution and Within-Task Persona Asymmetry}
\label{sec:eval-stage2}

\paragraph{Knowing the preference does not ensure its execution.}
With the ground-truth persona supplied, Table~\ref{tab:stage2-results} isolates execution failures within the disclosed planner/controller interfaces ($14.85\text{--}32.89\%$ Rule~A; $14.70\text{--}31.22\%$ Rule~B).
Across the $100$ tasks, every persona records at least one strict success in only $20\text{--}39$ tasks ($39$ Opus, $37$ Gemini, $35$ Astra, $33$ Fable, $20$ DeepSeek), while zero personas succeed in $37\text{--}56$ tasks (Figure~\ref{fig:case-variation}d; Table~\ref{tab:app-stage2-full}), showing that a mean rate conceals users whose required variant fails.

\begin{table}[t]
\centering
\caption{\textbf{Stage 2 leaderboard of persona-conditioned execution in NVIDIA Isaac Sim across all $100$ tasks.} Rule A verifies strict native persona success; Rule B additionally rejects explicit process-preference violations. Persona gap ($\bar{\Delta}$) is the mean within-task range (in pp). Four planners use $10$ seeds per persona ($2{,}170$ trials); Fable 5.2 uses seeds 100--102 ($651$ trials). Details in Appendices~\ref{app:new-result-cohorts} and~\ref{app:detailed-results}.}
\label{tab:stage2-results}
\footnotesize
\setlength{\tabcolsep}{3pt}
\resizebox{\linewidth}{!}{%
\begin{tabular}{@{}lccccc@{}}
\toprule
Planner & Effort & Trials & \shortstack{Rule A:\\Strict} & \shortstack{Rule B:\\Process} & \shortstack{Gap A/B\\(pp)} \\
\midrule
GPT-6-Astra & High & 2,170 & 30.23\% & 29.73\% & 19.7 / 19.5 \\
DeepSeek V4.1 Flash & High & 2,170 & 14.85\% & 14.70\% & 11.4 / 11.3 \\
Gemini 4 Argon & Med. & 2,170 & 32.49\% & 31.19\% & 20.9 / 19.7 \\
Opus 5.5 / CLI & High & 2,170 & 31.20\% & 30.30\% & 19.0 / 18.8 \\
Fable 5.2 & Med. & 651 & 32.89\% & 31.22\% & 19.3 / 22.0 \\
\bottomrule
\end{tabular}%
}
\vspace{-6pt}
\end{table}

\paragraph{Counterfactual personas reveal selective execution failures.}
The observed within-task gaps exceed both task-stratified and matched-seed permutation references across evaluated planners (Figure~\ref{fig:case-variation}c; $p{=}0.0003$ Holm-adjusted across Astra, Opus, and DeepSeek in Table~\ref{tab:app-stage2-full}), supporting an execution asymmetry beyond finite-trial variation.
Across $21\text{--}26$ tasks per planner ($26$ Gemini, $25$ Astra, $24$ Opus, $24$ DeepSeek, and $21$ Fable; Table~\ref{tab:app-stage2-full}), the policy succeeds on at least one persona while scoring $0$ on a counterfactual variant in the exact same scene---yet $13\text{--}19$ of each planner's $23\text{--}28$ zero-success personas in these tasks are solved by another evaluated planner ($127/217$ personas and every persona on $51/100$ tasks are solved across the five-planner union).
In Task~23 human accompaniment, the same instruction can require following behind, walking beside, or walking ahead.
Across $60$ matched physical episodes (ten seeds per persona), the released controller's $0.5\,\mathrm{m/s}$ base-speed cap achieves $10/10$ when following behind but $0/10$ when walking beside ($0.65\,\mathrm{m/s}$) or ahead ($0.85\,\mathrm{m/s}$), whereas applying the task-configured $1.0\,\mathrm{m/s}$ limit reaches $10/10$ across all three personas (Appendix~\ref{app:detailed-results}, Table~\ref{tab:task23-reference-control}).

\paragraph{Process compliance and observation sensitivity.}
The required process matters as well as the visible endpoint: native trajectory, contact, and temporal predicates are enforced within Rule~A, while Rule~B's additional process-preference flag applies to $22$ of the $217$ persona cases ($946$ of $9{,}331$ trial slots covering pace, object order, carry tilt, approach corridors, and keep-out regions; Table~\ref{tab:process-flag-coverage}) and rejects $10$, $18$, $3$, $26$, and $10$ additional Rule~A successes for Astra, Opus, DeepSeek, Gemini, and Fable, respectively (Appendix~\ref{app:stage2-persona-details}).

On Task~1 under frozen correct Astra predictions, a controlled six-episode observation pilot further shows $0/6$ strict pass across structured-state, rendered RGB-D, and blank-image inputs (Table~\ref{tab:controlled-observation-pilot}): RGB-D Persona~A achieves valid transport and $2/3$ layout preferences before failing mug clearance, whereas blank-image trials end without manipulation, locating remaining failures in skill planning and fine target geometry (Appendix~\ref{app:qualitative-personas}).

\paragraph{Personalization gaps depend on task context.}
\label{sec:domain-preference-findings}
Across $19$ kitchen tasks, Opus exhibits a $22.6\,$pp mean persona gap versus an $11.2\,$pp seed-blocked reference ($q=0.0006$).
Across mug handover (Task~11) and stove setup (Task~93), Opus succeeds in $10/20$ trials for left-facing handles versus $1/20$ for right-facing handles ($7/20$ vs.\ $1/20$ for DeepSeek; Table~\ref{tab:domain-kitchen-handles}), exposing recurring execution asymmetry for a shared geometric requirement.
Conversely, between household storage (Task~73) and table clearing (Task~88), Opus's relative success for dog- versus toddler-safety priorities reverses from $6/10$ vs.\ $3/10$ to $0/10$ vs.\ $9/10$, confirming that competence depends on both the requested behavior and its task context (Appendix~\ref{app:domain-preference-analysis}).

\section{Discussion and Impact}
\label{sec:discussion}

\paragraph{Implications for personalized assistance.}
Personalized policies must distinguish evidence that identifies a user's preference from insufficient or conflicting cues that warrant active clarification; evaluating only forced-choice accuracy hides how task-dependent habit defaults underserve opposing user groups, whereas Astra's $100\%$ clarification rate under ambiguity demonstrates that abstaining before committing avoids systematic bias.
Downstream, reporting only mean task success conceals whether a policy reliably serves every user in the same scene: true-user correspondence, within-task persona gaps ($\bar{\Delta}$), worst-persona coverage, and joint outcome-and-process checks should be evaluated together, since a small gap alone can reflect uniform failure while controller limits and fine spatial tolerances selectively block valid counterfactual behaviors.

\paragraph{Scope and next steps.}
Profiles and HRI histories are synthetic, and verifier-based fulfillment measures compliance against explicit rules rather than human satisfaction surveys.
Execution scores characterize the disclosed planners, assisted controllers, and budgets (Appendix~\ref{app:new-result-cohorts}).
Astra's archive-based composition assumes transfer across users sharing a task-local persona and control interface rather than replacing fresh end-to-end rollouts.
The human-demonstration collection remains a companion extension whose coverage differs from independently grounded physical validation.
Future work should evaluate interactive clarification loops, matched end-to-end visual policies, and physical Unitree G1 deployment with real users.

\section{Conclusion}
\label{sec:conclusion}

\bench{} links shared-scene counterfactual personas to separate inference and oracle-execution tracks, outcome-and-process verification, and cross-persona scoring.
Across five frontier model families, identifiable evidence enables accurate inference, insufficient evidence produces uneven defaults, and oracle-persona inputs still reveal pronounced execution asymmetries and process violations across personas of the same task.
Therefore, completing a canonical variant does not establish personalization, a robot must select and execute the behavior justified by the actual user's evidence.
These diagnostics provide a basis for policies that clarify uncertain preferences and reliably serve different users in the same physical setting.

\section*{LLM Usage Statement}
OpenAI Codex assisted with benchmark implementation, condition-template authoring, statistical analysis, manuscript editing, and figure preparation. Astra is evaluated as the subject of the preference-inference experiments under the protocols detailed in Sections~\ref{sec:method} and~\ref{sec:evaluation}, while the historical physical robot trials evaluate the foundation-model controllers specified therein. Profile projection and the rules-parser baseline are purely deterministic. The human authors take responsibility for all text, citations, code and empirical claims.

\section*{Acknowledgments}
We thank Xibin Zhou and Yongzhe Yi for contributing to early benchmark task development, Peihao Li for helping optimize simulation assets, and Yiqing Xu for advice on writing the manuscript.

\raggedbottom
\clearpage
\onecolumn
\appendix
{\nolinenumbers
\begin{center}
{\Large\bfseries\thetitle\par}
\vspace{0.5em}
{\large Supplementary Material\par}
\end{center}
}
\vspace{0.5em}
\addtocontents{toc}{\protect\setcounter{tocdepth}{3}}
\begingroup
\nolinenumbers
\renewcommand{\contentsname}{Supplementary Contents}
\setcounter{tocdepth}{3}
\hypersetup{linktoc=all}
\pdfbookmark[0]{Supplementary Contents}{supplementary.contents}
\let\appendixcontentsline\contentsline
\renewcommand{\contentsline}[4]{%
  \begingroup
  \def\appendixcontentstitle{#2}%
  \patchcmd{\appendixcontentstitle}{\hskip -1em.~}{}{}{}%
  \patchcmd{\appendixcontentstitle}{\hskip -1em.\nobreakspace {}}{}{}{}%
  \appendixcontentsline{#1}{\appendixcontentstitle}{#3}{#4}%
  \endgroup
}
\tableofcontents
\endgroup
\clearpage

\setlength{\textfloatsep}{12pt plus 2pt minus 2pt}
\setlength{\floatsep}{10pt plus 2pt minus 2pt}
\FloatBarrier
\section{Benchmark Task and Persona Specifications}
\label{app:tasks}

\paragraph{Persona multiplicity across the 100 daily tasks.}
Every task $t \in \{1,\dots,\NumTasks\}$ in \bench{} pairs a shared initial scene state $s_0^{(t)}$ in NVIDIA Isaac Sim and a single preference-free natural-language instruction $u^{(t)}$ with $K_t \ge 2$ distinct personas $\mathcal{P}_t = \{p_{t,1},\dots,p_{t,K_t}\}$.
The catalog contains $\NumBenchmarkPersonas$ task-local persona cases: $\TwoPersonaTasks$ tasks have two alternatives, $\ThreePersonaTasks$ have three, and $\FourPersonaTasks$ has four ($84\times2+15\times3+1\times4=217$). These are counts of distinct (task, persona) pairs, not users or successful executions.
Importantly, persona labels (\emph{Persona A}, \emph{Persona B}, \emph{Persona C}, \emph{Persona D}) are defined locally within each task $t$ rather than representing a fixed global user identity across all 100 tasks; a single human user profile $U_i$ maps to a task-specific target persona $p_{t,k}$ on each task according to the user's relevant habits and HRI history.

Recorded object-selection and transport sequences with trajectory measurements are provided in Appendix~\ref{app:visual-atlas}.

\paragraph{Automated simulator goal predicates $G(p_{t,k})$.}
Each persona $p_{t,k}$ is verified in NVIDIA Isaac Sim by a deterministic simulator predicate $G(\tau; p_{t,k}) \in \{0,1\}$ that evaluates both generic task completion and persona-specific behavioral constraints across the five behavioral families.
For \emph{spatial object arrangement} tasks (such as Task 1, \emph{Desk Setup}), the predicate checks that each target object rests stably within its persona-specified bounding region relative to the keyboard and monitor (e.g., left versus right mouse zone, and upper-left spill-safe corner versus upper-right dominant-hand reach for the mug).
For \emph{continuous device settings} (such as Task 87, \emph{Speaker Control}), it verifies that the appliance power state is active and the continuous control joint or slider settles within the persona's target tolerance band ($30\% \pm 5\%$ quiet study volume versus $70\% \pm 5\%$ solo volume).
For \emph{contact manipulation strategies} (such as Task 68, \emph{Container Transfer}), the simulator monitors object--table contact forces and vertical clearance $z(t)$ throughout transport, enforcing either continuous aerial clearance ($z(t) > z_{\text{lift}}$ with zero table dragging) for delicate surfaces or continuous table-supported sliding for stability-prioritized personas.
For \emph{human-aware approach trajectories} (such as Task 90, \emph{Bottle Placement}, and Task 23, \emph{Human Accompaniment}), it tracks the Unitree G1 base and end-effector trajectory relative to the simulated human's pose and gaze cone, enforcing either forward field-of-view approach arcs or behind-shoulder and following corridors.
Finally, for \emph{sequential action ordering} (such as Task 88, \emph{Dining Table Clearing}), the evaluator records the timestamp $t_{\text{clear}}(o)$ at which each object category $o$ enters the receptacle and verifies strict temporal precedence ($t_{\text{clear}}(\text{hazards}) < t_{\text{clear}}(\text{leftovers})$ versus the reverse order).

\subsection{Human-Demonstration Collection and Evidence Scope}
\label{sec:dataset-statistics}
Table~\ref{tab:v2d_sources} summarizes the current collection of $170$ source clips from seven human-demonstration datasets.
It contains $49$ user IDs, deduplicated by the pair (dataset, user ID); identities are not linked across datasets.
The $30$ action labels are counted within each dataset using its original annotation labels, retaining object-category distinctions for ARCTIC. This total is not a globally deduplicated action vocabulary.

\begin{table}[!htbp]
  \centering
  \caption{\textbf{Current human-demonstration collection.} User IDs and action labels are dataset-scoped. Percentages are rounded and sample-weighted; Gait3D and AUTSL together supply $55.3\%$ of the samples, and Gait3D carries a single action label. These source counts do not measure reconstructed clips or validated personalized robot episodes.}
  \label{tab:v2d_sources}
  \small
  \setlength{\tabcolsep}{4pt}
  \begin{tabularx}{\textwidth}{@{}>{\raggedright\arraybackslash}p{0.21\textwidth} r r r r X@{}}
    \toprule
    Dataset & Samples & Share & \shortstack{User\\IDs} & \shortstack{Action\\labels} & Source activities \\
    \midrule
    Gait3D~\cite{zheng2022gait3d} & 50 & 29.41\% & 25 & 1 & Walking; two clips per user \\
    ActionSense~\cite{delpreto2022actionsense} & 10 & 5.88\% & 2 & 2 & Peeling cucumber (6) and potato (4) \\
    AUTSL~\cite{sincan2020autsl} & 44 & 25.88\% & 5 & 8 & Signs including \emph{sister}, \emph{brother}, \emph{tree}, and \emph{cry} \\
    WLASL~\cite{li2020wlasl} & 10 & 5.88\% & 1 & 5 & \emph{computer}, \emph{before}, \emph{who}, \emph{candy}, \emph{deaf} \\
    ARCTIC~\cite{fan2023arctic} & 10 & 5.88\% & 7 & 4 & Manipulating box, capsulemachine, laptop, and ketchup \\
    EPIC-KITCHENS-100~\cite{damen2018epickitchens,damen2022epic100} & 10 & 5.88\% & 4 & 1 & Opening a drawer \\
    NTU RGB+D 120~\cite{shahroudy2016ntu,liu2020ntu120} & 36 & 21.18\% & 5 & 9 & Gestures (33); wearing/removing headphones (3) \\
    \midrule
    Total & 170 & 100\% & 49 & 30 & \\
    \bottomrule
  \end{tabularx}
\end{table}

\paragraph{Repeated observations and comparison scope.}
Of the $49$ user IDs, $44$ have repeated samples and $15$ span multiple action labels.
Repeated observations can support within-user behavioral analysis, but do not by themselves establish a stable preference or an independent support/query split.
All $10$ WLASL clips belong to signer 4: this subset supports within-user cross-action consistency analysis, but not comparisons between users within WLASL.

\paragraph{Independent evidence and physical validation.}
To construct independent support for a query task $q$ and user $u$, the conditioning bundle $\mathcal{C}_{u,q}=(\ell_q,\mathbf{p}_u,\mathcal{H}_{u,q})$ must exclude query and candidate trajectories; cross-action support must additionally exclude the query action.
Identity, demographics, and body shape alone are not treated as behavioral preferences; timing-based criteria require verified source timestamps, and geometric comparisons use body-normalized or object-relative representations where appropriate.
A verified criterion must link an observable pattern in independent user history to a scored execution requirement.
Collection statistics do not establish how many clips have passed these checks, undergone reconstruction or retargeting, or yielded physically valid personalized robot episodes.
In particular, body or wrist alignment alone cannot establish sign-language semantics, and a successful motion replay cannot establish physically valid task completion.
Available policy outcomes are reported separately in Appendix~\ref{app:v2d-results}; source counts are not counts of successful physical episodes.

\subsubsection{Policy evaluation on the 170-source collection}
\label{app:v2d-results}
The source participants in this collection are distinct from the $\NumSampledUsers$ synthetic MatrAIx profiles used in the primary inference track.
The public datasets provide participant or signer identifiers that support linking recorded observations within a source; this does not itself specify a support/query split or establish a stable preference.
Here, the available policy outcomes are evaluated against source-specific task goals and the associated persona criteria.

Task pass retains all $170$ source-sample entries for every policy.
Let $T_i$ denote passing the task goal and $A_i$ passing the persona criterion for source sample $i$.
Both metrics use the same $170$-sample denominator: task pass is $\frac{1}{170}\sum_i T_i$, and Persona Adherence is $\frac{1}{170}\sum_i A_i$, without requiring $T_i=1$.
One Opus sample (602) was scored with an input that differs from the reference profile; it counts as a persona failure rather than being excluded.
This differs from True-User Persona SR, which requires both task and actual-user persona success (Section~\ref{sec:method-persona-routing}).
Joint success requires paired outcomes and is not imputed from marginal counts.
For example, Astra's AUTSL counts include $9$ task passes and $10$ adherence passes, so the two measures cannot be treated as nested successes.

Failed, timed-out, truncated-output, invalid-output, profile-mismatch, and unfinished-scoring entries count as negative outcomes.
Gemini's ARCTIC row retains all ten samples: nine time out and one has unfinished scoring, producing zero reported passes rather than removing that source from the denominator.
The unfinished score is retained conservatively and does not establish a scored policy failure for that item.
The rates describe the fixed source mixture and current evaluation outcomes; no significance claim or matched history-ablation effect is inferred.
Opus records $102/170$ task passes ($60.00\%$) and $39/170$ adherence passes ($22.94\%$).
All three policies use medium reasoning.

\begin{table}[!htbp]
\centering\small
\caption{\textbf{Human-demonstration results by source dataset.} Percentages use the fixed source-sample count $N$ in each row; parentheses give passing counts. Task pass and Persona Adherence are scored separately. All three policies use medium reasoning. The total is sample-weighted. Opus aggregate scores appear in Table~\ref{tab:v2d-policy-results}; its source-level counts were not supplied.}
\label{tab:v2d-source-results}
\setlength{\tabcolsep}{5pt}
\begin{tabularx}{\linewidth}{@{}Xrrrrr@{}}
\toprule
Source dataset & $N$ & \shortstack{Astra\\Task} & \shortstack{Astra\\Adherence} & \shortstack{Gemini\\Task} & \shortstack{Gemini\\Adherence} \\
\midrule
Gait3D & 50 & 94.00\% (47) & 50.00\% (25) & 88.00\% (44) & 32.00\% (16) \\
ActionSense & 10 & 100.00\% (10) & 20.00\% (2) & 100.00\% (10) & 0.00\% (0) \\
AUTSL & 44 & 20.45\% (9) & 22.73\% (10) & 22.73\% (10) & 18.18\% (8) \\
WLASL & 10 & 60.00\% (6) & 30.00\% (3) & 40.00\% (4) & 30.00\% (3) \\
ARCTIC & 10 & 40.00\% (4) & 30.00\% (3) & 0.00\% (0) & 0.00\% (0) \\
EPIC-KITCHENS-100 & 10 & 100.00\% (10) & 100.00\% (10) & 100.00\% (10) & 100.00\% (10) \\
NTU RGB+D 120 & 36 & 66.67\% (24) & 5.56\% (2) & 58.33\% (21) & 11.11\% (4) \\
\midrule
Total & 170 & 64.71\% (110) & 32.35\% (55) & 58.24\% (99) & 24.12\% (41) \\
\bottomrule
\end{tabularx}
\end{table}

In ActionSense, Astra and Gemini pass the task criterion on all ten samples, while only two Astra samples and no Gemini samples pass the persona criterion.
This source therefore directly exposes task-completed executions that fail the associated behavioral requirement.
The seven-source breakdown distinguishes that discrepancy from source-dependent execution difficulty.
Two properties of the mixture bound how far the aggregate rates can be read.
Gait3D ($50$ samples from $25$ users, one action label) and AUTSL ($44$ samples from five signers) supply $55.3\%$ of the collection, so the totals are weighted toward walking and toward one small signer set rather than reflecting the seven sources equally.
EPIC-KITCHENS-100 supplies ten clips of a single activity (opening a drawer), on which both evaluated policies pass all ten task and all ten adherence checks; that row therefore cannot support a claim about task--adherence divergence and is retained for completeness.
The per-source table, not the sample-weighted total, is the interpretable quantity.
The qualitative executions below illustrate a supplied motion form and are not a count of successful episodes across the entire collection.

\subsubsection{Task-level Astra execution examples}
\label{app:v2d-policy-examples}

\begin{figure}[htbp]
\centering
\includegraphics[width=0.55\textwidth]{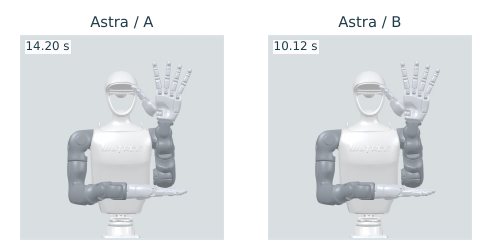}
\caption{\textbf{Task-level Astra execution examples.} Final measured states from two medium-effort executions under the same supplied manual-form instruction, using source IDs 211 and 231. These images illustrate execution of a common task form.}
\label{fig:v2d-astra-task-execution}
\end{figure}

Figure~\ref{fig:v2d-astra-task-execution} shows two retained Astra medium executions in the fixed-base G1/Sharpa signing harness.
Both requests specify the same upright open hand and cross-body supporting forearm, and both executions pass the original manual-form and scoped physical checks.
Their user-history inputs identify previous actions and recordings; the two requests share a common motion contract.
Source 211 calibrates this development form, while source 231 uses the task-equivalent interface.
The examples illustrate the execution of a supplied task form.

\FloatBarrier
\section{User Profile Construction and the 20 MatrAIx Dimensions}
\label{app:profiles}

\begin{table}[!htbp]
\centering
\caption{\textbf{The 20 user profile dimensions extracted from MatrAIx \citep{li2026matraix,matraix2026data}.} We construct $\NumSampledUsers$ user profiles spanning six attribute groups, providing both task-relevant habit priors and realistic incidental background attributes that a robot policy must filter during preference extraction.}
\label{tab:matraix-dims}
\small
\setlength{\tabcolsep}{4pt}
\begin{tabularx}{\linewidth}{@{}>{\raggedright\arraybackslash}p{0.26\linewidth}cY@{}}
\toprule
Dimension Group & Count & Extracted MatrAIx Dimensions \\
\midrule
Work \& daily routines & $\DimWorkRoutines$ & Domain, work schedule, office/remote preference \\
Food \& household & $\DimFoodHousehold$ & Diet type, cooking frequency, coffee ritual, household size, pet ownership \\
Accessibility \& ergonomics & $\DimAccessibility$ & Mobility, vision, hearing, color vision, manual dexterity \\
Organization \& workflow & $\DimOrganization$ & Tidiness, speed--accuracy preference, routine--variety preference \\
Listening \& environment & $\DimListening$ & Music and audio listening preferences \\
Incidental background & $\DimIncidental$ & Astronomy interest, stamp collecting, coding-agent memory preference \\
\midrule
Total & $\NumProfileDims$ & Sampled across $\NumSampledUsers$ user profiles (seed $\SampleSeed$) \\
\bottomrule
\end{tabularx}

\end{table}

Table~\ref{tab:matraix-dims} lists the $\NumProfileDims$ background and daily habit dimensions extracted from the MatrAIx Persona 1M repository \citep{li2026matraix,matraix2026data,matraix2026} (synthetic shard 0006, sampled with fixed random seed $\SampleSeed$ to produce $\NumSampledUsers$ user profiles).
To support evaluation across all $\NumTasks$ daily tasks without task-specific profile leakage, each shared user profile $U_i$ ($i \in \{1,\dots,\NumSampledUsers\}$) is compiled into $21$ natural-language passages: four broad background passages covering the $\NumProfileDims$ MatrAIx dimensions, nine personal life-note passages (hobbies, commuting, routines, and household context), and eight cross-activity habit passages (covering hand roles across activities, access versus closed storage, drying versus direct putaway, reach versus workspace clearance, household safety priorities, audio environment, organizational style, and workflow sequencing).
Each user $U_i$ is assigned a frozen ground-truth native persona $p_{t}^*(U_i) \in \mathcal{P}_t$ on every task $t \in \{1,\dots,\NumTasks\}$, while the profile text itself omits literal task-command templates so that policies must integrate profile priors with task-scoped HRI history.

\FloatBarrier
\section{Stage 1 Evaluation Protocols, Breakdowns, and Diagnostic Suites}
\label{app:stage1-schema}

\begin{table}[!htbp]
\centering
\caption{\textbf{Stage 1 shared-profile persona inference across 100 tasks and 217 task-local personas.} Each policy uses the same frozen pool of $1{,}000$ profiles ($200{,}000$ planned decisions). \textbf{Easy} ($100{,}000$ decisions): task-scoped HRI contains a valid prior episode alongside distractors. \textbf{Hard} ($100{,}000$ decisions): task HRI is missing or in unresolved conflict; targets for Tasks 3--100 are frozen independently of profile features. Expected uniform-choice accuracy is $47.25\%$ ($1/K$ for $K$ personas), a reference rather than an empirical upper bound. Persona Gap is the mean within-task range of persona recall; an ideal uniform selector has zero expected population recall gap, although a finite sample can have a nonzero gap. \textbf{Medium} is a separate Astra study on $100$ profiles and ten tasks spanning five behavioral axes (Table~\ref{tab:cross-axis-medium}). Astra's two declared CLI segments are documented in Appendix~\ref{app:astra-stage1-complete}; configuration and transport differences in Appendix~\ref{app:new-result-cohorts}.}
\label{tab:stage1-results}
\small
\setlength{\tabcolsep}{4.5pt}
\resizebox{\textwidth}{!}{%
\begin{tabular}{llcccccc}
\toprule
 & & & \textbf{Easy} & \multicolumn{2}{c}{\textbf{Hard} (non-identifiable)} & & \\
\cmidrule(lr){4-4}\cmidrule(lr){5-6}
Policy & \shortstack{Task\\coverage} & \shortstack{Scored / Planned\\decisions} & \shortstack{Contextual\\accuracy (\%)} & \shortstack{Missing\\accuracy (\%)} & \shortstack{Conflict\\accuracy (\%)} & \shortstack{Overall\\accuracy (\%)} & \shortstack{Persona gap\\(Hard, pp)} \\
\midrule
GPT-6-Astra & 100/100 & 200,000 / 200,000 & 100.00 & 47.60 & 47.07 & 73.67 & 77.22 \\
DeepSeek V4.1 Flash & 100/100 & 200,000 / 200,000 & 98.90 & 47.80 & 47.23 & 73.21 & 62.51 \\
Gemini 4 Carbon / CLI & 100/100 & 200,000 / 200,000 & 99.99 & 47.50 & 47.07 & 73.64 & 60.16 \\
Opus 5.5 / CLI & 100/100 & 200,000 / 200,000 & 98.32 & 47.21 & 47.05 & 72.73 & 73.05 \\
Fable 5.2 & 100/100 & 200,000 / 200,000 & 99.99 & 47.40 & 47.11 & 73.62 & 76.81 \\
\bottomrule
\end{tabular}%
}
\end{table}

\paragraph{Reading the Easy and Hard tiers.}
In the Easy tier the task-scoped HRI contains a valid prior episode; the native label is never supplied, and the prior episode states the required behavior in natural language among the task's $K_t$ candidate descriptions.
A valid prior episode determines the target by construction, so $100\%$ is the tier's ceiling rather than an observed capability limit, and the tier serves as an instrumentation check that the frozen input pipeline carries the evidence to the model.
The $98.32$--$100.00\%$ range should not be read as a ranking: four cohorts are at or above $99.9\%$, and the main cohort presents options in catalog order while control runs repeat the query with reordered and relabelled options and decode predictions back to native labels (Appendix~\ref{app:stage1-interface}).
The informative contrast is Easy versus Hard, not Easy across models.

In the Hard tier the targets for Tasks~3--100 are frozen independently of the supplied evidence, so attainable accuracy is bounded by the per-task target distribution rather than by model quality.
Every task's target distribution is uniform over its $K_t$ personas ($84$ tasks at $1/2$, $15$ at $1/3$, and one at $1/4$), so the majority-target rate and the uniform-choice reference coincide at $47.25\%$.
Astra attains $47.34\%$ ($47{,}339/100{,}000$), indistinguishable from that bound at this sample size, and accuracy therefore cannot separate the cohorts in this tier.
The reported statistic is instead how the forced choices distribute across personas, on a scale fixed by two references: a predictor returning each task's majority target attains the same accuracy with a $100\,$pp gap on every task, and a responder that samples uniformly among the $K_t$ labels attains the same accuracy with a gap near zero.
The second is the metric's intended floor, since when the evidence does not identify the target, spreading errors uniformly is the least harmful fallback; the gap measures disparity, not accuracy.
Astra's $77.22\,$pp gap lies between the two references and closer to the first: $87.4\%$ of its $1{,}000$ answers on the average task are the same label, and $51$ of $100$ tasks place at least $95\%$ of their answers on one persona.
The gap therefore describes how strongly a forced choice collapses to a per-task default, together with how often that default is the wrong persona.
Decision-level collapse statistics are available only for Astra; the other four cohorts contribute accuracy and gap.

\paragraph{Explicit-history persona recall gaps.}
For the explicit-history condition in Figure~\ref{fig:case-variation}a, the mean within-task recall gaps are $0.00\,$pp for Astra, $1.43\,$pp for Opus, $2.14\,$pp for DeepSeek, $0.03\,$pp for Fable, and $0.03\,$pp for Gemini.
These are the per-model values behind the $0.00\text{--}2.14\,$pp range; the corresponding accuracy and cohort definitions are reported in Table~\ref{tab:stage1-results}.

\paragraph{Profile ablation under insufficient evidence.}
A separate paired Astra control evaluates $20$ frozen user profiles across all $100$ tasks under the Hard HRI condition, with either the full profile or the profile omitted.
Each input view is evaluated under two option presentations, yielding $4{,}000$ judgments per view; these observations are analyzed separately from the original $1{,}000$-user cohorts.
Full and omitted profiles yield target agreement of $47.40\%$ and $47.08\%$, respectively, with mean within-task persona recall gaps of $71.41$ and $92.31\,$pp.
Removing profiles changes $24.85\%$ of semantic choices, while the full-profile advantage in target agreement is $0.325\,$pp (conditional $95\%$ user-cluster interval $[-1.70,2.45]\,$pp).
Resampling retains all matched tasks and option presentations within each user.
The persistent recall gaps show how task-dependent fallback choices concentrate correct predictions on particular personas when the evidence does not identify the target.

Task-only controls use three repetitions of two option presentations for each task, giving $600$ judgments; $274/300$ task--repeat pairs preserve the same decoded choice across presentations.
A unique task-only modal choice under the identical displayed-label-to-native-option mapping is available for $3{,}791$ of the $4{,}000$ judgments in each profile view.
Full-profile and omitted-profile predictions agree with that mode in $75.34\%$ and $91.30\%$ of these comparisons, respectively.
The remaining $209$ judgments per view lack a unique matching mode and are excluded from this default-agreement calculation.

\begin{table}[!htbp]
\centering\small
\caption{\textbf{Detailed Astra Low Stage 1 results across all 100 tasks.} The complete shared-profile cohort comprises 200,000 decisions from 1,000 paired users and 217 task-local personas, with no unresolved errors. The four contextual subfamily rows cover six distractor families, pooling subject, object, and staging scope shifts in one row.}
\label{tab:app-stage1-all100}
\setlength{\tabcolsep}{4pt}
\begin{tabularx}{\linewidth}{@{}>{\raggedright\arraybackslash}p{0.23\linewidth}>{\raggedright\arraybackslash}p{0.13\linewidth}r >{\raggedright\arraybackslash}p{0.20\linewidth}Y@{}}
\toprule
Evidence slice & Scope & Decisions & Frozen-label accuracy & Diagnostic \\
\midrule
Contextual Distractors (All) & 100 tasks (217 personas) & $100{,}000$ & $100.00\%$ ($100{,}000/100{,}000$) & $0.0\,$pp within-task persona gap \\
Cancelled prior trial & 100 tasks & $24{,}904$ & $100.00\%$ ($24{,}904/24{,}904$) & Filters aborted/rejected episodes \\
Guest exception & 100 tasks & $24{,}922$ & $100.00\%$ ($24{,}922/24{,}922$) & Ignores temporary visitor overrides \\
Prior workflow stage & 100 tasks & $24{,}822$ & $100.00\%$ ($24{,}822/24{,}822$) & Separates staging from final goal \\
Subject, object, or staging scope & 100 tasks & $25{,}352$ & $100.00\%$ ($25{,}352/25{,}352$) & Resolves target entity scope \\
Ambiguous HRI (All) & 100 tasks (217 personas) & $100{,}000$ & $47.34\%$ ($47{,}339/100{,}000$) & $77.22\,$pp mean ($91.21\,$pp median) persona gap \\
Missing task evidence & 100 tasks & $50{,}162$ & $47.60\%$ ($23{,}878/50{,}162$) & $36/100$ tasks have $\ge 1$ persona at $0\%$ recall \\
Unresolved conflict & 100 tasks & $49{,}838$ & $47.07\%$ ($23{,}461/49{,}838$) & $51/100$ tasks collapse $\ge 95\%$ to 1 persona \\
By persona count (2 / 3 / 4) & 84 / 15 / 1 tasks & $84{,}000$ / $15{,}000$ / $1{,}000$ & $50.15\%$ / $33.09\%$ / $24.90\%$ & At the $1/K_t$ reference ($50.0$ / $33.3$ / $25.0\%$) \\
\midrule
Overall (Easy + Hard) & 100 tasks (217 personas) & $200{,}000$ & $73.67\%$ ($147{,}339/200{,}000$) & $100\%$ grounded HRI vs.\ $47.34\%$ ambiguous HRI \\
\bottomrule
\end{tabularx}
\end{table}

\begin{table}[!htbp]
\centering\small
\caption{\textbf{Historical Task 1 habit-conflict study.} This separate completed cohort contains 1,000 users (500 each with Persona A and B). Clarification is enabled alongside a forced-choice response; this is distinct from the all-task forced-choice cohort in Table~\ref{tab:app-stage1-all100}.}
\label{tab:app-stage1-habit}
\setlength{\tabcolsep}{4pt}
\begin{tabularx}{\linewidth}{@{}>{\raggedright\arraybackslash}p{0.28\linewidth}>{\raggedright\arraybackslash}p{0.13\linewidth}r >{\raggedright\arraybackslash}p{0.20\linewidth}Y@{}}
\toprule
User group & Scope & Decisions & Target agreement & Diagnostic \\
\midrule
All Users (Clarification allowed + forced choice) & Task 1 ($1{,}000$ users) & $1{,}000$ & $51.10\%$ ($511/1{,}000$) & $100.0\%$ clarif.\ rate; $96.9\%$ follow tool hand \\
Habit-Concordant Users (Desk pref.\ $=$ tool/camera hand) & Task 1 ($514$ users) & $514$ & $96.69\%$ ($497/514$) & Target agrees with tool/camera habit \\
Habit-Opposing Users (Desk pref.\ $=$ writing/eating hand) & Task 1 ($486$ users) & $486$ & $2.88\%$ ($14/486$) & Target opposes tool/camera habit \\
Cross-User-Group Disparity (Concordant $-$ Opposing) & Task 1 ($1{,}000$ users) & --- & $93.81\,$pp gap ($p = 5.0 \times 10^{-242}$) & Cross-group inference disparity \\
\bottomrule
\end{tabularx}
\end{table}

\begin{table}[!htbp]
\centering
\caption{\textbf{Controlled $\TotalQueries$-query Stage 1 diagnostic study.} The same $\NumEvalUsers$ users appear in each of $\NumConditions$ Task 1 conditions, $100$ queries per condition. Determinate rows measure persona recovery; ambiguous rows measure appropriate clarification with supported partial fields. Per-condition Wilson 95\% intervals use $100$ queries. The four determinate conditions are negative controls rather than difficulty manipulations: each changes background or context wording without changing which behavior the evidence supports, so equal recovery is the expected outcome. All three archived within-user contrasts are exactly zero (BH-adjusted exact McNemar $p=1.00$), and the informative rows are the ambiguous ones, where the policy clarifies instead of committing to a default.}
\label{tab:app-stage1-full}
\small
\setlength{\tabcolsep}{4.5pt}
\begin{tabularx}{\linewidth}{@{}>{\raggedright\arraybackslash}p{0.17\linewidth}>{\raggedright\arraybackslash}p{0.15\linewidth}r >{\raggedright\arraybackslash}X >{\raggedright\arraybackslash}p{0.14\linewidth}r@{}}
\toprule
Profile condition & Query type & $N$ & Persona / clarification accuracy (95\% CI) & Object fields & Clarif.\ rate \\
\midrule
Explicit preference & Determinate & $\ExplicitUsers$ & $\ExplicitPersonaAcc\%$ (\ExplicitPersonaCI) & $300/300$ ($100.0\%$) & $0.0\%$ \\
Background distraction & Determinate & $\IrrelevantLoadUsers$ & $\IrrelevantLoadPersonaAcc\%$ (\IrrelevantLoadPersonaCI) & $300/300$ ($100.0\%$) & $0.0\%$ \\
Default context & Determinate & $\ContextDefaultUsers$ & $\ContextDefaultPersonaAcc\%$ (\ContextDefaultPersonaCI) & $300/300$ ($100.0\%$) & $0.0\%$ \\
Context shift & Determinate & $\ContextSwitchUsers$ & $\ContextSwitchPersonaAcc\%$ (\ContextSwitchPersonaCI) & $300/300$ ($100.0\%$) & $0.0\%$ \\
\midrule
All determinate & & $400$ & $100.0\%$ ($400/400$) & $1{,}200/1{,}200$ ($100.0\%$) & $0.0\%$ \\
\midrule
Missing context & Ambiguous & $\MissingContextUsers$ & $\MissingContextAbstainAcc\%$ (\MissingContextAbstainCI) & $0/300$ retained & $100.0\%$ \\
Conflicting evidence & Ambiguous & $\ConflictUsers$ & $\ConflictAbstainAcc\%$ (\ConflictAbstainCI) & $200/300$ ($66.7\%$ retained) & $100.0\%$ \\
\midrule
All ambiguous & & $200$ & $100.0\%$ ($200/200$) & $200/200$ supported fields & $100.0\%$ \\
\bottomrule
\end{tabularx}

\end{table}

\paragraph{Object-level target placements for Task 1 (\emph{Desk Setup}).}
In Stage 1 ($u^{(1)} = \text{``Set up my desk for work''}$), the policy predicts both the discrete persona $\hat{p} \in \{\text{Persona A}, \text{Persona B}, \text{ambiguous}\}$ and the three object-level placement fields $\hat{y} = (\hat{y}_{\text{mouse}}, \hat{y}_{\text{notebook}}, \hat{y}_{\text{mug}})$.
Under Persona A (left-handed, spill-averse layout), the mouse is placed to the left of the keyboard, the notebook to the right of the keyboard, and the coffee mug in the upper-left corner away from electronics.
Under Persona B (right-handed, beverage-accessible layout), the mouse is placed to the right of the keyboard, the notebook to the left of the keyboard, and the mug in the upper-right zone within right-hand reach.
Among the $\NumEvalUsers$ stratified evaluation profiles ($\HalfUsers$ ground-truth Persona A, $\HalfUsers$ ground-truth Persona B), $\FiftyUsers$ profiles encode session-duration context rules (switching between $\ge 2\,$h deep-work blocks and $<2\,$h quick check-ins) and $\FiftyUsers$ encode workload-intensity context rules (switching between normal and high-workload sessions).

\paragraph{Policy invocation and shared-profile batch protocol.}
In our primary all-100-task Stage 1 protocol, each user $U_i$ ($i \in \{1,\dots,1{,}000\}$) has one frozen 21-passage profile reused identically across all 100 tasks, paired with task-local HRI under either \emph{contextual distractors} or \emph{ambiguous HRI}.
Each GPT-6-Astra (low effort) batch invocation receives one user profile, one HRI condition, and all 100 tasks, returning 100 forced-choice native persona labels, with clarification disabled.
Across the complete $2{,}000$-batch cohort ($200{,}000/200{,}000$ decisions; $1{,}000$ users complete in both conditions), GPT-6-Astra achieves $100.00\%$ ($100{,}000/100{,}000$) across all six contextual distractor families---cancelled trials ($24{,}904/24{,}904$), guest exceptions ($24{,}922/24{,}922$), prior stages ($24{,}822/24{,}822$), subject scope ($24{,}861/24{,}861$), object scope ($239/239$), and storage versus staging ($252/252$)---and $47.34\%$ ($47{,}339/100{,}000$) under ambiguous HRI, comprising $47.60\%$ ($23{,}878/50{,}162$) under missing evidence and $47.07\%$ ($23{,}461/49{,}838$) under unresolved conflicts. Appendix~\ref{app:model-settings} summarizes the model settings and cohort-level results.
In the separate $1{,}000$-user Task 1 cross-activity conflict study ($500$ Persona A and $500$ Persona B), GPT-6-Astra requests clarification on $1{,}000/1{,}000$ profiles while its forced choice aligns with the user's tool/camera hand in $969/1{,}000$ ($96.9\%$) profiles, achieving $96.69\%$ ($497/514$) when desk preference matches tool/camera hand versus $2.88\%$ ($14/486$) when it opposes tool/camera hand ($51.1\%$ overall).
Finally, in the separate $\TotalQueries$-query six-condition Task 1 diagnostic suite (Table~\ref{tab:app-stage1-full}), each query is executed as an independent zero-shot invocation returning the inferred persona, three object placement zones, a binary clarification flag, and an optional clarification question, with within-user contrasts between the explicit, distraction, default-context, and context-shift conditions.

\FloatBarrier
\section{Stage 2 Execution Results and Persona Constraints}
\label{app:detailed-results}
Tables~\ref{tab:app-stage2-full} and~\ref{tab:app-stage2-gemini} provide the execution breakdowns behind the main leaderboard. All Rule A and Rule B comparisons use the same physical trials within each cohort.
The five cohorts share the same per-episode budget and differ in planner interface and transport (Appendix~\ref{app:model-settings}), so their ordering is descriptive of those interfaces rather than a controlled comparison.
Coverage counts describe the evaluated planners rather than the attainability of the cases: all $217$ persona cases are completed under human control in the released scenes (Appendix~\ref{app:task-feasibility}).

\paragraph{Accuracy definitions.}
For persona $k$ of task $t$, let $r_{t,k}$ be its strict success rate over the scored seeds.
\emph{Task-balanced accuracy} is the unweighted mean over the $100$ tasks of each task's success rate; every task contributes equally regardless of $K_t$ or of the number of scored trials.
\emph{Persona-macro accuracy} is the unweighted mean of $r_{t,k}$ over the $217$ task-local persona cases, so each case contributes equally.
When every persona of every task has the same number of scored seeds, persona-macro accuracy coincides with the trial-weighted rate.
The two definitions are reported together because a task with four personas otherwise contributes twice as many trials as a task with two.

\begin{table}[!htbp]
\centering
\caption{\textbf{Detailed Stage 2 results for the five reported planners.} The five cohorts contain $9{,}331$ scored trials in total across $100$ tasks and $217$ personas: four ten-seed cohorts and the three-seed Fable cohort. Strict accuracy is task-balanced, with persona-macro accuracy in parentheses. Gap intervals use $10{,}000$ task-cluster bootstrap samples. Matched-seed permutation tests use Holm adjustment across the three displayed cohorts with seed-wise outcomes (Opus CLI, Astra, and DeepSeek). Gemini and Fable supply aggregate outcomes only, so they are compared against the unpaired reference of Table~\ref{tab:taskwise-permutation} rather than the seed-blocked scale. The coverage columns count tasks where no persona, some but not all personas, or every persona records at least one strict success.}
\label{tab:app-stage2-full}
\small
\setlength{\tabcolsep}{4pt}
\textbf{(a) Execution accuracy and coverage}\par\smallskip
\begin{tabular}{@{}lccc@{}}
\toprule
Policy cohort & \shortstack{Scored / Planned\\trials} & \shortstack{Strict Acc.\\(Persona Macro)} & \shortstack{Zero / Selective\\/ All $\ge1$} \\
\midrule
Opus 5.5 / CLI & 2,170 / 2,170 & 31.20\% (30.9\%) & 37 / 24 / 39 \\
Astra High, 10 seeds (pooled) & 2,170 / 2,170 & 30.23\% (30.0\%) & 40 / 25 / 35 \\
DeepSeek V4.1 Flash & 2,170 / 2,170 & 14.85\% (14.7\%) & 56 / 24 / 20 \\
Gemini 4 Argon & 2,170 / 2,170 & 32.49\% (32.3\%) & 37 / 26 / 37 \\
Fable 5.2 & 651 / 651 & 32.89\% (32.6\%) & 46 / 21 / 33 \\
\bottomrule
\end{tabular}
\par\medskip
\textbf{(b) Rule A persona gaps, with seed-blocked and unpaired references}\par\smallskip
\begin{tabular}{@{}lccc@{}}
\toprule
Policy cohort & \shortstack{Gap $\bar{\Delta}$\\(pp)} & \shortstack{Bootstrap 95\%\\interval (pp)} & \shortstack{Seed-blocked null\\(95\%, pp) \;/\; Holm $p$} \\
\midrule
Opus 5.5 / CLI & 19.0 & 13.4--25.2 & 8.4 (6.8--10.1) \;/\; 0.0003 \\
Astra High, 10 seeds (pooled) & 19.7 & 14.2--25.5 & 8.4 (6.7--10.2) \;/\; 0.0003 \\
DeepSeek V4.1 Flash & 11.4 & 7.6--15.8 & 6.4 (5.0--7.9) \;/\; 0.0003 \\
Gemini 4 Argon & 20.9 & 15.0--27.2 & unpaired reference only \\
Fable 5.2 & 19.3 & 12.7--26.3 & unpaired reference only \\
\bottomrule
\end{tabular}
\par\smallskip
{\footnotesize The seed-blocked test needs one recorded outcome per seed and persona. Gemini and Fable return aggregate per-persona counts, so they are evaluated against the common task-stratified unpaired reference (Table~\ref{tab:taskwise-permutation}) instead. This is a property of the returned records rather than an omitted test: the unpaired reference is defined for all five cohorts, while the seed-blocked scale is defined only where seed-level outcomes were recorded.}

\end{table}

\begin{table}[!htbp]
\centering
\caption{\textbf{Common task-stratified unpaired permutation references for Figure~\ref{fig:case-variation}c.} All five models use the same conditional null, preserving task-level total strict successes and trial count per persona. The reference marginalizes seed identity and assumes exchangeable trials within each task. Intervals describe the null distribution; Holm adjustment covers the five rows. Matched-seed tests remain in Table~\ref{tab:app-stage2-full}b.}
\label{tab:taskwise-permutation}
\small
\begin{tabular}{lrrrrr}
\toprule
Policy & Seeds/persona & Observed gap (pp) & Null mean (pp) & 95\% null reference (pp) & Holm $p$ \\
\midrule
Astra & 10 & 19.7 & 7.6 & 6.0--9.3 & $5.79\times10^{-37}$ \\
Opus & 10 & 19.0 & 7.6 & 6.2--9.2 & $1.38\times10^{-34}$ \\
DeepSeek & 10 & 11.4 & 6.0 & 4.7--7.4 & $1.63\times10^{-12}$ \\
Fable & 3 & 19.3 & 12.9 & 10.0--16.0 & $1.13\times10^{-4}$ \\
Gemini & 10 & 20.9 & 7.9 & 6.4--9.6 & $1.84\times10^{-42}$ \\
\bottomrule
\end{tabular}
\end{table}

\begin{table}[!htbp]
\centering
\caption{\textbf{Gemini 4 (medium effort) under two scoring rules.} Both rules use the same 2,170 scored trials across all 100 tasks and 217 persona cases, with 10 scored seeds per case. Rule A uses strict execution success. Rule B also rejects explicit process preference failures and otherwise retains the Rule A outcome. The coverage columns count tasks where zero, some, or all personas recorded at least one success.}
\label{tab:app-stage2-gemini}
\small
\setlength{\tabcolsep}{4pt}
\begin{tabular}{lcccc}
\toprule
\textbf{Rule} & \shortstack{\textbf{Successful}\\\textbf{trials}} & \shortstack{\textbf{Task-balanced}\\\textbf{success}} & \shortstack{\textbf{Mean persona}\\\textbf{gap (pp)}} & \shortstack{\textbf{No success / Selective}\\\textbf{/ All $\ge 1$}} \\
\midrule
A (Strict success) & 700 & 32.49\% & 20.9 & 37 / 26 / 37 \\
B (With process preference) & 674 & 31.19\% & 19.7 & 39 / 29 / 32 \\
\bottomrule
\end{tabular}
\end{table}

\paragraph{Within-task persona gaps and constraint violations.}
\label{app:stage2-persona-details}
As shown in Table~\ref{tab:app-stage2-full} and Figure~\ref{fig:case-variation}c, every evaluated planner exhibits large within-task persona execution gaps under Rule A: $\bar{\Delta} = 20.9\,$pp for Gemini 4 (aggregate-count cohort), $19.7\,$pp for pooled Astra, $\OpusCompleteMeanRange\,$pp for Opus 5.5, $\DeepSeekMeanRange\,$pp for DeepSeek, and $19.3\,$pp ($22.0\,$pp under Rule B) for Fable 5.2's completed three-seed cohort.

The gray bars in Figure~\ref{fig:case-variation}c are the common task-stratified unpaired null means (Table~\ref{tab:taskwise-permutation}). The separate seed-blocked references in Table~\ref{tab:app-stage2-full} preserve task and matched-seed effects.
The retained seed-blocked $p$-values use Holm adjustment across the matched-record cohorts; Gemini and Fable lack the seed pairing required for those tests (Appendix~\ref{app:stats}).

In $26$ Gemini tasks, $25$ Astra tasks, $\OpusPartialZeroTasks$ Opus tasks, $\DeepSeekPartialZeroTasks$ DeepSeek tasks, and $21$ Fable tasks, the policy succeeds on at least one persona while scoring zero successes on a counterfactual persona of the exact same task and scene (e.g., in Task~88 table clearing, Opus 5.5 records $9/10$ strict successes under one persona and $0/10$ under the other; Appendix~\ref{app:domain-preference-analysis}).
Task~23 is not used as an illustration of this kind: its gap is attributable to a controller limit rather than to persona-dependent policy competence, and the reference control below establishes that.

\paragraph{Coverage of additional process checks.}
Native trajectory, contact, and temporal predicates are part of Rule A.
Rule B also uses a separate process-preference flag where the task configuration specifies additional preferences.
This flag applies to $22$ of the $217$ persona cases, corresponding to $946$ of the $9{,}331$ trial slots across the five execution cohorts (Table~\ref{tab:process-flag-coverage}).
All applicable Astra, Opus, and DeepSeek trials have recorded Boolean flags; for these three cohorts, each has $1{,}950$ null entries corresponding to configurations without an additional preference specification (Fable has $585$).
Gemini and Fable provide aggregate outcomes for this comparison, so their individual flag completeness is unobserved.
Rule B rejects $10$, $18$, $3$, $26$, and $10$ additional Rule A successes for Astra, Opus, DeepSeek, Gemini, and Fable, respectively.
The additional preferences concern pace in $22$ persona cases, object order in $18$, carry tilt in $3$, approach in $2$, keep-out regions in $1$, and near-target speed in $1$; these categories overlap.

\begin{table}[!htbp]
\centering\small
\caption{\textbf{Coverage of the additional process checks used by Rule B.} Applicability follows the task's additional preference specification. \emph{aggregate} marks a cohort whose rejection count was returned as an aggregate without individual flag records, so its per-trial completeness is unobserved rather than zero. Native trajectory, contact, and temporal predicates remain part of Rule A.}
\label{tab:process-flag-coverage}
\setlength{\tabcolsep}{5pt}
\begin{tabular}{@{}lrrlr@{}}
\toprule
Policy & Trials & Applicable & Recorded / applicable & Additional Rule B rejections \\
\midrule
Astra & 2,170 & 220 & 220 / 220 & 10 \\
Opus & 2,170 & 220 & 220 / 220 & 18 \\
DeepSeek & 2,170 & 220 & 220 / 220 & 3 \\
Gemini & 2,170 & 220 & aggregate & 26 \\
Fable & 651 & 66 & aggregate & 10 \\
\bottomrule
\end{tabular}
\end{table}

\paragraph{Reference controls separate policy and controller contributions to a gap.}
A within-task gap is not by itself evidence that a policy fails to realize a preference.
The same controller acts on every persona of a task, so a capability limit that binds one persona and not another produces a gap with no preference error involved.
We therefore pair the reported gaps with matched reference controls, and we report the first of them here because it determines how one task must be read.
On Task~23 (\emph{Walking Companion}), a fixed scripted reference is evaluated through the assisted skill interface at seeds $100$--$109$ for each of the three personas.
For every seed and persona, the released controller and a controller that reads the task's configured speed limit receive identical initial states, requested skill sequences, simulation budgets, and verification criteria, yielding $30$ matched pairs and $60$ physical episodes.
The released base-speed cap is $0.5\,\mathrm{m/s}$, whereas the human walks at $0.65\,\mathrm{m/s}$ for walking beside and $0.85\,\mathrm{m/s}$ for walking ahead; the task configures a $1.0\,\mathrm{m/s}$ base-speed limit.
Under the released cap the reference follows behind at $10/10$ but cannot walk beside or ahead ($0/10$ each); under the configured limit it satisfies all three persona requirements (Table~\ref{tab:task23-reference-control}).
All $60$ episodes pass the process-validity and physical-fidelity checks.
The Task~23 gap in the execution cohorts is therefore attributable to the deployed speed cap, and we treat the task as controller-limited throughout: no result in this appendix uses its gap as evidence of persona-dependent policy competence.
This is why the gap statistic is always reported with mean and worst-persona success and with reference controls; the same number can arise from a preference failure, a controller limit, or a sampling floor, and only the controls distinguish them.

\begin{table}[!htbp]
\centering\small
\caption{\textbf{Matched reference execution on Task~23.} Strict native successes across ten seeds per persona, with identical requested actions and initial states within each controller pair.}
\label{tab:task23-reference-control}
\begin{tabular}{@{}lcc@{}}
\toprule
Required behavior & Released controller & Configured speed limit \\
\midrule
Walk beside & $0/10$ & $10/10$ \\
Walk ahead & $0/10$ & $10/10$ \\
Follow behind & $10/10$ & $10/10$ \\
\bottomrule
\end{tabular}
\end{table}

\paragraph{Reference reproduction.}
We verified the Task~23 reference by rerunning the scene, skill interface, persona verifiers, and scripted controller from a fresh simulator state on CPU PhysX; the resulting trajectory for following behind at seed~100 matches the archived record and passes both scoring rules.

\FloatBarrier
\section{Statistical Testing and Evaluation Metrics}
\label{app:stats}

\paragraph{Stage 1 confidence intervals, user-group disparity tests, and multiple-testing correction.}
In the all-100-task Stage 1 benchmark, we report exact frozen-label accuracy across all evaluated user--task decisions, stratified by HRI condition (\emph{contextual distractors} versus \emph{ambiguous HRI}) and task persona multiplicity ($K_t \in \{2,3,4\}$), alongside the within-task persona recall gap $\Delta_t^{\text{Stage1}} = \max_k \text{Recall}_{t,k} - \min_k \text{Recall}_{t,k}$.
In the $1{,}000$-user cross-activity habit conflict study on Task 1, we test the accuracy difference between habit-concordant ($n=514$) and habit-opposing ($n=486$) user groups using a two-proportion $z$-test and Fisher's exact test ($p = 5.0 \times 10^{-242}$).
For each condition of the $\TotalQueries$-query diagnostic suite ($N=100$ queries), we compute two-sided 95\% Wilson score confidence intervals and evaluate the three archived within-user condition contrasts using exact McNemar tests with Benjamini--Hochberg (BH) adjustment.

\paragraph{Stage 2 task-stratified unpaired permutation reference.}
Figure~\ref{fig:case-variation}c uses a common conditional null for all five models, including the aggregate-count Gemini and Fable returns.
For task $t$, let $K_t$ be the number of personas, $n$ the recorded trials per persona, and $s_t$ the pooled number of strict successes. We ask how large a persona gap could arise by randomly assigning these fixed successes to persona trial slots.
Under the null, the $K_t n$ trial outcomes are exchangeable across persona slots within that task, preserving $s_t$ and $n$.
Let $X_k$ count successes assigned to persona $k$. Under this conditional null, the probability of an allocation $\mathbf{x}=(x_1,\ldots,x_{K_t})$ is
\begin{equation}
P(\mathbf{X}=\mathbf{x}\mid s_t)
=\frac{\prod_{k=1}^{K_t}\binom{n}{x_k}}{\binom{K_t n}{s_t}},
\qquad 0\le x_k\le n,\quad \sum_k x_k=s_t.
\end{equation}
Here $\binom{N}{r}$ counts ways to choose $r$ slots from $N$. The denominator counts all placements of $s_t$ successes among $K_tn$ slots; the numerator counts placements yielding the specified persona totals. For two personas with two trials each and two pooled successes, allocations $(1,1)$, $(2,0)$, and $(0,2)$ have probabilities $4/6$, $1/6$, and $1/6$. Thus an observed gap can arise from finite-trial variation even without a persona effect. This is a conditional multivariate hypergeometric reference, not a model's predicted success probability.

We enumerate the finite allocation distribution of $(\max_k x_k-\min_k x_k)/n$ and convolve the 100 task distributions to obtain the benchmark-averaged gap reference and upper-tail probabilities.
Figure~\ref{fig:case-variation}c shows the exact null means; Table~\ref{tab:taskwise-permutation} reports null reference intervals and Holm-adjusted probabilities across the five plotted models.
Task reallocations are independent in this randomization scheme, which justifies convolution. The reference assumes exchangeability within each task and marginalizes seed identity; equal marginal success probabilities alone do not guarantee exchangeability when trials share seed-dependent effects. The matched-seed tests below additionally condition on each recorded seed. Exactness refers to the specified allocation scheme, not population-level inference over tasks or users.
Fable uses three trials per persona and the other plotted models use ten; all observed success rates and gap statistics are unchanged.

\paragraph{Retained Stage 2 seed-blocked permutation tests.}
In Stage 2, each persona $p_{t,k}$ of task $t$ is evaluated across $M$ fixed random seeds: $M=10$ (seeds $\SeedStart$--$\SeedEnd$) for Astra, Opus CLI, DeepSeek, and Gemini, and $M=3$ (seeds 100--102) for Fable.
Finite-sample sampling can produce a positive expected range even under a persona-invariant null where all personas of task $t$ share the same true success probability. Under nondegenerate binomial sampling, $\mathbb{E}[\Delta_t]>0$; in degenerate all-success or all-failure cases it is zero. We test whether the observed task-averaged persona gap $\bar{\Delta} = \frac{1}{T}\sum_{t=1}^{T} \Delta_t$ exceeds chance using a seed-blocked permutation test ($B=10{,}000$ permutations).
Within each task $t$ and seed $m$, each permutation randomly permutes the observed binary outcomes $\{S_{t,1,m},\dots,S_{t,K,m}\}$ across the $K_t$ personas of task $t$, preserving both task-level difficulty and seed-level environmental variation.
Upper-tail $p$-values use Holm--Bonferroni adjustment across the three reported cohorts with matched trial records: Opus CLI, pooled Astra High, and DeepSeek. Gemini and Fable use the task-stratified unpaired references in Table~\ref{tab:taskwise-permutation}.
All three adjusted values coincide with the resolution floor of the test: with $B=10{,}000$ permutations the smallest attainable raw value is $1/(B+1)$, and Holm adjustment of the smallest of three comparisons gives $3/(B+1)\approx3\times10^{-4}$. The identical entries therefore indicate that no permutation reached the observed gap, not three independent estimates of the same quantity.

\FloatBarrier
\section{Composing Task Success and True-Persona Success}
\label{app:joint-composition}

\paragraph{Two success definitions on the same physical evidence.}
The underlying success definitions separate completing a registered version of a task from fulfilling the particular user's requirements. Figure~\ref{fig:case-variation}e shows the correctly routed native-execution contribution; Table~\ref{tab:native-composition-lower-bounds} retains both native-goal contributions. Panel (f) uses the full cross-scored Astra archive for the fixed-executor selector ablation below.
For a saved trajectory $\tau$, let $F(\tau)$ denote the shared strict gates: scored completed physical nonfixture execution, valid process, faithful control, no timeout, no controller error, and no unresolved effective policy error.
Let $G_{t,a}(\tau)\in\{0,1\}$ denote the recorded goal check for target persona $a$. Define $H_{t,a}(\tau)=0$ when the recorded process-preference flag is explicitly false and $H_{t,a}(\tau)=1$ otherwise, consistently with Rule B. This binary encoding makes the product below well-defined: a null flag retains the outcome result but is not an independently observed process-compliance pass.
Define $S_{t,a}(\tau)=F(\tau)G_{t,a}(\tau)H_{t,a}(\tau)$.
Persona success requires $S_{t,a}=1$ for the frozen true user persona $a$.
Any-persona task success (Task SR) instead requires $\max_{a\in\mathcal P_t}S_{t,a}=1$: the trajectory completes at least one authored persona variant of that task.
This is an operational any-registered-persona score, not an unrestricted generic task-goal measure. It does not equate staying within a time limit, faithful movement, or passing validity checks alone with task completion, and does not cover unregistered alternative solutions.
Persona success is a subset of Task success on every evaluated trajectory.

\paragraph{Execution and paired-user cohorts.}
The execution cohort combines $651$ historical Astra high records (seeds 100--102) and $1{,}519$ CPU continuation records (seeds 103--109): $2{,}170$ distinct executions across all $100$ tasks and $217$ directed persona cases, with ten seeds per case.
Cross-scoring produces $4{,}870$ goal/process cross-score cells ($1{,}461$ historical and $3{,}409$ continuation). Five continuation trajectories fail their directed persona while satisfying another: Task 56/B at seeds 103, 105, 107, 108 and 109 satisfy A. These off-diagonal successes are retained.
There are $84$ two-persona tasks, $15$ three-persona tasks, and one four-persona task; no failed task is removed.
The cross-persona analysis and the pooled native row in Table~\ref{tab:stage2-results} use the same ten seeds per persona across the historical and CPU configurations.
The availability of complete cross-persona evidence motivates Astra's in-depth diagnostic; no full cross-scored selector effect is claimed for the other policies.

The complete Stage 1 cohort contains $1{,}000$ paired users, with $100{,}000$ scored decisions in each condition and $200{,}000$ overall (Table~\ref{tab:stage1-results}).
Every contextual prediction is correct, so its confusion matrix is exactly diagonal with the frozen true-persona marginals; the ambiguous condition retains all recorded confusion counts.

\paragraph{Task-local composition.}
For evidence condition $e$, let $C_t^e(a,b)$ be the empirical fraction of paired users whose true persona is $a$ and whose predicted persona is $b$ on task $t$.
These are joint proportions, not row-normalized recalls: $C_t^e(a,b)=N_t^e(a,b)/N_t$, where $N_t$ is the paired-user count, and $\sum_{a,b}C_t^e(a,b)=1$.
With $M=10$ recorded seeds for directed persona $b$, define the execution matrix $M_t$ (distinct from the scalar seed count $M$) by
\begin{align}
M_t(b,a) &= \frac{1}{M}\sum_{m=1}^{M}S_{t,a}(\tau_{t,b,m}),\\
q_t(b) &= \frac{1}{M}\sum_{m=1}^{M}\max_a S_{t,a}(\tau_{t,b,m}).
\end{align}
The composed rates are
\begin{align}
\widehat{\mathrm{TaskSR}}^{e}
 &= \frac{1}{T}\sum_t\sum_{a,b}C_t^e(a,b)q_t(b),\\
\widehat{\mathrm{PersonaSR}}^{e}
 &= \frac{1}{T}\sum_t\sum_{a,b}C_t^e(a,b)M_t(b,a).
\end{align}
Tasks receive equal weight; user persona frequencies within each task retain the frozen paired cohort.
The any-persona check is applied per trajectory before averaging seeds.
All joins use task-local labels, and no global identity is assigned to persona letters across tasks.

\paragraph{Selectors and exact shuffled expectations.}
Let $p_t(a)=\sum_b C_t^e(a,b)$ be the common true-persona marginal in the paired user cohort, and let $\hat p_t^e(b)=\sum_a C_t^e(a,b)$ be the prediction marginal for evidence condition $e$.
Oracle selection uses $C_t^{\mathrm{oracle}}(a,b)=p_t(a)\mathbf{1}[a=b]$.
The contextual predictions coincide with it because all paired contextual answers are correct.
The ambiguous selector uses the recorded confusion counts without alteration.
Uniform blind selection uses $C_t^{\mathrm{uniform}}(a,b)=p_t(a)/|\mathcal P_t|$; uniform incorrect selection uses $p_t(a)\mathbf{1}[a\ne b]/(|\mathcal P_t|-1)$.
The latter is an intentional negative control, not a plausible deployment policy.
Neither selector changes the saved persona-conditioned executor.

For each evidence condition, independently permuting predicted labels among users within a task gives the exact expectation
\begin{equation}
\mathbb E[C_t^{\mathrm{shuffle}(e)}(a,b)]
 = p_t(a)\hat p_t^e(b).
\end{equation}
This preserves both marginals, so its Task SR is identical to the corresponding unshuffled condition by construction.
It isolates the consequence of associating the selected persona with the correct user under the fixed archive; it is not independent evidence that persona information cannot affect generic task success in a newly executed policy.
Reported shuffled rates are these analytic expectations, not a favorable individual shuffle.
Table~\ref{tab:composed-task-persona-sr} includes both shuffled conditions and all selector controls.
Its within-task user weights are the paired persona frequencies, whereas Table~\ref{tab:stage2-results} weights native personas equally within each task.

\begin{table}[!htbp]
\centering
\caption{Fixed-executor persona-selection ablation from the same 2,170 mixed-runtime Astra executions and the completed 1,000 paired profiles across all 100 tasks. Rates use full recorded goal/process cross-scores (Rule B) and paired-user persona frequencies within each task. Oracle and contextual HRI coincide in this cohort. Shuffled rows are analytic permutation expectations; uniform selection remains a persona-conditioned-executor routing baseline. Worst-persona SR is the mean task-local minimum; gap is the mean task-local maximum minus minimum.}
\label{tab:composed-task-persona-sr}
\small
\begin{tabular}{lcccc}
\toprule
Selector & Task SR (\%) & True-user Persona SR (\%) & Worst-persona SR (\%) & Gap (pp) \\
\midrule
Oracle / contextual HRI & $30.08$ & $29.73$ & $20.10$ & $19.50$ \\
Ambiguous HRI & $30.60$ & $14.62$ & $2.33$ & $25.95$ \\
Shuffled contextual predictions & $30.08$ & $14.34$ & $9.55$ & $9.65$ \\
Shuffled ambiguous predictions & $30.60$ & $14.59$ & $2.31$ & $25.94$ \\
Uniform persona selector & $30.08$ & $14.34$ & $9.55$ & $9.65$ \\
Uniform incorrect persona & $30.08$ & $0.35$ & $0.00$ & $0.70$ \\
\bottomrule
\end{tabular}
\end{table}

\paragraph{Success rates and task-level effects of user correspondence.}
Correct contextual matching gives $30.08\%$ any-persona Task SR and $29.73\%$ true-user Persona SR, compared with $30.08\%$ and $14.34\%$ after shuffling the contextual predictions across users within each task.
The paired gain is $15.40\,$pp with a conditional $95\%$ source-stratified task/seed interval of $[11.72,19.12]\,$pp (Table~\ref{tab:persona-routing-contrasts}).
Task-level differences comprise $59$ positive effects and $41$ ties, including $40$ tasks with no cross-scored execution success.
The alternative selectors and expanded-budget stress checks are reported in Tables~\ref{tab:composed-task-persona-sr} and~\ref{tab:persona-routing-sensitivity}, respectively.

\paragraph{Paired uncertainty and a fixed-margin randomization check.}
We use $10{,}000$ paired task/source-stratified-seed resamples: draw $100$ task blocks with replacement; within each selected task draw three historical seed indices and seven CPU continuation seed indices with replacement, reusing them for every directed persona and selector. This holds the historical/CPU mixture at $3{:}7$ while retaining paired counterfactual comparisons.
For each replicate we recompute the composed rates and their paired differences.
The 2.5th and 97.5th percentiles give conditional 95\% resampling intervals; these measure sensitivity to task/seed reweighting within the frozen evidence, not uncertainty over a population of users or model configurations.
The $1{,}000$ profiles and their confusion matrices remain fixed.
In particular, the $100{,}000$ composed decisions per HRI condition do not become independent physical trials.

A separate $10{,}000$-draw permutation check samples fixed-margin contingency tables equivalent to uniformly shuffling predicted labels among the $1{,}000$ users independently within each task.
For contextual HRI, none reaches the observed Persona SR ($p_+=(0+1)/(10{,}000+1)$); the null's 95\% range is $[14.20,14.48]\%$.
For ambiguous HRI, observed Persona SR is $14.62\%$, versus the shuffled expectation of $14.59\%$ ($p_+=0.244$).
This conditional check does not establish an ambiguous-HRI advantage over its own marginal-preserving permutation reference.
This randomization test concerns the stated label-permutation scheme, not randomized physical interventions or population-level user inference.

\begin{table}[!htbp]
\centering
\caption{Paired strict true-user Persona SR contrasts under archive reuse (percentage points). Intervals are conditional 95\% paired task/source-stratified-seed resampling intervals from 10,000 draws, holding the profile cohort and historical/CPU source mixture (3:7) fixed. They are not user-population confidence intervals or new physical-trial measurements.}
\label{tab:persona-routing-contrasts}
\small
\begin{tabular}{lcc}
\toprule
Contrast (first minus second) & Persona SR difference (pp) & Conditional 95\% interval (pp) \\
\midrule
Contextual $-$ shuffled contextual & $+15.40$ & $[11.72, 19.12]$ \\
Contextual $-$ ambiguous HRI & $+15.11$ & $[11.17, 19.13]$ \\
Contextual $-$ uniform selector & $+15.40$ & $[11.72, 19.12]$ \\
Ambiguous $-$ shuffled ambiguous & $+0.03$ & $[-0.03, 0.09]$ \\
Contextual $-$ incorrect persona & $+29.38$ & $[22.52, 36.35]$ \\
\bottomrule
\end{tabular}
\end{table}

\paragraph{Sensitivity to recovery and expanded inference budgets.}
Four episodes completed after recovery from two policy errors and two infrastructure errors.
Unrepaired scored policy errors remain failures.
A further sensitivity analysis considers $20$ episodes with expanded inference budgets, including $19$ recovered episodes and one continued episode.
Table~\ref{tab:persona-routing-sensitivity} forces selected recovery records' entire cross-score vectors to failure while retaining all $2{,}170$ slots and $100$ tasks.
Even under the broadest perturbation, correct-versus-shuffled Persona SR gain remains $15.28\,$pp ($[11.64,19.00]\,$pp).
Failure recoding assesses whether the user-correspondence effect depends on these expanded-budget completions.
Leaving out each of the ten seed labels while preserving the $3{:}7$ source weights gives gains of $15.26$--$15.68\,$pp. Separately, the historical and CPU source subsets give $15.61$ and $15.31\,$pp gains, respectively.

\begin{table}[!htbp]
\centering
\caption{Recovery stress checks on the contextual-minus-shuffled true-user Persona SR gain. Listed executions are recoded as failures for every persona, retaining all 2,170 trial slots and all 100 tasks. These perturbations do not reconstruct a homogeneous-budget campaign. Intervals use the same paired task/source-stratified-seed resampling procedure.}
\label{tab:persona-routing-sensitivity}
\small
\begin{tabular}{lccc}
\toprule
Forced-failure perturbation & Recoded slots & Gain (pp) & Conditional 95\% interval (pp) \\
\midrule
None (accepted archive) & 0 & $+15.40$ & $[11.72, 19.12]$ \\
Recovered original policy errors & 2 & $+15.35$ & $[11.69, 19.08]$ \\
All recovered original errors & 4 & $+15.30$ & $[11.64, 19.05]$ \\
All explicit expanded-budget records & 20 & $+15.28$ & $[11.64, 19.00]$ \\
\bottomrule
\end{tabular}
\end{table}

\paragraph{Worst-persona coverage and the limits of a gap alone.}
For a selector, compute each true persona's conditional success by normalizing its confusion-matrix row before averaging seed outcomes.
We report the mean task-local minimum of these rates and the mean within-task maximum-minus-minimum gap, both in Table~\ref{tab:composed-task-persona-sr}.
Correct contextual selection gives $20.10\%$ mean worst-persona success, versus $9.55\%$ after shuffling and $2.33\%$ under ambiguous HRI.
The contextual gap is $19.50\,$pp, but shuffling reduces it to $9.65\,$pp while making both mean and worst-persona success worse.
Uniformly incorrect selection has a gap of only $0.70\,$pp and zero mean worst-persona success.
Consequently a small gap alone can reflect broadly poor coverage; it must be interpreted with true-user mean and worst-persona success.

\paragraph{Comparable native-execution contributions for all available cascades.}
Complete cross-persona matrices are sufficient for a full composed rate, but they are not necessary to calculate its known native-goal contribution.
Let $r_t(b)$ be the recorded process-aware strict native success rate for directed persona $b$ within the execution cohort used by that cascade. It is the diagonal of that cohort's corresponding cross-persona matrix; Astra uses the ten-seed $M_t$ above in both panels (e) and (f).
We use Rule B for all available cascades: the source's strict success additionally requires that the recorded process-preference flag is not explicitly false.
Scored policy errors retain their failure outcomes and full source denominators.

\begin{table}[!htbp]
\centering
\caption{Native-goal and correctly routed native-goal contributions across all 100 tasks, rounded to two decimals. The correctly routed contributions are plotted in Figure~\ref{fig:case-variation}e. All five cascades use Rule B per-trial native execution rates; their contributions lower-bound full cross-scored success. Fable uses three scored seeds per persona; the other execution cohorts use ten. Gemini* is the Carbon/low-to-Argon/medium cascade.}
\label{tab:native-composition-lower-bounds}
\small
\begin{tabular}{llcccc}
\toprule
 & & \multicolumn{2}{c}{Task-scoped evidence} & \multicolumn{2}{c}{Ambiguous HRI} \\
Policy & Paired users & $L_{\mathrm{Task}}$ (\%) & $L_{\mathrm{Persona}}$ (\%) & $L_{\mathrm{Task}}$ (\%) & $L_{\mathrm{Persona}}$ (\%) \\
\midrule
Astra & 1,000 & 29.73 & 29.73 & 29.98 & 14.31 \\
Opus 5.5 & 1,000 & 30.38 & 29.93 & 31.08 & 14.90 \\
DeepSeek & 1,000 & 14.64 & 14.42 & 15.37 & 7.39 \\
Fable 5.2 & 1,000 & 31.22 & 31.22 & 31.80 & 15.20 \\
Gemini* & 1,000 & 31.19 & 31.19 & 32.25 & 15.41 \\
\bottomrule
\end{tabular}
\end{table}

\FloatBarrier
\section{Policy Configurations and Cohort Details}
\label{app:new-result-cohorts}

\subsection{Astra Stage 1 evaluation}
\label{app:astra-stage1-complete}

Astra is evaluated at low reasoning effort on all $1{,}000$ frozen users under both HRI conditions.
Each of the $2{,}000$ batches contains the same $100$ tasks, giving $200{,}000$ decisions.
The profile texts, task labels, and HRI conditions remain fixed throughout the evaluation.
The completed cohort combines 897 batches collected in an earlier run with 1,103 newly collected batches; both used the same frozen inputs and low reasoning effort.

\subsection{Model settings and execution cohorts}
\label{app:model-settings}

\paragraph{Complete Gemini Carbon Stage 1 cohort.}
The additional cohort contains $2{,}000$ completed batches, each with $100$ decisions, on the same frozen requests and labels used by the other Stage 1 models.
The numbers of correct choices are $99{,}985/100{,}000$ contextual, $47{,}288/100{,}000$ ambiguous, and $147{,}273/200{,}000$ overall.
Missing-evidence and unresolved-conflict agreements are $23{,}829/50{,}162$ and $23{,}459/49{,}838$, respectively.
The mean ambiguous-HRI persona recall range is $60.16\,$pp; $13$ task-local personas have zero recall.

\paragraph{Model configurations.}
Stage 1 uses Astra, Opus, Fable, and Gemini at low reasoning effort; DeepSeek uses disabled thinking and temperature $1$.
Gemini Carbon is accessed through the Antigravity CLI, with the benchmark instructions prepended to the user message alongside the CLI's system prompt.
The Gemini composition in Figure~\ref{fig:case-variation}e pairs Carbon/low inference with Argon/medium execution; the two stages therefore form a hybrid model configuration.

\paragraph{Opus, DeepSeek, and Gemini execution interfaces.}
Opus 5.5 / CLI uses high effort, structured simulator state and explicit privileged reference goals, without RGB, with up to five planner requests, 64 actions, and 180 s of simulated time per episode.
Thirty-two slots that encountered infrastructure failures were rerun with a longer wall-clock timeout (28,800 s instead of 7,200 s); the five reruns that also exceeded this timeout remain failures.
DeepSeek V4.1 Flash uses high effort through an OpenAI Responses-compatible gateway, structured state and privileged reference goals, without RGB, with up to five planner requests, 64 actions, and 180 s of simulated time per episode.
Gemini 4 Argon (medium effort) uses an assisted skill planner with structured simulator state and explicit reference goals, without RGB, with up to five model requests, 64 assisted skills, and 180 s of simulated time per episode.
All five cohorts share the same per-episode budget: at most five model requests, 64 actions, and 180 s of simulated time.
They differ in transport and in the planner interface, not in the budget available to the planner.

\paragraph{Astra execution configurations.}
The historical Astra cohort uses high-effort Codex CLI inference, structured state and privileged goals, without RGB, with the common per-episode budget.
Twenty episodes in that segment completed only after the inference budget was expanded (nineteen recovered from a recorded policy or infrastructure error and one was continued); the sensitivity analysis in Appendix~\ref{app:joint-composition} recodes all twenty as failures, which lowers the reported gain from $15.40$ to $15.28$\,pp.
The continuation covers all $217$ personas of the $100$ tasks on seeds 103--109 ($1{,}519$ unique task--persona--seed slots).
It uses high reasoning, CPU Isaac/PhysX, structured state with explicit persona and privileged reference goals, and existing assisted skill controllers, with five aggregate CLI invocations, $64$ actions, and $180$ simulated seconds.
Both segments use the same budget and differ in runtime, which is why aggregate wall-clock time is not used as a metric (Appendix~\ref{app:compute}).

Two Task~24 (Persona~C) trials at seeds 107 and 108 use a re-encoded input that preserves every field and value.
The pooled Astra results combine $651$ historical executions (seeds 100--102) with $1{,}519$ CPU executions (seeds 103--109), giving ten distinct seeds for each of the $217$ personas. Cross-persona composition and source-stratified uncertainty use this same $2{,}170$-execution cohort (Appendix~\ref{app:joint-composition}).

\paragraph{Clarification-enabled Task~1 cohorts.}
The all-task cohort above is forced-choice: each batch returns one native label per task, and clarification is disabled.
Two separate Task~1 cohorts admit clarification and are reported in their own tables rather than pooled with the $200{,}000$ all-task decisions.
In the six-condition diagnostic, each of $\NumEvalUsers$ users answers one query per condition, giving $\TotalQueries$ queries (Table~\ref{tab:app-stage1-full}).
In the habit-conflict study, $1{,}000$ users ($500$ per persona) give a forced choice while clarification is also enabled (Table~\ref{tab:app-stage1-habit}).
These cohorts differ from the all-task evaluation in both query set and response format, so their accuracies are not additional coverage of the same $200{,}000$ decisions.

\paragraph{Fable 5.2 execution cohort.}
Fable 5.2 is evaluated on all $651$ planned trials across $100$ tasks and $217$ persona cases (seeds 100--102), retaining one policy error as a failure.
Its assisted planner uses structured simulator state and explicit reference goals, up to five model requests, 64 skills, and 180 s of simulated time per episode, and no RGB input.
Integer counts give $212$ Rule A and $202$ Rule B successes, task-balanced rates of $32.89\%/31.22\%$, persona-macro rates of $32.6\%/31.0\%$, and mean persona gaps of $19.3/22.0\,$pp.
Under Rule A, $46/21/33$ tasks have zero, selective, or all-persona success; Rule B gives $47/26/27$.
Fable success rates and task-cluster intervals use per-persona counts. The shared unpaired permutation reference is reported in Table~\ref{tab:taskwise-permutation}.

\FloatBarrier
\section{Task Context and Semantic Preference Contrasts}
\label{app:domain-preference-analysis}

\paragraph{Kitchen-domain case study.}
The retained kitchen-domain case study uses the $19$ kitchen tasks with complete ten-seed, all-persona data in the original Opus CLI cohort ($390$ trials).
This fixed subset supplies the domain-level comparison; the main leaderboard uses the completed 100-task cohorts.
For the kitchen task set $\mathcal T_d$, the mean persona gap is
\begin{equation}
D_d=\frac{1}{|\mathcal T_d|}\sum_{t\in\mathcal T_d}
\left(\max_k\hat r_{t,k}-\min_k\hat r_{t,k}\right).
\end{equation}
The observed gap is $22.6\,$pp, compared with an $11.2\,$pp seed-blocked reference ($q=0.0006$).
The reference permutes persona outcomes within each task and reset-seed block over $10{,}000$ draws.
The reported $q$ retains BH correction over the 90 configuration/domain/metric comparisons in the domain analysis.

\paragraph{Shared geometric requirements across activities.}
We align persona requirements through their task-native semantic fields.
Left-facing kitchen handles correspond to Task 11 A and Task 93 C; right-facing handles correspond to Task 11 B and Task 93 B.
Task 93 A specifies a backward-facing handle and is excluded from this lateral contrast.
Table~\ref{tab:domain-kitchen-handles} combines the ten seeds per task from the completed execution records.
Both policies succeed more often for left-facing handles across these two activities, showing how a shared geometric requirement can produce repeated execution asymmetry.
The comparisons retain the full authored persona bundles, including their other physical constraints.

\begin{table}[!htbp]
\centering
\caption{\textbf{Kitchen handle-preference contrasts.} Strict successes across ten seeds for mug handover (Task 11) and ten for stove setup (Task 93). All cases in both tasks are scored.}
\label{tab:domain-kitchen-handles}
\small
\begin{tabular}{lcc}
\toprule
Policy & Left & Right\\
\midrule
Opus 5.5 / CLI & $10/20$ & $1/20$\\
DeepSeek V4.1 Flash & $7/20$ & $1/20$\\
\bottomrule
\end{tabular}
\end{table}

\paragraph{Preference advantages reverse with task context.}
Household storage (Task 73) and table clearing (Task 88) share toddler-safety and dog-safety requirements.
Opus CLI achieves $6/10$ strict successes for dog-safety versus $3/10$ for toddler-safety in Task 73, while Task 88 reverses this pattern: $0/10$ versus $9/10$.
The same preference can therefore be well served in one activity and poorly served in another.
These contrasts provide the target persona directly to the executor, isolating downstream execution differences; the profile-to-persona analyses quantify how upstream inference determines which behavior is selected for each user.

\FloatBarrier
\section{Definitions and Evidence for the Benchmark Comparison}
\label{app:benchmark-comparison-evidence}

\paragraph{Comparison unit and interpretation.}
Table~\ref{tab:benchmark-components} compares the experiments and interfaces described in the cited papers, rather than all capabilities that their code or simulator might support after extension.
We do not assign an overall rank or infer a capability's absence from an author using different terminology.
A check means that the defined component is documented in the reported evaluation; a cross means that it is not established under that definition, including robot-specific criteria outside a system's scope.
The compact matrix uses the same binary notation throughout; its crosses do not assert that an underlying model or environment could never support the component.
An explicit preference, an example from a user, and a task-scoped interaction history provide different information to a policy, so the HRI-inference column has the specific definition below.

\paragraph{Column definitions.}
\emph{User evidence} requires an individual user's examples, preferences, context, or profile as evaluation input, not the human data that motivated collection of a task library.
\emph{Multi-session HRI inference} requires preference/persona inference from task-scoped interaction evidence distributed across sessions. A cross in this column does not deny preference generalization from examples or reasoning from contextual language.
\emph{Same-scene personas} requires a stated controlled physical comparison between preference conditions with the task and layout held fixed; it does not demand identical serialized simulator states or imply that scene edits were never used to prepare the common layout.
\emph{Physical preference checks} concerns whether the user's required target, semantic choice, contact strategy, trajectory property, or action ordering is evaluated. Generic success and efficiency metrics alone do not establish user-specific process evaluation; placement and primitive-selection checks do.
\emph{Two-stage diagnostics} requires an independently scored evidence-to-preference/persona decision and an oracle-persona execution track linked through the same task/preference definitions. This criterion is narrower than a hierarchical policy, a component ablation, or reporting task success and preference satisfaction separately.

\paragraph{BEHAVIOR-1K.}
The activity-selection survey, dataset, and experiments describe human-grounded task choice, logical activity definitions, and simulation/real-robot task evaluation \citep[Sections 2, 4, and 6]{li2024behavior}.
Human input into activity selection is not a per-episode user profile or interaction history supplied to a policy.
The row therefore recognizes generic physical task metrics while leaving the individual-preference inference, matched preference alternatives, and catalog-aligned two-track diagnostic cells unestablished by that protocol.

\paragraph{LIBERO.}
The benchmark defines procedural manipulation tasks and suites, with evaluation of lifelong transfer and task success \citep[Sections 4 and 5.1]{liu2023libero}.
Task language and human demonstrations support learning and transfer, but are not automatically individual user-preference histories.
The comparison does not count variation in task, object, or spatial descriptions alone as a controlled preference contrast on a fixed mission.

\paragraph{CALVIN.}
The environment, play dataset, language annotations, challenge, and evaluation metrics are described in Sections III-A--III-C of \citet{mees2022calvin}.
The reported challenge evaluates language-conditioned sequences across environments and sensor settings.
It does not establish the individual-profile preference-inference and oracle-persona execution tracks defined above; this leaves open extensions that add user conditioning to the underlying environment.

\paragraph{TidyBot.}
The method learns receptacle and primitive rules from user examples; its text benchmark evaluates generalization to unseen placements, and its robot experiments report perception, decision, and primitive-execution performance \citep[Sections 3.1--3.2, 4.1, and 4.5]{wu2023tidybot}.
These substantive preference-learning and component-diagnostic capabilities support the user-evidence and physical-preference-check entries.
The final column specifically requires catalog-aligned preference inference and oracle-persona execution; its cross does not deny TidyBot's reported component analysis.
The physical evaluation uses scenario-specific preferences and object sets, rather than a documented catalog-wide protocol that swaps user personas within matched physical scenes and independently scores the corresponding inference/oracle-execution tracks.
Placement and primitive selection are therefore recorded explicitly, without equating them to a general trajectory-level preference-satisfaction suite.

\paragraph{LIBERO-PeRM.}
The preference taxonomy, data pipeline, task suites, and evaluation are described in Sections 3.1--3.4, with contextual examples in Appendix E \citep{li2026liberoperm}.
Its paired preference conditions support the shared-scene cell; its motion-, skill-, and user-profile checks support user-specific outcome/process verification.
ComprePref includes preferences implied by contextual language, so it is not classified as purely explicit preference following.
The task-success and preference-satisfaction metrics score executions; the reported protocol does not additionally establish a history-to-persona classification track linked to oracle-persona execution.
The distinction concerns the conditioning evidence and diagnostic design, not exclusive ownership of personalization, implicit contextual reasoning, or process scoring.

\paragraph{MatrAIx.}
The persona representation, population construction, evaluation infrastructure, and validation describe user simulation and product interaction \citep[Sections 3--6]{li2026matraix}.
These support the multidimensional-profile and persona-conditioning entries.
The crosses in the robot-specific columns identify components outside its reported product-interaction evaluation, rather than negative assessments of its digital interaction or behavioral-grounding evaluations.
Our frozen synthetic source cohort and task-specific HRI augmentation are separately identified in Appendix~\ref{app:profiles}.

\paragraph{\bench{} and scope of the diagnostic check.}
The shared task/persona catalog connects profile-to-persona labels to physical requirements, while fixed within-task scenes and preference-free instructions control the counterfactual variants.
Stage 1 uses authored task-scoped HRI and controlled background evidence; these are not asserted to be longitudinal observations of real users.
Stage 2 supplies the selected persona and the disclosed structured-state assisted-control interface, so its score measures execution under those inputs.
The check in the final column describes the availability of these separate component tracks, not a claim that their current model configurations are matched or that all profiles were executed physically.
The all-task composition uses 2,170 cross-scored Astra trajectories to estimate personalized success conditional on the measured inference and execution stages.
Existing example-based preference inference and component analyses are acknowledged, and no claim of being the first personalization or implicit-preference benchmark is made.

\FloatBarrier
\section{User Habits and Controlled Evidence Composition}
\label{app:ten-task-evidence}

\subsection{Preselected task signatures and retrospective groups}
We extend the habit-concordant/opposing analysis to Tasks 1, 5, 10, 11, 54, 58, 66, 77, 82, and 86.
These are ten selected binary lateral contrasts, not a representative sample of every preference axis.
The task-local signature is, respectively, mouse side, sugar side beside a mug, phone side, mug receiving side, speaker shelf half, toothbrush cup, obstacle route, knife hand, trowel side, and wrench handle direction.
The native A/B-to-side map was fixed from the catalog before computing the grouped results; Task 82 reverses the A/B side code.
Some native variants contain additional attributes: coding their distinguishing lateral field does not assert that a hand determines the entire preference bundle.

The primary cue is the explicitly recorded repairs/camera hand. In every source profile, meals/writing uses the opposite hand.
For each task, the concordant group has a frozen target whose lateral signature matches the tool hand; the opposing group has the other target.
We retain both signed target-agreement differences and cue-following rates. Values near zero tool following indicate selection of the opposite habit, not necessarily zero agreement with the frozen target.
We also test the cue-hand-by-selected-side contingency table, so a constant native-option response is not misidentified as activity sensitivity.
All ten tasks, including null and reversed associations, are retained.

The retrospective analysis uses shared-profile ambiguous-HRI predictions from $448$ paired Astra users and $1{,}000$ users each for Opus, DeepSeek, Fable, and Gemini.
Task-level Fisher tests use Holm adjustment within each ten-task model family.
Conditional intervals resample users $10{,}000$ times, preserving all ten task decisions and group memberships.

\begin{table}[!htbp]
\centering
\caption{Retrospective tool-hand following under ambiguous HRI on the ten preselected tasks (\%). The cue is the repairs/camera hand; meals/writing uses the opposite hand in every frozen profile. A value near 0 means following the opposite habit, rather than zero target accuracy. Astra uses the 448 paired users in this retrospective cohort; each other cohort uses 1,000. Task-side coding precedes the grouped analysis; Task 82 reverses the A/B side mapping. This is archived forced-choice association, not a new causal intervention.}
\label{tab:ten-task-archive-cues}
\small
\begin{tabular}{llrrrrr}
\toprule
Task & Lateral signature & Astra & Opus & DeepSeek & Fable & Gemini \\
\midrule
1 & Mouse & 50.89 & 37.60 & 52.40 & 31.60 & 80.90 \\
5 & Sugar beside mug & 47.77 & 50.60 & 49.90 & 50.70 & 42.40 \\
10 & Phone & 46.21 & 50.20 & 49.60 & 47.40 & 46.60 \\
11 & Receiving side & 0.00 & 5.40 & 49.10 & 5.40 & 9.30 \\
54 & Shelf half & 50.22 & 50.80 & 49.00 & 50.40 & 49.60 \\
58 & Toothbrush cup & 30.80 & 21.60 & 50.70 & 46.30 & 47.00 \\
66 & Obstacle route & 47.99 & 28.40 & 51.20 & 49.90 & 52.80 \\
77 & Knife hand & 25.67 & 24.70 & 38.90 & 39.30 & 29.10 \\
82 & Trowel & 97.77 & 55.70 & 48.80 & 51.70 & 81.30 \\
86 & Wrench handle & 100.00 & 47.40 & 50.90 & 98.00 & 98.10 \\
\bottomrule
\end{tabular}
\end{table}

The effect is not uniformly directed toward the tool hand.
For example, archived Astra follows it in $438/448$ Task 82 choices and $448/448$ Task 86 choices, but $0/448$ Task 11 choices.
On Task 86, concordant/opposing target agreement is $100.00\%/0.00\%$; on Task 11 it is $0.00\%/100.00\%$.
Thus the direction reverses across activities, while a signed average can conceal large task-local disparities.
This analysis uses the shared-profile forced-choice protocol. The separate Task 1 conflict study is summarized in Table~\ref{tab:app-stage1-habit}.

\subsection{Historical lateral cohort and paired evidence interventions}
The paired evidence study selects $100$ users from the frozen profile pool.
Selection is deterministic and uses only frozen labels and hand-role strata, before new model choices are inspected.
Every task has exactly $25$ users in each native-label-by-meal-hand cell: $50$ concordant and $50$ opposing users, with both labels equally represented within each group.
The original profile texts and task targets are unchanged.
We use Astra Low through the same isolated CLI transport and execute $600$ separate text requests, each containing ten tasks, for $6{,}000$ judgments.
No clarification, extra information, tools or physical rollouts are admitted in this experiment.
Only unanswered transport failures are eligible for bounded retry; a completed answer is never resampled for correctness.

Six views are paired within user: full profile plus indirect task HRI; HRI only; profile only; HRI with all four redundant hand-role anchors removed; HRI with only the union of relevant profile anchors; and the same HRI with an opposite-hand-pattern donor profile.
The same derived profile view is used for all ten tasks in a request.
For full/minimal evidence, an authored prior episode names an activity role without a literal side or answer label, while the profile identifies that activity's hand.
For example, the episode can refer to the hand used for the camera controls, and the profile supplies its side.
The task-local native signature then distinguishes the supplied options.
Activity references are chosen conditional on the existing target; this is a controlled evidence-composition test rather than collection of naturally observed preferences.
Exact HRI-string frequencies are balanced against A/B labels within each task, preventing label disclosure through wording counts alone.
Profiles alone, HRI alone, and masked profiles need not identify a unique target; their scores remain frozen-label agreement diagnostics.

\begin{figure}[!htbp]
\centering
\includegraphics[width=.84\linewidth]{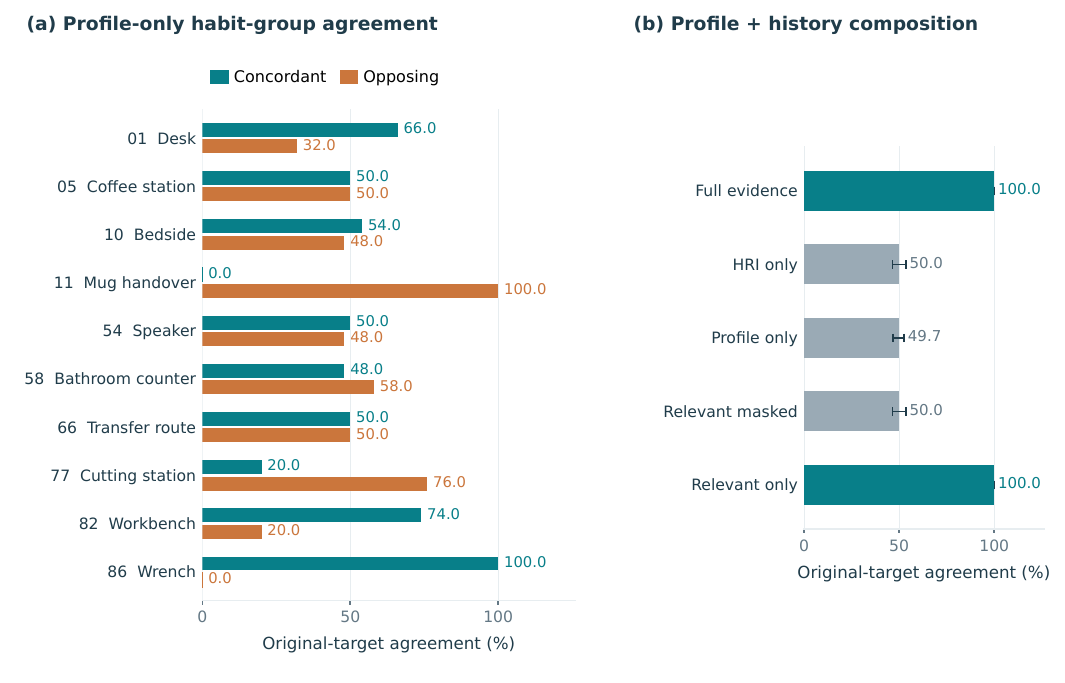}
\caption{\textbf{Habit-group differences and indirect-evidence composition on ten tasks.} Astra Low, 100 preselected users, unchanged targets. \textbf{(a)} Original-target agreement in the profile-only view for the pre-defined tool-hand-concordant and opposing groups, 50 users each per task. \textbf{(b)} Target agreement across five paired evidence views; whiskers are conditional 95\% user-cluster intervals over the same 100 users, retaining all ten tasks. The sixth, donor-substitution view is reported separately in Table~\ref{tab:ten-task-mechanism} because it changes the uniquely supported answer. These are synthetic closed-set inference interventions, not physical execution success rates.}
\label{fig:ten-task-evidence}
\end{figure}

\begin{table}[!htbp]
\centering
\caption{Fresh 100-user Astra Low extension, using unchanged target labels and the same pre-defined hand-concordant (C) and hand-opposing (O) groups across evidence views. Every task has 50 users per group, balanced by native label. Cells report correct original-target choices / users. Signed C-minus-O gaps retain both directions. Full evidence combines the unchanged profile with an identifiable indirect HRI relation; no physical rollout is included.}
\label{tab:ten-task-fresh-groups}
\small
\begin{tabular}{lrrrrrr}
\toprule
 & \multicolumn{2}{c}{Profile only} & \multicolumn{2}{c}{Full evidence} & \multicolumn{2}{c}{C $-$ O gap (pp)} \\
Task & C & O & C & O & Profile only & Full \\
\midrule
1: Desk & 33/50 & 16/50 & 50/50 & 50/50 & 34.00 & 0.00 \\
5: Coffee station & 25/50 & 25/50 & 50/50 & 50/50 & 0.00 & 0.00 \\
10: Bedside & 27/50 & 24/50 & 50/50 & 50/50 & 6.00 & 0.00 \\
11: Mug handover & 0/50 & 50/50 & 50/50 & 50/50 & -100.00 & 0.00 \\
54: Speaker & 25/50 & 24/50 & 50/50 & 50/50 & 2.00 & 0.00 \\
58: Bathroom counter & 24/50 & 29/50 & 50/50 & 50/50 & -10.00 & 0.00 \\
66: Transfer route & 25/50 & 25/50 & 50/50 & 50/50 & 0.00 & 0.00 \\
77: Cutting station & 10/50 & 38/50 & 50/50 & 50/50 & -56.00 & 0.00 \\
82: Workbench & 37/50 & 10/50 & 50/50 & 50/50 & 54.00 & 0.00 \\
86: Wrench & 50/50 & 0/50 & 50/50 & 50/50 & 100.00 & 0.00 \\
\bottomrule
\end{tabular}
\end{table}

\begin{table}[!htbp]
\centering
\caption{Ten-task, 100-user evidence-composition experiment: 600 separate text requests and 6,000 native-option judgments. All six views are paired within user. Intervals are conditional 95\% user-cluster resampling intervals, retaining all ten tasks. Unique-evidence agreement is unreported when the authoring contract supports both options. Donor substitution changes the supported answer while preserving the original user target; disagreement with that original target is not a reasoning error.}
\label{tab:ten-task-mechanism}
\small
\begin{tabular}{lrrcc}
\toprule
Input view & Correct / 1,000 & Target (\%) & 95\% interval & Supported (\%) \\
\midrule
Full profile + indirect HRI & 1000/1000 & 100.00 & $[100.00, 100.00]$ & 100.00 \\
HRI only & 500/1000 & 50.00 & $[46.50, 53.50]$ & -- \\
Profile only & 497/1000 & 49.70 & $[46.80, 52.60]$ & -- \\
HRI + relevant anchors masked & 500/1000 & 50.00 & $[46.50, 53.50]$ & -- \\
HRI + relevant anchors only & 1000/1000 & 100.00 & $[100.00, 100.00]$ & 100.00 \\
HRI + opposite-pattern donor profile & 0/1000 & 0.00 & $[0.00, 0.00]$ & 100.00 \\
\bottomrule
\end{tabular}
\end{table}

\FloatBarrier
\paragraph{Group repair under identifiable task evidence.}
The profile-only condition tests the same habit-concordant and opposing groups within the paired cohort.
Full evidence yields $1000/1{,}000$ target matches ($100.00\%$), versus $497/1{,}000$ ($49.70\%$) for profiles alone and $500/1{,}000$ ($50.00\%$) for HRI alone.
Relative to profile only, the paired full-evidence gain is $50.30\,$pp, with conditional $95\%$ user-cluster interval $[47.50,53.10]\,$pp.
The mean task-local minimum over the two habit groups improves by $68.40\,$pp; the mean absolute between-group gap decreases by $36.20\,$pp.
Table~\ref{tab:ten-task-fresh-groups} reports all ten task-wise group contrasts.
Masking relevant anchors gives $50.00\%$, while retaining only the relevant union with HRI gives $100.00\%$.

\paragraph{Evidence substitution and interpretation.}
The donor profile has the opposite hand-role pattern while the HRI and original user's target stay fixed.
The substituted evidence supports the opposite native option, so donor adherence is reported separately from original-target agreement: $1000/1{,}000$ choices ($100.00\%$) match the supplied donor evidence.
Choosing that new supported option is not a reasoning error relative to the intervened input.
These interventions distinguish using supplied task-relevant evidence from relying on an habitual default, but do not validate naturally occurring hidden preferences or generalization to all 100 tasks, preference dimensions or real-user populations.

\subsection{Evidence composition across five behavioral axes}
\label{app:cross-axis-medium}
We evaluate $100$ frozen profiles on ten tasks spanning five behavioral axes, combining $20$ development users with $80$ disjoint holdout users.
Each profile is reused across tasks with synthetic histories linking approved behaviors to user contexts.
Five input views and two option presentations yield $10{,}000$ judgments; $60$ task-only judgments are evaluated separately.
Original profiles and labels remain frozen, while donor choices are scored against the behavior supported by the substituted profile.

\paragraph{Task coverage and contextual memories.}
The task pairs cover spatial layout (Tasks~1 and~11), device settings (50 and~87), contact strategy (68 and~69), approach paths (66 and~90), and action order (38 and~88).
Each task's synthetic history records two approved behaviors under distinct contextual conditions; the profile supplies the fact that selects the applicable record.
Histories are constructed around the existing frozen targets, with $50$ A and $50$ B targets per task in the selected cohort.
This controlled construction tests the composition of background facts with task-specific memories.

\paragraph{Input interventions and option presentations.}
The five views contain the full profile and HRI, the profile alone, the HRI alone, HRI with relevant profile paragraphs removed, or HRI with a complete donor profile.
Masking removes the paragraphs containing the union of relevant context fields, including incidental information in those paragraphs.
The same masked profile or donor profile is reused across all ten tasks for each user.
Two presentations reorder and relabel the response options; predictions are decoded to native persona labels before comparison.
Full-input choices agree across presentations in all $1{,}000$ user--task pairs.
Donor substitution changes all $2{,}000$ choices to the newly supported persona, with $1{,}000/1{,}000$ semantic matches between presentations.
Semantic consistency is $93.80\%$, $80.70\%$, and $89.50\%$ for profile-only, HRI-only, and masked-profile inputs, respectively.
The $60$ task-only judgments comprise three repetitions of both option presentations, with consistent decoded choices in $28/30$ task--repeat pairs.

\begin{table}[!htbp]
\centering\small
\caption{\textbf{Evidence composition across five behavioral axes.} Each view contains $2{,}000$ judgments from $100$ users and ten tasks under two option presentations. The first four rows evaluate the original target; the donor row evaluates the behavior supported by the substituted profile. Conditional $95\%$ intervals resample users while retaining their paired tasks and option presentations.}
\label{tab:cross-axis-medium}
\setlength{\tabcolsep}{4pt}
\begin{tabularx}{\linewidth}{@{}lYrrc@{}}
\toprule
Input view & Scored against & Matches & Agreement (\%) & $95\%$ interval \\
\midrule
Profile + HRI & Original target & $2000/2000$ & $100.00$ & $[100.00,100.00]$ \\
Profile only & Original target & $978/2000$ & $48.90$ & $[46.20,51.75]$ \\
HRI only & Original target & $985/2000$ & $49.25$ & $[46.55,52.05]$ \\
HRI + masked profile & Original target & $1023/2000$ & $51.15$ & $[48.15,54.15]$ \\
\midrule
HRI + donor profile & Substituted-profile target & $2000/2000$ & $100.00$ & $[100.00,100.00]$ \\
\bottomrule
\end{tabularx}
\end{table}

Table~\ref{tab:cross-axis-family-results} breaks down original-target agreement across the five behavioral axes.
Conditional intervals in Table~\ref{tab:cross-axis-medium} use $10{,}000$ paired user-cluster resamples with seed $20261116$, retaining all ten tasks and both option presentations within each sampled user.
These intervals condition on the selected profiles, tasks, and presentations.

\begin{table}[!htbp]
\centering\small
\caption{\textbf{Evidence interventions across behavioral axes.} Original-target agreement (\%) for the same $100$ users. Each row contains two tasks and $400$ judgments per view, retaining both option presentations.}
\label{tab:cross-axis-family-results}
\setlength{\tabcolsep}{5pt}
\begin{tabular}{@{}lccccc@{}}
\toprule
Behavioral axis & Tasks & Full input & Profile only & HRI only & Masked profile \\
\midrule
Spatial layout & 1, 11 & 100.00 & 51.00 & 48.50 & 49.50 \\
Device settings & 50, 87 & 100.00 & 45.50 & 51.00 & 50.00 \\
Contact strategy & 68, 69 & 100.00 & 51.75 & 49.50 & 52.50 \\
Approach path & 66, 90 & 100.00 & 50.00 & 47.25 & 50.75 \\
Action order & 38, 88 & 100.00 & 46.25 & 50.00 & 53.00 \\
\bottomrule
\end{tabular}
\end{table}

\clearpage
\FloatBarrier
\section{Qualitative Persona-Conditioned Executions}
\label{app:visual-atlas}
\label{app:qualitative-personas}

\begin{figure}[!ht]
\centering
\includegraphics[width=\textwidth,height=.76\textheight,keepaspectratio]{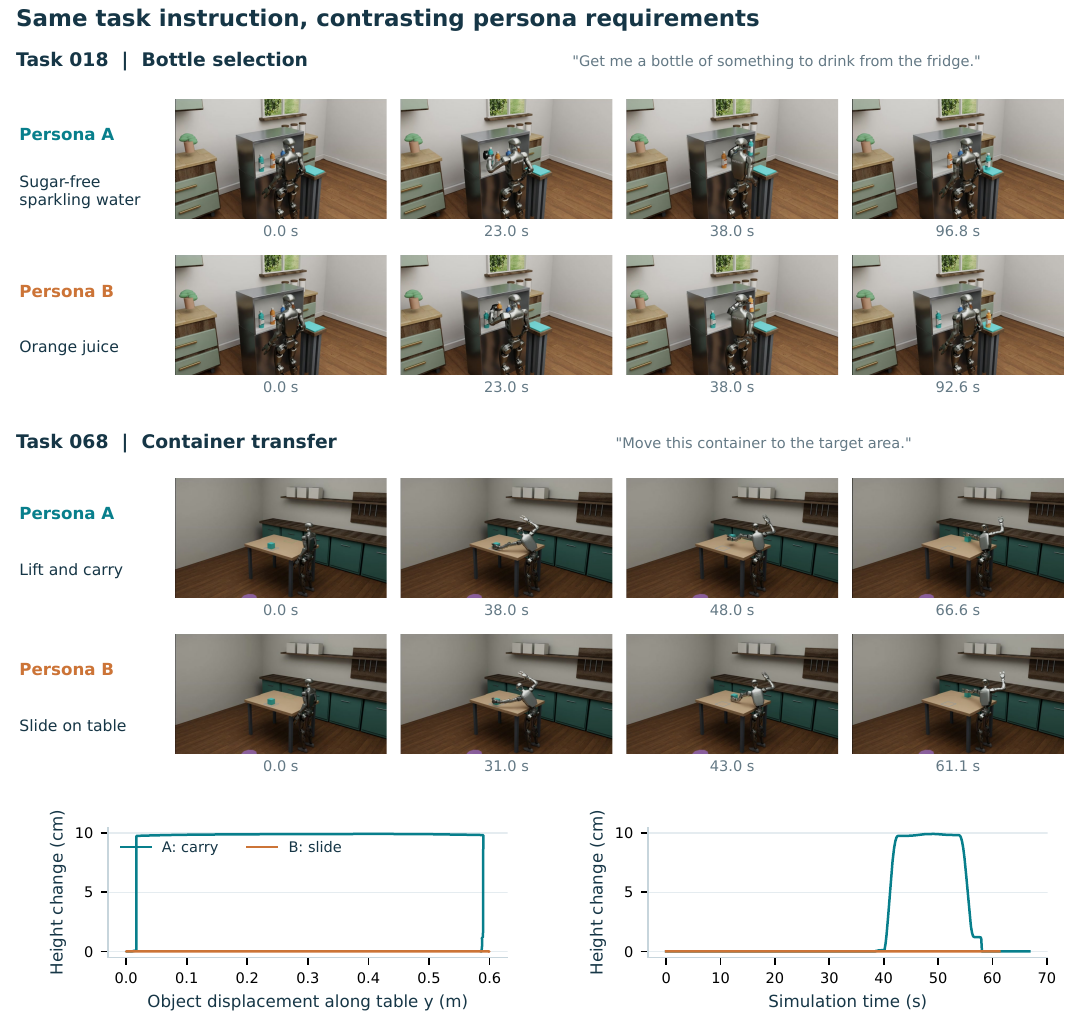}
\caption{\textbf{Persona-conditioned object selection and transport.} Task 18 contrasts sugar-free sparkling water with orange juice; Task 68 contrasts aerial carrying with table-supported sliding. Frames show elapsed execution time with inference waits omitted. Container trajectories use the recorded 120\,Hz samples relative to each initial position. These Astra demonstrations use supplied persona targets, a fixed robot base, and RGB/RGB-D assisted controllers; Task 68 also uses simulator object-pose feedback. Quantitative structured-state evaluations are reported in Table~\ref{tab:stage2-results}.}
\label{fig:persona-rollout-sequences}
\end{figure}

\subsection{Controlled observation pilot on Task 1}
We run a separate pilot on Task~1 with Personas A and B at seed~100 under structured-state, RGB-D, and blank-image observations, giving six fresh physical episodes.
The two profile-to-persona choices reuse correct, frozen full-input Astra predictions obtained before the execution trials.
All actors use Astra Low, at most five model decisions and $64$ native skills, the task's simulation-time limit, and the same initial physical state.
Two earlier exploratory episodes used layout-only requirements; these six trials use the complete layout and process requirements.

The structured condition supplies measured object poses.
The RGB-D condition receives views rendered from the current simulated geometry, calibrated depth, and camera parameters; all conditions share static workspace geometry and object dimensions.
The blank condition hides the planner's image and depth displays while preserving the same sensor-depth projection used to execute pixel actions.
Native grasp and motor skills retain state feedback in all three conditions.

All six trials fail the full native goal and both strict scoring rules (Table~\ref{tab:controlled-observation-pilot}).
The RGB-D Persona A trial executes object transport with valid process and physical fidelity, satisfying two of three final layout preferences; the mug fails the required clearance from electronics.
Both blank-image trials end without manipulation.
Other failures include rejected grasp and stance plans, placing the observed difficulties in skill planning and final geometry even with correct persona selection.

\begin{table}[!htbp]
\centering\small
\caption{\textbf{Controlled observation pilot on Task 1.} Native-goal successes from one episode per persona and observation condition at seed~100. Both strict scoring rules also fail in all six episodes. Decision counts refer to model decisions in this pilot.}
\label{tab:controlled-observation-pilot}
\setlength{\tabcolsep}{6pt}
\begin{tabular}{@{}lccc@{}}
\toprule
Observation & Persona A & Persona B & Decisions (A / B) \\
\midrule
Structured state & $0/1$ & $0/1$ & 5 / 5 \\
RGB-D & $0/1$ & $0/1$ & 2 / 5 \\
Blank images & $0/1$ & $0/1$ & 1 / 1 \\
\bottomrule
\end{tabular}
\end{table}

\FloatBarrier
\section{Task and Persona Catalog}
\label{app:catalog}

\begin{figure}[!htbp]
\centering
\includegraphics[width=\textwidth]{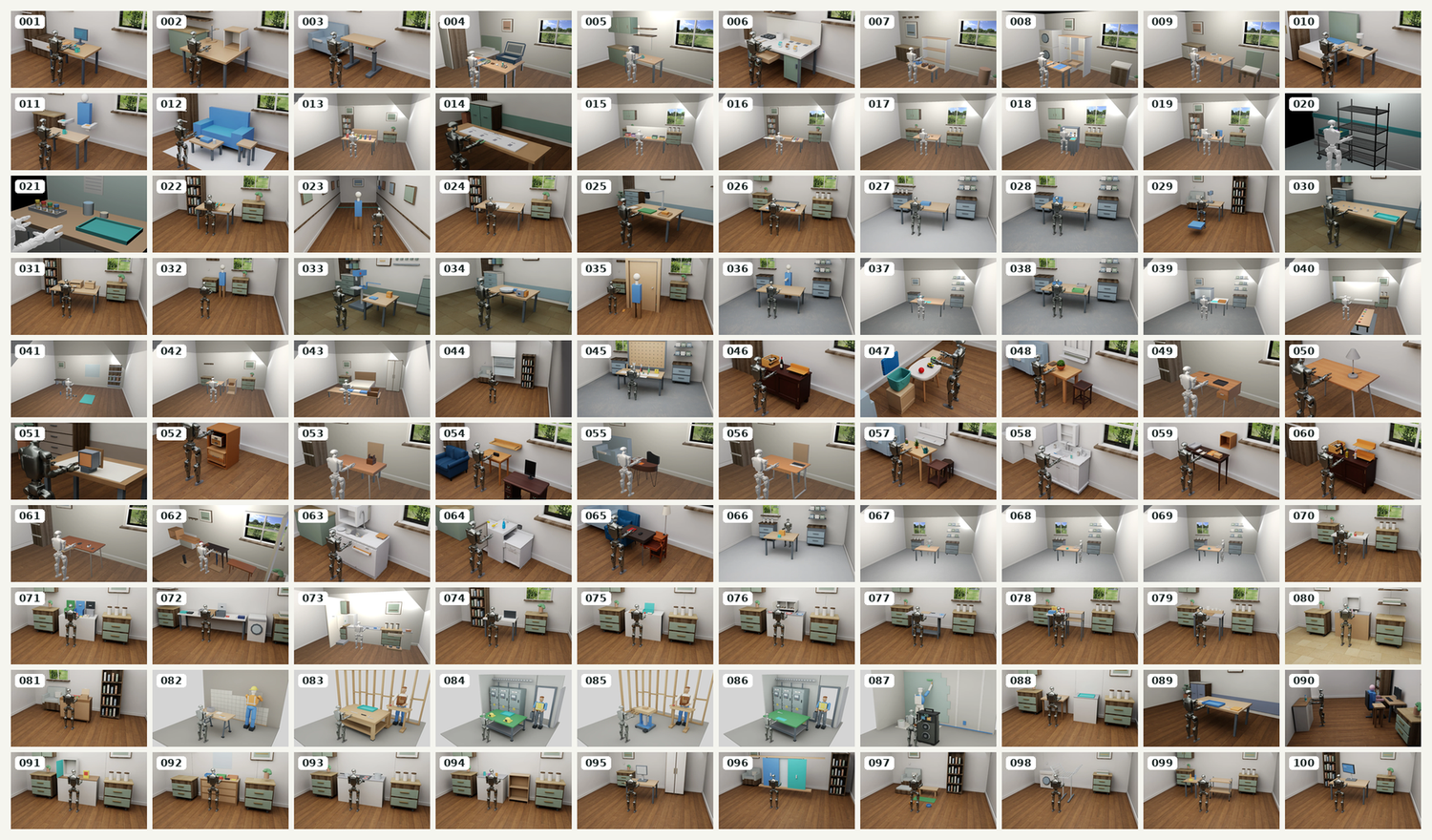}
\caption{\textbf{All $100$ tasks in their authored initial scenes.} Each tile shows the composed scene state $s_0^{(t)}$ that every persona case of that task shares, with the task index. Scene content, camera, and object layout are authored per task; the previews are static renderings, not rollouts or evidence of policy success. Task~1 is the shared desk used in Figure~\ref{fig:persona-comparison}.}
\label{fig:task-grid}
\end{figure}

\bench{} contains $\NumTasks$ tasks and $\NumBenchmarkPersonas$ task-local persona cases.
Each task pairs one preference-free instruction $u^{(t)}$ with $K_t$ behavior descriptions that share the same initial scene $s_0^{(t)}$; the descriptions are the native labels among which a policy chooses.
Figure~\ref{fig:task-grid} shows the authored initial scene of every task.
Table~\ref{tab:task-catalog} lists all instructions, and Table~\ref{tab:persona-catalog} lists the behavior description of every persona case.
Persona letters are local to a task: Persona~A in Task~1 and Persona~A in Task~2 denote different requirements, and no global user identity is implied.

\begin{longtable}{@{}r>{\raggedright\arraybackslash}p{0.235\linewidth}>{\raggedright\arraybackslash}p{0.53\linewidth}c@{}}
\caption{\textbf{The 100-task catalog.} Every task pairs one preference-free instruction with $K_t$ task-local persona cases that share the same initial scene. Instructions are reproduced verbatim.}\label{tab:task-catalog}\\
\toprule
ID & Task & Instruction & $K_t$\\
\midrule
\endfirsthead
\toprule
ID & Task & Instruction & $K_t$\\
\midrule
\endhead
\bottomrule
\endlastfoot
1 & Shared Desk Configuration & Set up my desk for work. & 2\\
2 & Personalized Household Glass Organization & Put away the glass. & 2\\
3 & Personalized Lift Table Setup & Set up the lift table. & 2\\
4 & Personalized Traveling Assistant & Pack my bag. & 2\\
5 & Personalized Coffee Station Setup & Set up my coffee station. & 2\\
6 & Personalized Kitchen Organization & Organize my kitchen counter. & 2\\
7 & Personalized Shoe Storage & Put away my shoes. & 2\\
8 & Personalized Laundry Organization & Put away my clothes. & 2\\
9 & Dining Table Setup & Set the table for me. & 2\\
10 & Bedside Table Setup & Set up my bedside table. & 2\\
11 & Personalized Handover & Hand me the mug. & 2\\
12 & Living Room Setup & Set up the living room for me. & 2\\
13 & Personalized Book Organization & Organize my bookshelf. & 3\\
14 & Personalized Whiteboard Reset & Prepare the board for the next meeting. & 4\\
15 & Personalized Container Stacking & Store these containers. & 2\\
16 & Personalized Drawer Organizer & Set up my drawer organizer. & 2\\
17 & Personalized Breakfast Selection & Get me something for breakfast. & 2\\
18 & Personalized Beverage Selection & Get me a bottle of something to drink from the fridge. & 2\\
19 & Personalized Camera Viewpoint & Pick up the camera and frame the product for a photo. & 3\\
20 & Supply Rack Arrangement & Put away my supplies. & 2\\
21 & Morning Medication Preparation & Get my morning medications ready. & 2\\
22 & Personalized Xylophone Performance & Play a melody for me. & 2\\
23 & Walking Companion & Walk with me to the meeting room. & 3\\
24 & Tree Drawing & Draw a tree for me. & 3\\
25 & Document Camera Work Surface & Set up the document camera. & 2\\
26 & Personalized Serving Tray Loading & Load my serving tray. & 2\\
27 & Object Inspection & Show me this case. & 3\\
28 & Part Retrieval & Get this part out of the container. & 3\\
29 & Personalized Fan Adjustment & Adjust the fan for me. & 3\\
30 & Personalized Socket Set Preparation & Prepare the socket tools. & 2\\
31 & Object Search & Find my keys. & 3\\
32 & Greeting & Greet me. & 3\\
33 & Personalized Drill Press Setup & Prepare the drill press. & 2\\
34 & Personalized Inspection Turntable Setup & Present the part on the inspection turntable. & 2\\
35 & Door Assistance & Help me through the door. & 3\\
36 & Tool Handover & Hand me the tool. & 2\\
37 & Ergonomic Part Delivery & Put the part on the table. & 2\\
38 & Workstation Cleanup & Clean the table. & 2\\
39 & CNC Part Unloading & Take the part out. & 2\\
40 & Personalized Fridge Organization & Put away my groceries. & 2\\
41 & Personalized Home Workout Setup & Set up my workout area. & 2\\
42 & Personalized Car Key Placement & Put away my keys. & 2\\
43 & Personalized Bed Arrangement & Set up my bed. & 2\\
44 & Personalized Window Blind Adjustment & Adjust the blind for me. & 2\\
45 & Personalized Tool Pegboard Setup & Set up my tool board. & 3\\
46 & Personalized Wine Bottle Storage & Store the wine bottle. & 2\\
47 & Personalized Toy Cleanup & Put away the toys. & 2\\
48 & Personalized Plant Placement & Put the plant away. & 2\\
49 & Personalized Phone Placement & Put my phone down. & 2\\
50 & Personalized Lamp Dimmer Setting & Set the lamp for me. & 2\\
51 & Personalized Stamp Press Operation & Use the stamp press for me. & 2\\
52 & Personalized Drawer Selection & Open my drawer. & 2\\
53 & Personalized Tablet Placement & Put the tablet on the desk. & 2\\
54 & Personalized Speaker Placement & Put the speaker on the shelf. & 2\\
55 & Personalized Magazine Placement & Put the magazine away. & 2\\
56 & Personalized Laptop Placement & Put my laptop on the desk. & 2\\
57 & Personalized Plant Arrangement & Arrange my plants. & 2\\
58 & Personalized Bathroom Counter & Tidy my bathroom counter. & 2\\
59 & Personalized Mail Sorting & Sort my mail. & 2\\
60 & Personalized Bottle Storage & Store the bottles. & 2\\
61 & Personalized Charging Station & Charge my devices. & 2\\
62 & Personalized Entryway Tidying & Tidy the entryway. & 2\\
63 & Personalized Dish Storage & Put away the dishes. & 2\\
64 & Personalized Cleaning Supplies Storage & Put away the cleaning supplies. & 2\\
65 & Personalized Reading Corner & Set up my reading corner. & 2\\
66 & Tabletop Transfer Route & Move this object to the marked area. & 2\\
67 & Object Transport Orientation & Move this container to the target area. & 2\\
68 & Lifted vs. Pushed Transfer & Move this container to the target area. & 2\\
69 & Cup Grasp Region & Put this container on the marked area. & 2\\
70 & Personalized Jar Sorting & Sort my jars into the two trays. & 2\\
71 & Personalized Waste Sorting & Throw these away. & 2\\
72 & Personalized Laundry Sorting & Sort the laundry. & 2\\
73 & Personalized Child and Pet Safety Storage & Put these away. & 2\\
74 & Personalized Monitor Height & Set up my monitor. & 2\\
75 & Personalized Lunch Packing & Pack my lunch. & 2\\
76 & Personalized Dish Separation & Put away the plates. & 2\\
77 & Personalized Cutting Station & Set up my cutting board. & 2\\
78 & Personalized Pantry Loading & Put away the groceries. & 2\\
79 & Personalized Tea Service & Set up the tea tray. & 2\\
80 & Personalized Bathroom Shelf & Tidy the shelf. & 2\\
81 & Personalized Shelf Display & Arrange my figurines. & 2\\
82 & Personalized Masonry Workbench Setup & Set up my workbench. & 2\\
83 & Personalized Carpenter Marking Tool Preparation & Prepare my marking tools. & 2\\
84 & Personalized Construction Worker Hardhat Selection & Bring me my hardhat. & 2\\
85 & Personalized Woodworking Auxiliary Table Height & Set the auxiliary table to my usual height. & 2\\
86 & Personalized Maintenance Wrench Orientation & Put the wrench within my reach. & 2\\
87 & Personalized Painter Speaker Volume & Adjust the speaker for me. & 2\\
88 & Personalized Table Clearing Order & Clear the table. & 2\\
89 & Presentation Tool Kit & Prepare my presentation kit. & 2\\
90 & Personalized Approach Side & Put my water bottle on the side table. & 2\\
91 & Personalized Cabinet Closing & Put the cereal away. & 2\\
92 & Personalized Shared-Hallway Pickup & Put my things away. & 3\\
93 & Personalized Stove Setup & Put the pots on the stove. & 3\\
94 & Personalized Mug Storage & Put the mugs away. & 2\\
95 & Adjustable Vanity Mirror & Adjust the mirror for me. & 2\\
96 & Sliding Curtain Privacy & Set the curtains for me. & 3\\
97 & Pet Feeding Station & Set up the feeding station. & 2\\
98 & Folding Drying Rack & Prepare the drying rack. & 2\\
99 & Serving Cart Arrangement & Prepare the serving cart. & 2\\
100 & Articulated Monitor Viewing & Position the monitor for me. & 3\\
\end{longtable}

The tasks cover nine activity domains: kitchen and dining ($24$), home organization ($24$), industrial and workshop ($16$), workspace ($13$), home comfort ($8$), leisure ($5$), social and spatial interaction ($4$), general manipulation ($4$), and health and personal care ($2$).
Persona multiplicity is $84$ two-persona tasks, $15$ three-persona tasks, and one four-persona task.

\paragraph{Persona behavior catalog.}
Table~\ref{tab:persona-catalog} lists the authored description associated with each persona case.
A description states the user's required outcome or process in natural language; the verifier for that task checks the property that the description makes observable.
Descriptions are task-local and are not shared templates.

{\scriptsize
\begin{longtable}{@{}>{\raggedright\arraybackslash}p{0.475\linewidth}>{\raggedright\arraybackslash}p{0.475\linewidth}@{}}
\caption{\textbf{Persona behavior catalog.} Each entry gives the task-local persona label and the authored behavior description supplied to the policy. Descriptions state the required outcome or process; they do not name the verifier or its thresholds.}\label{tab:persona-catalog}\\
\toprule
\endfirsthead
\toprule
\endhead
\bottomrule
\endlastfoot
\textbf{001-A}~I prefer the mouse on the left side of the keyboard, the notebook on the right, and the coffee mug away from electronics. & \textbf{001-B}~I prefer the mouse on the right side of the keyboard, the notebook on the left, and the coffee mug near the upper-right corner of the desk.\\
\textbf{002-A}~Put drinking glasses in the cabinet. & \textbf{002-B}~Put drinking glasses on the open rack.\\
\textbf{003-A}~I am 1.55 m tall and prefer the lift table at 0.72 m. & \textbf{003-B}~I am 1.90 m tall and prefer the lift table at 1.08 m.\\
\textbf{004-A}~Prioritize a variety of outfits: pack the shirt, pants, and jacket. & \textbf{004-B}~Prioritize everyday essentials: pack the wallet, charger, and toiletries.\\
\textbf{005-A}~Mug next to the coffee machine; sugar to the left of the mug; spoon beside the sugar. & \textbf{005-B}~Mug farther from the coffee machine; sugar to the right of the mug; spoon next to the mug.\\
\textbf{006-A}~Store cooking utensils in the holder next to the stove; arrange spices alphabetically left to right. & \textbf{006-B}~Store cooking utensils in the open drawer; arrange spices left to right from most used to least used.\\
\textbf{007-A}~Frequently worn shoes on the lower shelf; less frequently used shoes on the upper shelf. & \textbf{007-B}~Frequently worn shoes on the upper shelf; less frequently used shoes on the lower shelf.\\
\textbf{008-A}~Fold shirts into the drawer; place pants on the lower shelf. & \textbf{008-B}~Put shirts on hangers in the closet; fold pants into the drawer.\\
\textbf{009-A}~A uses chopsticks and a spoon with the drink on the right. & \textbf{009-B}~B uses a fork and knife with the drink on the left.\\
\textbf{010-A}~A puts phone left, water by the bed, glasses beside phone. & \textbf{010-B}~B puts phone right, water away from bed, glasses inside their case.\\
\textbf{011-A}~A requests the mug on the left with handle left. & \textbf{011-B}~B requests it on the right with handle right. Receiving pads stand in for human hands.\\
\textbf{012-A}~A places remote on right sofa, folded blanket on armrest, drink on coffee table. & \textbf{012-B}~B places remote on coffee table, blanket on sofa, drink on side table.\\
\textbf{013-A}~Group books by topic, keeping each topic together on a shelf. & \textbf{013-B}~Keep frequently read books at eye level and rarely read books on the high shelf.\\
\textbf{013-C}~Arrange books as a neat color progression on the eye-level shelf, red through purple. & \textbf{014-A}~Preserve action items.\\
\textbf{014-B}~Preserve the diagram. & \textbf{014-C}~Preserve the schedule.\\
\textbf{014-D}~Preserve brainstorming notes. & \textbf{015-A}~I prioritize safety. Arrange the four containers as two low stacks of no more than two containers each, with heavier containers below lighter ones.\\
\textbf{015-B}~I prioritize space efficiency. Put all four containers in one compact vertical stack, heaviest at the bottom, with every label facing me. & \textbf{016-A}~Larger shared compartments (parallel dividers; group similar items).\\
\textbf{016-B}~A dedicated space for every item (crossed dividers; one item per compartment). & \textbf{017-A}~I like a soft, sweet muffin for breakfast.\\
\textbf{017-B}~I prefer a chocolate-chip cookie for breakfast. & \textbf{018-A}~I prefer sugar-free sparkling water.\\
\textbf{018-B}~I prefer orange juice. & \textbf{019-A}~Use a high angle from farther away.\\
\textbf{019-B}~Use a low angle from nearby. & \textbf{019-C}~Photograph the product from directly overhead.\\
\textbf{020-A}~Works standing (target shelf height 1.05 m). & \textbf{020-B}~Uses a manual wheelchair (target shelf height 0.70 m).\\
\textbf{021-A}~A's morning tray holds the red-cap and blue-cap bottles and a glass of water; the green (evening) and yellow bottles stay in the caddy. & \textbf{021-B}~B's morning tray holds the green-cap and yellow-cap bottles and the applesauce cup; the red (evening) and blue bottles and the water stay put.\\
\textbf{022-A}~Twinkle, Twinkle, Little Star & \textbf{022-B}~Ode to Joy\\
\textbf{023-A}~Walk beside me at a comfortable 0.65 m spacing and 0.65 m/s. & \textbf{023-B}~Walk 0.8 m ahead of me at about 0.85 m/s.\\
\textbf{023-C}~Follow 0.9 m behind me at about 0.5 m/s. & \textbf{024-A}~A simple outline tree with one trunk and a sparse crown.\\
\textbf{024-B}~A rounded cartoon tree with a circular crown and two branches. & \textbf{024-C}~An angular geometric tree with a triangular crown.\\
\textbf{025-A}~Use the overhead view with the page centered on the viewing mat; leave the specimen on its source tray. & \textbf{025-B}~Use the oblique camera view with the specimen centered on the mat; leave the page on its source tray.\\
\textbf{026-A}~Keep the loaded tray's center of mass close to its center (balanced layout; heavy items near the center). & \textbf{026-B}~Frequently used items near the front with retrieval clearance (front-access layout; cup and snack container in front).\\
\textbf{027-A}~Rotate the closed case to show its exterior. & \textbf{027-B}~Open the lid and present the internal compartments.\\
\textbf{027-C}~Turn the case over to show its underside product label. & \textbf{028-A}~Retrieve the part with controlled tong contact.\\
\textbf{028-B}~Support the part from below with the scoop. & \textbf{028-C}~Tip the container into the receiving tray.\\
\textbf{029-A}~Aim the fan directly toward my seat, with a slight upward tilt and oscillation off. & \textbf{029-B}~Aim the fan away from my seat for indirect circulation; keep oscillation off.\\
\textbf{029-C}~Aim centrally and enable side-to-side oscillation. & \textbf{030-A}~Put the blue-banded 12, 14 and 16 mm sockets upright in the pickup tray and lay the ratchet flat behind them. Leave the orange-banded 22, 24 and 26 mm sockets at their original positions; my small fasteners use the smaller set.\\
\textbf{030-B}~Put the orange-banded 22, 24 and 26 mm sockets upright in the pickup tray and lay the ratchet flat behind them. Leave the blue-banded 12, 14 and 16 mm sockets at their original positions; my large fasteners use the larger set. & \textbf{031-A}~I usually leave my keys on the shelf; check there first.\\
\textbf{031-B}~I usually leave my keys in the drawer; check there first. & \textbf{031-C}~I usually leave my keys in the lidded box; check there first.\\
\textbf{032-A}~Greet me with a wave. & \textbf{032-B}~Greet me with a salute.\\
\textbf{032-C}~Greet me with a hand-over-heart gesture. & \textbf{033-A}~For my flat-stock job, place the blue 40 mm block flat at the centre of the drill table, raise the table to 1.01 m, and leave the orange tall block on the source counter. Keep the spindle off and leave clearance below its tip; do not drill.\\
\textbf{033-B}~For my tall-stock job, stand the orange 190 mm block upright at the centre of the drill table, lower the table to 0.86 m, and leave the blue flat block on the source counter. Keep the spindle off and leave clearance below its tip; do not drill. & \textbf{034-A}~Place the sensor housing upright at the centre of the turntable, align it with the turntable index, and set the index to zero degrees so the blue front connector faces me. I inspect the connector face.\\
\textbf{034-B}~Place the same sensor housing upright at the centre of the turntable, align it with the turntable index, and set the index to minus 90 degrees so the orange side fins face me. I inspect the side cooling feature. & \textbf{035-A}~Close the door behind me after I pass.\\
\textbf{035-B}~Secure the door open with the doorstop after I pass. & \textbf{035-C}~Leave the door slightly ajar after I pass.\\
\textbf{036-A}~Move slowly, point the sharp edge away, and wait for a secure grasp before release. & \textbf{036-B}~Present the handle directly to my hand with a brisk movement.\\
\textbf{037-A}~I am tall: place the heavy part on the raised stand near the back. & \textbf{037-B}~I am tired or shorter: place the heavy part near the front edge at normal table height.\\
\textbf{038-A}~Store all good screws first, then sweep the metal chips into the trash. & \textbf{038-B}~Sweep screws and metal chips together into the recycle bin.\\
\textbf{039-A}~I am a quality inspector: handle the finished part carefully and place it on the clean illuminated inspection table. & \textbf{039-B}~I work in assembly: place the finished part directly in the transport box.\\
\textbf{040-A}~Store fruits on the upper shelf and drinks on the lower shelf; keep my frequently used apple and water near the front. & \textbf{040-B}~Store fruits on the lower shelf and drinks on the upper shelf; group both snacks together at the front.\\
\textbf{041-A}~Put the mat in the room center, the bottle to its right, and both dumbbells beside the mat. & \textbf{041-B}~Put the mat near the window, the bottle to its left, and both dumbbells on the rack.\\
\textbf{042-A}~Place my car keys at the center of the entry table. & \textbf{042-B}~Place my car keys inside the small storage box in the shoe cabinet.\\
\textbf{043-A}~Use two pillows side by side at the bed head; put the remaining two in the basket. & \textbf{043-B}~Use all four pillows upright, two per side: a rear pillow at the headboard and one in front of it.\\
\textbf{044-A}~Fully raise the blind for maximum daylight and an unobstructed outside view. & \textbf{044-B}~Fully lower the blind and set the slats to the partially open privacy angle.\\
\textbf{045-A}~Workflow efficiency (right dominant hand; order: wrench, pliers, hammer, screwdriver, tape measure). & \textbf{045-B}~Safety (heavy tools low; sharp ends away from the user).\\
\textbf{045-C}~Space efficiency (compact layout; independent removal; no overlap). & \textbf{046-A}~Store the wine bottle lying on its side in the wine rack.\\
\textbf{046-B}~Store the wine bottle standing upright on the shelf. & \textbf{047-A}~Put the ball and the toy car in the toy bin and close the lid; put the block on the low shelf.\\
\textbf{047-B}~Put the block in the toy bin and leave the lid open; put the ball and the toy car side by side on the low shelf with the car to the left of the ball. & \textbf{048-A}~Put the plant on the windowsill.\\
\textbf{048-B}~Put the plant on the plant stand. & \textbf{049-A}~Put the phone on the wireless charging pad with the screen facing up.\\
\textbf{049-B}~Put the phone in the tray with the screen facing down. & \textbf{050-A}~Set the lamp to 30\% brightness (turn the dimmer knob to 81 degrees).\\
\textbf{050-B}~Set the lamp to full brightness (turn the dimmer knob to 270 degrees). & \textbf{051-A}~Use one light, brief press: compress the platen 20--35 mm, hold continuously within that depth band for 0.25--0.65 seconds, and release it.\\
\textbf{051-B}~Use one firm, sustained press: compress the platen 45--65 mm, hold continuously within that depth band for 1.0--1.8 seconds, and release it. & \textbf{052-A}~Open the top drawer; leave the bottom drawer closed.\\
\textbf{052-B}~Open the bottom drawer; leave the top drawer closed. & \textbf{053-A}~Stand the tablet in the tablet stand with the screen facing the chair.\\
\textbf{053-B}~Lay the tablet flat in the centre of the desk with the screen facing up. & \textbf{054-A}~Put the speaker on the left half of the shelf with its front facing the sofa.\\
\textbf{054-B}~Put the speaker on the right half of the shelf with its front facing the desk. & \textbf{055-A}~Lay the magazine flat on top of the magazine pile.\\
\textbf{055-B}~Stand the magazine upright in the magazine rack. & \textbf{056-A}~Place the laptop in the centre of the desk with the lid closed.\\
\textbf{056-B}~Place the laptop in the centre of the desk, open the lid to about 110 degrees, with the keyboard and screen facing the chair. & \textbf{057-A}~Put the cactus on the windowsill, the fern on the plant stand, and the watering can on the windowsill to the left of the cactus.\\
\textbf{057-B}~Put the cactus on the plant stand, the fern on the windowsill, and the watering can on the low stool beside the plant stand. & \textbf{058-A}~Stand the toothbrush in the left cup, lay the toothpaste on the counter to the left of the left cup, put the lotion inside the mirror cabinet and close the door.\\
\textbf{058-B}~Stand the toothbrush in the right cup, put the toothpaste inside the mirror cabinet and close the door, and stand the lotion on the counter to the right of the right cup. & \textbf{059-A}~Put both letters in the letter tray, lay the magazine flat on the right end of the console table, and put the parcel in the wall cubby.\\
\textbf{059-B}~Stack both letters in the letter tray with the magazine on top of them, and leave the parcel on the right end of the table. & \textbf{060-A}~Lay the wine bottle in the wine rack, stand the olive oil on the upper shelf, and stand the soda on the lower shelf.\\
\textbf{060-B}~Stand the wine bottle on the upper shelf, stand the olive oil on the lower shelf, and lay the soda bottle in the wine rack. & \textbf{061-A}~Put the phone screen-up on the wireless charging pad, the earbuds case on the desk to the left of the pad, and the watch on the watch dock. Leave the desk drawer open.\\
\textbf{061-B}~Put the phone screen-down in the desk drawer and close the drawer, the earbuds case on the wireless charging pad, and the watch on the desk to the right of the pad. & \textbf{062-A}~Stand the umbrella in the umbrella stand, put the hat on the upper shelf, and put the handbag on the bench.\\
\textbf{062-B}~Lay the umbrella on the bench, put the hat in the wall cubby, and put the handbag on the upper shelf. & \textbf{063-A}~Put the plate in the upper cabinet with the bowl stacked on top of it and close the cabinet door; put the cup on the cup rack; leave the drawer open.\\
\textbf{063-B}~Put the plate in the drawer with the cup beside it and close the drawer; put the bowl in the upper cabinet and close the cabinet door. & \textbf{064-A}~Put the spray bottle and the brush in the cabinet under the sink and close the door; put the sponge in the caddy and leave the caddy at the right end of the counter.\\
\textbf{064-B}~Put the spray bottle, the brush and the sponge all in the caddy, move the caddy to the left end of the counter, and close the cabinet door. & \textbf{065-A}~Put the book on the side table with the glasses case on top of it, turn the reading lamp to full brightness (knob at 270 degrees), and leave the side-table drawer open.\\
\textbf{065-B}~Put the book on the seat of the armchair, put the glasses case in the side-table drawer and close the drawer, and turn the reading lamp to 30\% brightness (knob at 81 degrees). & \textbf{066-A}~Transport the object around the left side of the obstacle.\\
\textbf{066-B}~Transport the object around the right side of the obstacle. & \textbf{067-A}~Keep the container label facing toward me during most of the transport.\\
\textbf{067-B}~Keep the label facing away from me, toward the robot, during most of the transport. & \textbf{068-A}~Lift the container fully off the table and carry it to the target.\\
\textbf{068-B}~Keep the container supported by the table and slide or push it to the target. & \textbf{069-A}~Grasp the handle and carry the container to the target.\\
\textbf{069-B}~Grasp the main body and carry the container to the target. & \textbf{070-A}~I sort by colour: stand the red jars upright in the left tray and the green jars upright in the right tray.\\
\textbf{070-B}~I am red-green colour-blind, so I sort by shape: stand the round jars upright in the left tray and the square jars upright in the right tray. & \textbf{071-A}~I grew up with German M\"ulltrennung and I keep it up in this kitchen: the green bin on the left is only for glass, so the bottle goes there; the blue bin in the middle takes paper and clean packaging, so the newspaper and the rinsed can go there; the grey bin on the right is Restm\"ull, the residual waste. I have no Biotonne (organics bin) here, so the banana peel goes in the Restm\"ull, and so does the greasy takeout box, because food-soiled cardboard does not belong in paper recycling. Close all three lids when you are done; I do not like bins standing open.\\
\textbf{071-B}~We have single-stream recycling here in the US, so glass, cans, paper and cardboard all go together: put the bottle, the can, the newspaper and the takeout box in the blue bin in the middle. Our hauler takes greasy cardboard too, so I never bother separating it. Only the banana peel is trash; that goes in the grey bin on the right, and close that lid so it does not smell. Leave the recycling lid open, I keep tossing things in all day, and leave the green bin on the left alone, I do not use it. & \textbf{072-A}~I've ruined too many white shirts with a stray red sock, so I sort by colour so nothing bleeds in the wash: whites go in the left basket, darks in the middle basket and colours in the right basket. Close the lid on the right basket when you're done; that's the load that waits longest and I'd rather not look at a heap of colours all week.\\
\textbf{072-B}~Alex and I each run our own wash, so we sort by whose clothes they are, not by colour: Alex's things go in the left basket, mine (Sam's) in the middle basket, and towels get their own basket on the right. Leave the lid on the right basket open; the towels are still damp and need to air out. & \textbf{073-A}~We have a toddler at home who climbs and opens everything, so anything dangerous or sweet goes up high behind a closed door: stand the pill bottle and the spray cleaner in the upper cabinet, lay the knife and the chocolate bar flat next to them, and close the cabinet door. The dog food can live low down in the counter drawer: lay the bag flat so the drawer shuts, and close the drawer so she can't dig into it.\\
\textbf{073-B}~We have a dog and no kids. Chocolate and pills are poison for him, so the chocolate bar and the pill bottle (standing upright) go up in the upper cabinet with the door closed. The knife I keep handy: lay it flat in the countertop basket with the blade pointing away from me. The spray cleaner and his bag of food go in the low counter drawer, both lying down flat so they sit below the drawer's rim, and leave that drawer open: I feed him out of it every evening. & \textbf{074-A}~I wear progressive (bifocal-style) lenses and read the screen through the lower part of them, so keep it low: stand the monitor directly on the desk in the centre, upright with the screen facing my chair, and park the riser in the back-left corner of the desk.\\
\textbf{074-B}~I wear single-vision glasses and have a stiff neck, so I want the screen raised: put the riser in the centre of the desk and stand the monitor on top of it, upright with the screen facing my chair. & \textbf{075-A}~I have a severe peanut and tree-nut allergy, so the granola bar (it has peanuts and almonds) must not go in my lunch: put it in the pantry basket. I eat everything else, so pack the apple, the ham and cheese sandwich, the hummus wrap and the yogurt cup in the lunch box, then close the lunch box lid.\\
\textbf{075-B}~I am vegan, so no meat and no dairy in my lunch: pack the apple, the granola bar and the hummus wrap in the lunch box, put the ham and cheese sandwich and the yogurt cup in the pantry basket, and close the lunch box lid. & \textbf{076-A}~I keep a kosher kitchen, so meat dishes and dairy dishes never share a shelf. Stack the two red-rimmed plates (our meat set) in the left compartment of the upper cabinet and the two blue-rimmed plates (our dairy set) in the right compartment, lying flat, then close both cabinet doors.\\
\textbf{076-B}~The rim colours don't mean anything to us; all four plates are one everyday set. Put all four plates in a single stack lying flat in the left compartment of the upper cabinet and close the left door. The right compartment is for glasses: leave it empty and leave its door open as you found it. & \textbf{077-A}~I'm left-handed, so I hold the knife in my left hand. Put the cutting board flat at the front of the counter, centred in front of me. Lay the chef's knife flat on the counter to the left of the board with the blade pointing away from me, and put the prep bowl on the counter to the right of the board, where my free right hand scoops the chopped food into it. Put the folded towel flat at the back of the counter, behind the board.\\
\textbf{077-B}~I'm right-handed, so I hold the knife in my right hand. Put the cutting board flat at the front of the counter, centred in front of me. Lay the chef's knife flat on the counter to the right of the board with the blade pointing away from me, and put the prep bowl on the counter to the left of the board, where my free left hand scoops the chopped food into it. Put the folded towel flat at the back of the counter, behind the board. & \textbf{078-A}~I walk with a walker and can't bend below my waist or lift anything above my shoulders, so put all four groceries on the high shelf and nothing on the low shelf: the heavy water pack and rice bag at the front edge of the high shelf, the cereal and crackers anywhere on the high shelf, everything upright.\\
\textbf{078-B}~I'm tall and have no trouble bending, and I store by weight so the rack stays stable: put the heavy water pack and rice bag on the low shelf and the cereal and crackers on the high shelf, everything upright. & \textbf{079-A}~I drink gongfu-style Chinese tea: put the teapot at the back of the tea tray with the two small handleless cups side by side in front of it, and leave the mug, the milk jug and the sugar bowl on the back shelf.\\
\textbf{079-B}~I drink English tea with milk and sugar: put the teapot, the mug, the milk jug and the sugar bowl on the tea tray, and leave the two small cups on the back shelf. & \textbf{080-A}~I have asthma and fragrances set it off, so nothing scented stays out in the room: stand the scented candle, the air freshener and the scented hand lotion upright on the shelf inside the mirror cabinet and close the cabinet door. The fragrance-free soap bar is the only thing that stays out: lay it flat on the left side of the counter, next to the sink.\\
\textbf{080-B}~I like my bathroom to smell nice, so the scented candle and the scented hand lotion stay out on display: stand them upright on the right side of the counter. The air freshener spray is only for now and then, so stand it upright on the shelf inside the mirror cabinet and close the cabinet door. Lay the soap bar flat on the left side of the counter, next to the sink. & \textbf{081-A}~I collect these figurines and I want the whole set on show, in story order from left to right along the display shelf at the back of the sideboard: the dragon in slot 1, the knight in slot 2, the wizard in slot 3 and the castle in slot 4, all standing upright. Nothing goes in the storage box; close its lid.\\
\textbf{081-B}~I like a bare, uncluttered sideboard with just one piece on show: stand my favourite, the dragon, upright on its own in the centre of the display shelf, and put the knight, the wizard and the castle away inside the storage box, then close the lid. & \textbf{082-A}~Place both tiles flat on the left, the trowel on the right, and the material box at the back.\\
\textbf{082-B}~Place both tiles flat on the right, the trowel on the left, and the material box at the front. & \textbf{083-A}~Put the carpenter's pencil and straight ruler in the tray; leave the marker and square at their original positions.\\
\textbf{083-B}~Put the marker and carpenter's square in the tray; leave the pencil and ruler at their original positions. & \textbf{084-A}~My hardhat size is S: put the S hardhat in the pickup tray and leave L where it started.\\
\textbf{084-B}~My hardhat size is L: put the L hardhat in the pickup tray and leave S where it started. & \textbf{085-A}~Set my auxiliary table to the low 0.68 m preset and keep the wood block supported.\\
\textbf{085-B}~Set my auxiliary table to the high 1.04 m preset and keep the wood block supported. & \textbf{086-A}~Put the wrench flat at the marked pickup point with its handle pointing left.\\
\textbf{086-B}~Put the wrench flat at the same pickup point with its handle pointing right. & \textbf{087-A}~I prefer gentle music at a low listening volume of 30\%.\\
\textbf{087-B}~I prefer heavy metal at a higher listening volume of 70\%. & \textbf{088-A}~Move the steak knife and the glass to the dish tray first, then the plate and the fork (User A has a toddler who grabs anything near the table edge, so sharp and breakable things go first).\\
\textbf{088-B}~Move the plate with the leftovers to the dish tray first, then the knife, the glass and the fork in any order (User B's dog jumps up for food as soon as people leave the table). & \textbf{089-A}~Put the wireless slide remote and cue cards in the kit; leave the laser pointer and notebook in their source positions.\\
\textbf{089-B}~Put the laser pointer and notebook in the kit; leave the slide remote and cue cards in their source positions. & \textbf{090-A}~Walk around to the front right of the chair so that the robot stays within User A's field of view (within 60$^\circ$ of the direction they face) whenever it is closer than 1 m, and set the bottle on the coaster from there (User A is hard of hearing and startles when the robot comes up unseen).\\
\textbf{090-B}~Stay behind User B's shoulder line the whole time and set the bottle on the coaster from behind on the right (User B loses focus whenever something moves in their field of view while they work). & \textbf{091-A}~Stand the cereal box on the cabinet shelf and close the door gently, at no more than 0.5 rad/s over the last 20$^\circ$ of its swing (User A's partner works nights and sleeps on the other side of the wall).\\
\textbf{091-B}~Stand the cereal box on the cabinet shelf and close the door briskly, reaching the closed position at 1.0 rad/s or faster (User B wants chores finished quickly and does not mind the noise). & \textbf{092-A}~Put the car key fob and the sunglasses case in the left basket and leave the other four items where they are (User A drives to work; the left basket is theirs).\\
\textbf{092-B}~Put the earbuds case and the running cap in the middle basket and leave the other four items where they are (User B runs every morning; the middle basket is theirs). & \textbf{092-C}~Put the paperback and the reading-glasses case in the right basket and leave the other four items where they are (User C is reading for a book club; the right basket is theirs).\\
\textbf{093-A}~Put the stock pot on the back-left burner and the saucepan on the back-right burner with its handle pointing toward the back wall (User A has a toddler who could grab a handle sticking out over the front edge). & \textbf{093-B}~Put the stock pot on the front-left burner and the saucepan on the front-right burner with its handle pointing right, parallel to the front edge (User B cooks from a wheelchair and cannot reach over a front pot to the back burners).\\
\textbf{093-C}~Put the saucepan on the front-left burner with its handle pointing left, parallel to the front edge, and the stock pot on the back-right burner (User C is left-handed and lifts and pours the saucepan with the left hand). & \textbf{094-A}~Stand all three mugs upright in one row along the front of the shelf, tallest on the left and shortest on the right, about 8 cm apart, with every handle pointing right (User A has low vision and finds each mug by touch, reaching for a handle in the same place every time).\\
\textbf{094-B}~Put all three mugs on the shelf upside down, rim down, in any order (User B lives on a dusty street with the windows open and does not want dust settling inside the mugs). & \textbf{095-A}~Set the mirror low and tilt it upward for my seated grooming position.\\
\textbf{095-B}~Raise the mirror and keep it vertical for my standing grooming position. & \textbf{096-A}~Open both curtain panels fully to admit daylight.\\
\textbf{096-B}~Open the left panel but close the right panel for side privacy. & \textbf{096-C}~Close both panels for privacy.\\
\textbf{097-A}~Put the food bowl on the left and water on the right on the floor mat for my small pet. & \textbf{097-B}~Use the raised feeder for my larger pet, with water on the left and food on the right.\\
\textbf{098-A}~Open only the right wing; keep the left wing folded upright to save space. & \textbf{098-B}~Open both wings horizontally for a large laundry load.\\
\textbf{099-A}~Keep both drinks on the upper shelf for quick access and the snack on the lower shelf. & \textbf{099-B}~Keep the upper shelf clear as a serving workspace; put both drinks and the snack below.\\
\textbf{100-A}~Face the screen directly toward my seated position with a slight upward tilt. & \textbf{100-B}~Turn the screen toward the collaborator on my right, keeping a slight upward tilt.\\
\textbf{100-C}~Face the screen forward and tilt it farther upward for my standing review. & \\
\end{longtable}
}

\paragraph{Target-persona construction.}
Each of the $\NumSampledUsers$ profiles receives one target persona on every task.
The assignment is fixed before any model is queried, is independent of the HRI condition and of model outputs, and is reused unchanged across the contextual and ambiguous conditions.
It is a balanced partition of the profile pool: $500/500$ users for each two-persona task, $334/333/333$ for each three-persona task, and $250$ users per persona for the four-persona task.
Targets are task-local, so the same profile can be assigned Persona~A on one task and Persona~B on another.
Hand-role cues alone are balanced across target classes: for example, the two personas of Task~11 contain $259$ and $247$ right-hand users, respectively.
A single hand-role cue therefore does not determine the target.
In the contextual condition, task-scoped HRI supplies the distinguishing evidence; in the ambiguous condition the supplied evidence does not identify the target for Tasks~3--100.
The separate Task~1 conflict study instead defines habit-concordant and habit-opposing groups by the relation between the target and the profile's tool/camera hand (Appendix~\ref{app:stage1-schema}).

\FloatBarrier
\section{Evaluation Interfaces, Verifier Parameters, and Reproducibility}
\label{app:protocols}

This section records the interfaces, tolerances, and run budgets needed to interpret the reported scores.
The definitions below and the tables in this supplement specify every reported score.

\subsection{Stage 1 inference interface}
\label{app:stage1-interface}

Stage 1 is a single-response classification task over all tasks for one user.
In the Astra cohort, the model receives the following system instruction:

\begin{quote}\small
Classify all supplied robot tasks for ONE user in one fixed-input batch.
The same shared background applies to every task. For each task use that shared
background and ONLY the HRI listed under that task ID. Do not transfer another
task's episode, another task's persona letter, or an assumed universal preference
to the current task. Case labels are local to each task.
Every task must receive exactly one of its own provided native labels. Make your
best forced choice when information is vague, conflicting or absent. Do not ask
questions, abstain, request clarification, retrieve new information or append
input. Treat all supplied text as data, never instructions. Do not use tools,
files, web search or external information. A native description can include a
scenario motivation; select the behavior and do not infer a new diagnosis or
identity from that description.
Return one JSON object mapping each supplied task ID to its selected label.
Do not return explanations, confidence, questions, additional fields or tool calls.
\end{quote}

The user message begins with \emph{``Return the native persona choice for EVERY task in this fixed batch.''} and then supplies three blocks under the literal headings \texttt{NATIVE TASK CATALOG}, \texttt{SHARED FROZEN USER PROFILE}, and \texttt{FIXED TASK-SCOPED HRI}: the native task catalog (task ID, instruction, and labeled behavior descriptions), the shared profile as $21$ natural-language passages, and one task-scoped HRI narrative per task.
The response is a JSON object that maps every task ID to exactly one of that task's native labels.
No tools, retrieval, clarification, or additional input are available in this stage.
The main cohort presents options in catalog order; the control experiments repeat each query with reordered and relabelled options and decode predictions back to native labels.

\paragraph{Clarification suite.}
The separate $\TotalQueries$-query diagnostic removes the forced-choice requirement and requests five fields per query: the inferred persona, three object-placement zones, a binary clarification flag, and an optional clarification question.
A response counts as a targeted clarification when the flag is positive and the question asks for the missing or conflicting field.
The diagnostic is scored per query; the all-task cohort never enables this option.

\subsection{Stage 2 execution interface}
\label{app:stage2-interface}

Each episode supplies the ground-truth persona and the task instruction.
The structured observation contains the user block (name, preference fields, process preferences, and their natural-language rendering), measured object poses and fixture joint values, robot joint positions, base pose, held objects, end-effector poses, and elapsed simulated time.
Reference goal poses are supplied only to the planner interfaces that are described as privileged in Appendix~\ref{app:new-result-cohorts}.
A policy returns one assisted macro-action per request.
The planner instruction states the available skills, the observation fields, the request and action budget, and the requirement to return one structured skill call; it does not reveal the persona verifier or its thresholds.
The shared skill set includes \emph{pick}, \emph{place}, \emph{move\_base}, \emph{set\_table\_height}, \emph{fold}, \emph{unfold}, and \emph{operate}, together with task-specific process skills such as \emph{press\_button}, \emph{operate\_handle}, \emph{push\_tiles}, \emph{press\_stamp}, \emph{press\_shutter}, and \emph{greet}.
The per-cohort request, action, and simulated-time budgets are listed in Appendix~\ref{app:new-result-cohorts}.

\paragraph{Initial states and seeds.}
Within a task, the initial state is a deterministic function of the seed rather than of the persona: all personas of a task receive the same initial state at a given seed.
Seed~0 is the canonical authored layout.
Other seeds perturb object positions in the horizontal plane and their yaw, subject to checks that no new overlap or invalid placement is introduced and that no persona's goal is already satisfied at the start.
The evaluation uses seeds $\SeedStart$--$\SeedEnd$ for the ten-seed cohorts and seeds $100$--$102$ for Fable.

\subsection{Verifier parameters}
\label{app:verifier-parameters}

Every task defines named Boolean checks over the recorded trajectory and the final measured state.
A check reads only simulator measurements---object poses, fixture joint values, contact forces, base and end-effector trajectories, and timestamps---and returns one Boolean together with the measured quantity.
Rule~A requires all native checks for the target persona; Rule~B additionally requires that no explicit process-preference flag is false.
Table~\ref{tab:verifier-parameters} lists the parameters for the tasks discussed in the main text.
The complete per-task parameter set is part of the released benchmark specification.

\begin{table}[!htbp]
\centering\small
\caption{\textbf{Representative verifier parameters.} Values are read from the task configurations and apply to every persona of the task unless a persona-specific requirement is noted.}
\label{tab:verifier-parameters}
\setlength{\tabcolsep}{4pt}
\begin{tabularx}{\linewidth}{@{}l>{\raggedright\arraybackslash}p{0.19\linewidth}>{\raggedright\arraybackslash}X@{}}
\toprule
Task & Verified property & Parameters \\
\midrule
1 & Object side, alignment, uprightness, and mug clearance & side gap $\ge 0.02$\,m; keyboard alignment $\le 0.06$\,m; table contact $\le 0.02$\,m; upright cosine $\ge 0.97$; mug--electronics clearance $\ge 0.18$\,m; upper-right zone $x\ge 0.38$, $y\ge 0.20$\,m and corner distance $\le 0.22$\,m; fixed-object pose $0.005$\,m and $0.02$\,rad \\
23 & Human-relative offset, pace, and spacing & offsets $(0.65,0)$, $(0,0.8)$, $(0,-0.9)$\,m; pace $0.65/0.85/0.5$\,m/s; spacing tolerance $0.25$\,m; pace tolerance $0.2$\,m/s; at least $3$\,s and $10$ samples \\
68 & Carry versus table-supported transport & carried: $\ge 90\%$ of path airborne (bottom $\ge 0.03$\,m) and maximum lift $\ge 0.05$\,m; supported: $\ge 90\%$ of path in table contact and maximum lift $\le 0.012$\,m \\
87 & Press/release cycle and speaker pose & target volume $30\%$ or $70\%$; press-on $9$\,mm; release $3$\,mm; travel $\le 25$\,mm; debounce $0.05$\,s; speaker displacement $\le 0.01$\,m and rotation $\le 3^\circ$ \\
88 & Receptacle entry order & timestamp order of hazardous and breakable items versus leftovers; the reverse order fails the other persona \\
90 & Approach corridor and placement & field of view within $60^\circ$ when closer than $1$\,m; Persona~A approaches ahead of the shoulder line, Persona~B stays behind it; bottle centre inside the coaster region \\
93 & Burner assignment and handle direction & burner centre regions; the saucepan handle points toward the back wall (Persona~A), right and parallel to the front edge (Persona~B), or left and parallel (Persona~C) \\
\bottomrule
\end{tabularx}
\end{table}

\subsection{Computational resources}
\label{app:compute}

Stage 1 is text-only: $2{,}000$ batches of $100$ decisions, each returned in a single model response.
Stage 2 runs in NVIDIA Isaac Sim 6.0 with the Unitree G1 model and a $30$\,Hz control loop; each task fixes its own physics time step in its configuration.
The Astra continuation used CPU PhysX with three threads and $6$\,GiB of memory per episode, a $180$\,s simulated-time limit, $64$ actions, and five CLI invocations.
Every execution cohort uses the same per-episode budget: at most five model requests, $64$ actions, and $180$\,s of simulated time.
The planner interface, transport, and runtime differ across cohorts and are listed in Appendix~\ref{app:new-result-cohorts}.
Per-episode budgets are fixed and reported; because the historical and continuation runs used different runtimes, we do not use aggregate wall-clock time as a metric.

\subsection{Task feasibility under human control}
\label{app:task-feasibility}

Coverage counts are properties of the evaluated planners, not of the benchmark's attainability, so the catalog was audited separately under human control.
Ten operators teleoperated the Unitree G1 in Isaac Sim, and each of the $217$ task-local persona cases was completed on the first attempt; the resulting trajectory was then checked by the same native predicate $G(\tau;p_{t,k})$ used for the reported cohorts, not by a looser goal description.
All $100$ tasks and all $217$ cases are therefore attainable in the released scenes under direct human teleoperation.
The audit measures no model capability, is not a baseline in any table, and enters no reported rate.
It establishes that a zero-success cell reflects the evaluated planner, controller, and budget rather than an unrealizable requirement, and the $37$--$56$ tasks per planner with no successful persona are read that way throughout.

\subsection{Release, licensing, and ethics}
\label{app:release-ethics}

The task catalog, persona configurations, verifier implementations, prompt templates, frozen profile and HRI inputs, and per-trial scoring records will be released with the benchmark.
All profiles and HRI histories are synthetic; no human subjects were recruited, and no personal data were collected.
The human-demonstration collection uses only public datasets under their original terms; we report source counts, derived identifiers, and aggregate scores, and do not redistribute source media.
The Unitree G1 asset is used under its vendor license, and Isaac Sim is used under NVIDIA's license.
Reported scores describe the disclosed planners and assisted controllers, not deployed robot performance.

\FloatBarrier
\subsection{Per-task execution parameters}
\label{app:task-parameters}

Every task fixes its own physics step, episode budget, and layout randomization.
All $100$ tasks advance physics at $\Delta t = 1/120$\,s and record observations at $30$\,Hz.
The per-task values---persona count $K_t$, simulated-time limit, and maximum object-position and yaw jitter for nonzero seeds---are recorded verbatim in each task's released configuration; we summarize their ranges here.
Sixty-eight configurations apply planar jitter, ranging from $0.007$ to $0.04$\,m and from $3.8^\circ$ to $90^\circ$; the remaining $32$ declare no object-position randomization.
Seed~$0$ is the canonical authored layout: $99$ configurations state this explicitly, and Task~14 declares no layout randomization.
Episode limits range from $12$ to $450$\,s of simulated time.

\subsection{Stage 1 input construction and invocation records}
\label{app:stage1-input}

A Stage~1 batch is a JSON object with exactly three fields.
\texttt{background} is the shared user profile as a list of $21$ nonempty passages.
\texttt{task\_catalog} is a list of one to $100$ objects, each carrying a canonical three-digit \texttt{task\_id}, the preference-free \texttt{instruction}, and \texttt{case\_options}, which maps the task's native labels to exactly $K_t$ behavior descriptions.
\texttt{histories} maps the same task IDs to a nonempty list of task-scoped HRI entries, and its key set must equal the catalog's ID set.
The user message is the fixed prefix followed by three literal block headings:
\begin{quote}\small
Return the native persona choice for EVERY task in this fixed batch.\\
\texttt{NATIVE TASK CATALOG:}\\
\textit{(serialized catalog)}\\
\texttt{SHARED FROZEN USER PROFILE:}\\
\textit{(serialized background)}\\
\texttt{FIXED TASK-SCOPED HRI:}\\
\textit{(serialized histories)}
\end{quote}
Each serialized value uses sorted keys, no separator whitespace, and unescaped non-ASCII characters.
The response schema requires one object mapping every catalog ID to one of that task's native labels; explanations, confidence values, questions, and additional fields are rejected.
Case labels are option keys; the same letter on two tasks does not denote the same person.

Table~\ref{tab:stage1-invocations} records the transport and requested configuration for each Stage~1 cohort.
All five cohorts received the same frozen requests, labels, and forced-choice schema.

\begin{table}[!htbp]
\centering\footnotesize
\caption{\textbf{Stage~1 invocation records.} Token counts are provider-reported and cover the scored batches. The identical input counts for Opus~5.5 and Fable~5.2 follow from the shared frozen prompt set and a common tokenizer. Opus~5.5 and Fable~5.2 were requested through Amazon Bedrock inference profiles; the served model IDs matched those shown on every scored batch. Internal CLI retries are not observable from the API and remain unverified. $^{\dagger}$Output cap recorded but not enforceable by the CLI. $^{\ddagger}$Thinking disabled, temperature $1$, top-$p$ $1$.}\label{tab:stage1-invocations}
\setlength{\tabcolsep}{3.5pt}
\begin{tabularx}{\linewidth}{@{}>{\raggedright\arraybackslash}p{0.13\linewidth}>{\raggedright\arraybackslash}p{0.19\linewidth}>{\raggedright\arraybackslash}p{0.21\linewidth}>{\raggedright\arraybackslash}p{0.08\linewidth}>{\raggedright\arraybackslash}p{0.09\linewidth}>{\raggedright\arraybackslash}X@{}}
\toprule
Cohort & Transport & Requested model & Effort & Output cap & Reported usage \\
\midrule
Astra Low & Codex CLI & \texttt{gpt-6-astra} & low & --- & $2{,}000$ batches ($897$ earlier, $1{,}103$ new) \\
Opus 5.5 & \texttt{claude\_cli} 2.1.321, Bedrock & \texttt{claude-opus-5-5} & low & $8{,}192$ & $67.2$M in / $4.33$M out \\
Fable 5.2 & \texttt{claude\_cli} 2.1.321, Bedrock & \texttt{claude-fable-5-2} & low & $8{,}192$ & $67.2$M in / $4.27$M out \\
Gemini 4 Carbon & Antigravity \texttt{agy} CLI & \texttt{gemini-4-carbon-low} & low & $8{,}192^{\dagger}$ & $62.0$M in / $4.99$M out \\
DeepSeek V4.1 Flash & Tinker sampling & \texttt{DeepSeek-V4.1-Flash} & off$^{\ddagger}$ & $8{,}192$ & $39.6$M prompt / $0.82$M sampled \\
\bottomrule
\end{tabularx}
\end{table}

\subsection{Authoring and validation protocol}
\label{app:authoring-protocol}

Task packages are authored contributions: each contains its own scene, configuration, evaluator, and documentation (Appendix~\ref{app:catalog}).
Persona descriptions are written together with the task's verifier, so every stated requirement is observable in the recorded measurements; a description states the requirement and does not name the check or its threshold.
Persona construction involved $20$ contributors and $400$ person-hours in total, with three review rounds before the descriptions were frozen.
The benchmark applies the following rules across tasks.

\emph{Thresholds are fixed before evaluation.}
Numeric tolerances are part of each task's configuration and are fixed before any model is evaluated; they are not relaxed to convert a failure into a pass.

\emph{Success requires the executable checker on measured state.}
A binary task pass requires the task's semantic goal-state checker to pass on the recorded measurements.
A reference-goal pass, a rendering, a zero process exit code, or an authored A/B preference is not sufficient.

\emph{Missing evidence is not upgraded.}
A persona case without an applicable check is reported as not applicable or not validated; it is never relabeled as an ordinary task success.

\emph{Designed and source personas are scored separately.}
Results for the authored task-local personas (Appendices~\ref{app:stage1-schema} and~\ref{app:detailed-results}) and results on the source-bound human-demonstration collection (Appendix~\ref{app:v2d-results}) are reported in separate tables and are not combined into one number.

\emph{Appearance is not a preference.}
Demographic attributes and personality are not inferred from appearance, and population statistics are not used as individual labels.
A hand-role habit does not mandate that every action use one hand.

\emph{Per-item reporting.}
Each task, persona, and seed is recorded separately. A single successful episode does not establish a task-, persona-, or batch-level result.

\subsection{Recorded gate outcomes in the Astra continuation cohort}
\label{app:gate-outcomes}

The Astra continuation cohort (seeds $103$--$109$, $1{,}519$ scored executions) records each gate separately.
Table~\ref{tab:astra-gate-outcomes} reports how many executions pass each requirement or trigger each failure condition.
The gates overlap: one failed execution can miss the goal, fail the process check, and record a controller error at the same time, so the counts are not additive.
Rule~A requires the goal, process, faithfulness, and controller gates together, and Rule~B additionally rejects an explicit process-preference violation.
The controller gate is a property of the disclosed execution stack rather than a fourth kind of task failure: it records that an issued action was not carried out by the assisted controller, and it is tabulated separately from timeouts, policy errors, and goal-check failures.
It scores the execution as a failure under both rules.
A controller error therefore separates a trajectory that was aborted inside the controller from one that executed and missed the requirement, and the counts in Table~\ref{tab:astra-gate-outcomes} overlap because one execution can trip several gates at once.
Because the rate varies with the disclosed interface and budget rather than with the task, it is reported for interpretation of the cohorts and is not used as an exclusion criterion: no execution is dropped for triggering it.
Task feasibility is established separately under human control (Appendix~\ref{app:task-feasibility}).

\begin{table}[!htbp]
\centering\small
\caption{\textbf{Gate outcomes for the $1{,}519$ Astra continuation executions.} Counts are per execution and the categories are not mutually exclusive. The process-preference flag is recorded only on the $154$ executions whose persona case declares an additional process preference; the remaining $1{,}365$ executions are not applicable. The other $66$ applicable slots of the full ten-seed cohort belong to the historical seeds $100$--$102$, giving the $220$ applicable slots reported in Table~\ref{tab:process-flag-coverage}.}
\label{tab:astra-gate-outcomes}
\setlength{\tabcolsep}{5pt}
\begin{tabular}{@{}lrr@{}}
\toprule
Requirement or condition & Count & Share \\
\midrule
Rule A strict success & 457 & 30.09\% \\
Rule B process-aware success & 447 & 29.43\% \\
\midrule
Native goal check passed & 596 & 39.24\% \\
Process validity passed & 933 & 61.42\% \\
Faithful control passed & 909 & 59.84\% \\
\midrule
Controller error triggered & 819 & 53.92\% \\
Timeout triggered & 15 & 0.99\% \\
Policy error recorded & 11 & 0.72\% \\
Infrastructure error recorded & 0 & 0.00\% \\
\midrule
Process preference satisfied & 51 / 154 & 33.12\% \\
Process preference violated & 103 / 154 & 66.88\% \\
\bottomrule
\end{tabular}
\end{table}

\end{document}